%% file: wang_extended.tex
\documentclass[letterpaper]{article} 
\usepackage{aaai2027}  
\usepackage[hyphens]{url}  
\usepackage{graphicx} 
\usepackage{natbib}  
\usepackage{caption} 
\usepackage{booktabs}
\usepackage{array}
\usepackage{amsmath}
\input{appendix_preamble}
\title{Where Does LLM Routing Gain Come From?\\
A Recoverability Plateau in Query-Based Routing\\{\large Extended Version}}
\author{
    Guanghui Wang\textsuperscript{\rm 1}\equalcontrib,
    Peiyang He\textsuperscript{\rm 1,\rm 2}\equalcontrib,
    Shun Ao\textsuperscript{\rm 3},
    Xing Zhang\textsuperscript{\rm 1},
    Yanwei Cui\textsuperscript{\rm 1},\\
    Fangwei Han\textsuperscript{\rm 4},
    Huiming Zhao\textsuperscript{\rm 4},
    Zijun Fu\textsuperscript{\rm 4},
    Bing Zhu\textsuperscript{\rm 4},
    Ziyuan Li\textsuperscript{\rm 4},\\
    Qucy Wei Qiu\textsuperscript{\rm 4},
    Jae Oh Woo\textsuperscript{\rm 1},
    Jianxiao Wang\textsuperscript{\rm 5},
    Jie Song\textsuperscript{\rm 3}\corresponding
}
\affiliations{
    \textsuperscript{\rm 1}Amazon Web Services\\
    \textsuperscript{\rm 2}School of Mechanics and Engineering Science, Peking University, Beijing 100871, China\\
    \textsuperscript{\rm 3}College of Advanced Manufacturing and Robotics, Peking University, Beijing 100871, China\\
    \textsuperscript{\rm 4}HSBC Holdings Plc., HSBC Technology Center\\
    \textsuperscript{\rm 5}National Engineering Laboratory for Big Data Analysis and Applications, Peking University, Beijing 100871, China\\
    jie.song@pku.edu.cn
}

\begin{document}
\maketitle

\begin{abstract}
A task policy uses training data to choose one language model per task. A query router can choose a different model for each question. On LLMRouterBench, the router gains 0.19 percentage points in accuracy over the task policy at the same mean cost. We take the median gain over budgets for each fit. Across eight splits with three fits each, the approximate 95\% confidence interval is $[-1.18,1.56]$ points. Equivalence tests support a difference within two points and are inconclusive at one point. The same router gains 9.28 points over the best affordable single model and 4.51 over a fixed mixture. On RouterBench, FusionBench and SPROUT, the task policy matches or exceeds the router's accuracy on average. With access to the recorded outcomes, choosing a model per question gains 10--20 points over choosing one per task at matched cost across the four benchmarks. Among the fine-tuned encoders and ten published routers we tested, the largest estimated gain over a task policy on LLMRouterBench is 1.15 points. We recommend reporting the gain over a training-selected task policy at the router's mean cost.
\end{abstract}

\begin{links}
    \link{Code}{https://github.com/guanghui0607/routing-gain-decomposition}
\end{links}

\section{Introduction}

\begin{figure}[t]
\centering
\includegraphics[width=\columnwidth]{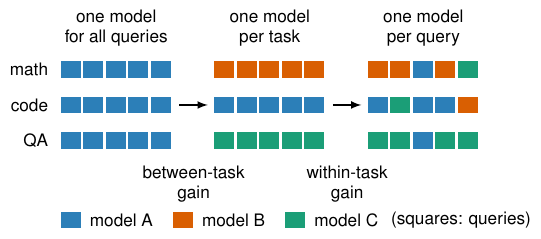}
\caption{Each square represents a query. The first policy uses model A throughout. The second assigns B to math, A to code and C to question answering. The third can change models within a task, sending the five math queries to B, B, A, B and C.}
\label{fig:schematic}
\end{figure}

A service that handles both mathematics and coding questions can send every mathematics question to one model and every coding question to another. This simple policy can outperform any single model available at the same average price. A learned router can make a finer distinction. It can send two mathematics questions to different models if one model handles proofs better and the other handles arithmetic better. How much of the router's measured advantage requires this second decision (Figure~\ref{fig:schematic})?

We measure the difference in accuracy between a router and a \emph{task policy} that chooses a model for each task using training examples. Both operate at the same mean cost per query. On LLMRouterBench (LRB)~\citep{llmrouterbench}, the router gains 0.19 percentage points (pp) over this task policy (95\% CI $[-1.18,1.56]$). The same router gains 9.28\,pp over the best single model affordable at its budget and 4.51\,pp over the best mixture that can spend that budget without reading the question. We take a median over budgets separately for each comparison before averaging across fits. Differences at a single budget add up, whereas the three medians can occur at different budgets.

The small difference leaves two possibilities. Models might succeed on much the same questions within each task, or the models might differ in ways the router cannot predict from a question. On LRB, retrospectively choosing a model for each question adds 16.7\,pp over retrospectively choosing one per task. Some of this apparent opportunity disappears when models answer the same question a second time. Even so, knowing the task is substantially easier for a query encoder than predicting which model will answer correctly within that task. Even the strongest fine-tuned and published routers we tested recover little of this within-task advantage on LRB. We call this empirical pattern a \emph{recoverability plateau}.

\section{Related Work}

\citet{routerbench} evaluate routers against mixtures of fixed models. A mixture can spend any budget between the prices of two models, even when neither model alone costs that amount. \citet{dekoninck2025unified} give the optimal mixing construction for routing systems. LLMRouterBench includes a dataset oracle and documents differences across domains. Bench-CoE~\citep{benchcoe} compares task-level and instance-level assignments and finds that their relative performance changes under distribution shift. Its comparison concerns accuracy without a cost constraint. Our baseline combines task-level selection from training data with randomized mixing at a common budget.

RouterEval~\citep{routereval} finds that learned routers often trail the best single model, and \citet{knnrouter} finds that nearest-neighbor routing competes with learned scorers. In concurrent work, \citet{routingplateau} find that many routers attain similar accuracies well below an oracle that sees the outcomes. They report that scaling the training set and encoder and fine-tuning end to end together add 1.24\,pp on average and up to 2.13\,pp. Their revised study concludes that these gains leave the plateau largely intact. We ask how much of a router's advantage over a single model comes from its decisions \emph{within} a task.

Query-based routers learn scores~\citep{routellm,routerdc,graphrouter} or retrieve outcomes for similar training questions~\citep{avengerspro,shnitzer2023,proxrouter,carrot}. Other approaches learn from sparse outcomes~\citep{saverouter}, use model descriptions~\citep{modelsat} or incorporate cost in the loss~\citep{cscr}. Lookahead routing~\citep{lookahead} uses supervision derived from model responses to train a pre-generation predictor. Cascades and answer-selection systems instead have access to generated text when they make a decision~\citep{frugalgpt,automix,llm-blender,smoothie}. These decisions incur the cost of the initial model calls.

\section{Comparison at a Common Budget}
\label{sec:framework}

\paragraph{Accuracy and cost.} Let $s_m(x)$ be the benchmark score of model $m$ on query $x$, and $t(x)$ its task. We measure accuracy by first averaging scores within a task, then averaging over tasks. Equivalently, we draw a task uniformly and then a query uniformly within it. We measure cost by averaging over queries in the test stream. For $D$ tasks and $N$ queries, a query in task $d$ with $n_d$ examples therefore receives $D n_d/N$ times as much weight in the cost average as in the accuracy average. This factor enters the cost penalty for task selection and for both oracles.

\paragraph{Baselines and router.} A fixed model answers all queries. At budget $b$, the best affordable single model is the most accurate one with mean cost at most $b$. A fixed mixture chooses a model at random, independently of the query. Its best accuracy at $b$ is $H(b)$. We include the zero-cost, zero-score point when constructing this curve. The task policy uses a table of training-set mean scores. For a cost penalty $\mu$, each row selects the model that maximizes its training score minus $\mu (D n_d/N)$ times the model's mean cost. This gives one model per task. A query router instead learns a score $\hat{s}_m(x)$ and chooses the model maximizing $\hat{s}_m(x)-\lambda p_m$, where $p_m$ is the mean cost of a call to $m$. It sees the query text without the task label.

\begin{figure*}[t]
\centering
\includegraphics[width=\textwidth]{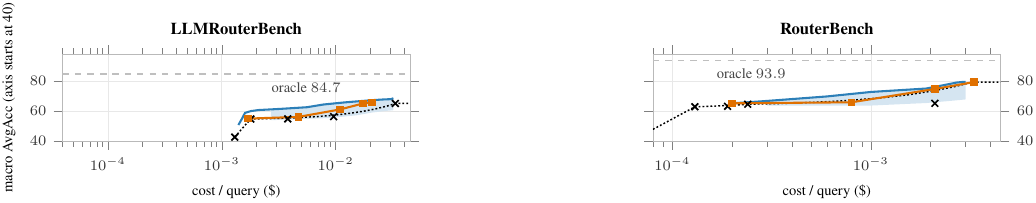}
\caption{Cost and accuracy on the original single split of each benchmark. The shaded band spans four learned routers. Orange squares mark a rule that chooses a model by query length. Crosses show individual models and the dotted curve shows their fixed mixtures. The horizontal dashed line marks the accuracy of a query oracle without a cost limit.}
\label{fig:frontier}
\end{figure*}

Varying the cost penalty gives each policy a set of operating points. A policy can randomize between two points by choosing one of the two corresponding rules before answering a query. If two rules cost 1 and 5 cents per query on average, choosing the second with probability one quarter gives a mean cost of 2 cents. The expected accuracy uses the same weights. We take the upper concave envelope of the attainable (mean cost, accuracy) pairs. For the task policy we enumerate the penalties at which a task switches model and include the individual fixed models. For the router we evaluate 40 penalties spaced logarithmically from $10^{-3}$ to 50. Several penalties can yield the same choices and hence the same operating point. At each router budget $b$ we can then read the router's accuracy $R(b)$, the task policy's accuracy $T(b)$ and $H(b)$ from their respective curves. The dotted curves in Figure~\ref{fig:frontier} show fixed mixtures at different budgets on two benchmarks. Test outcomes determine the envelope vertices and interpolation weights. This is a retrospective comparison of the available policies. A deployed mixture would need its operating points and weights chosen on validation traffic.

\paragraph{Measured gain and oracle room.} Our main statistic is $R(b)-T(b)$, the accuracy gained by using the query beyond what the trained task policy achieves. It can be negative. For comparison, let $T^*(b)$ be the best task policy chosen with test outcomes and $Q^*(b)$ the best policy free to choose a model for each test query using its recorded outcomes. Both oracles use the same cost constraint. Their nested choices give
\[
 Q^*(b)-H(b) = \big[T^*(b)-H(b)\big]+\big[Q^*(b)-T^*(b)\big].
\]
The first term is the available \emph{between-task} gain. We call the second term \emph{within-task room}. It measures hindsight opportunity under the benchmark's recorded answers. Comparing the router with $T(b)$ asks how much of a practical baseline's accuracy a query-level decision can improve. Comparing the two oracles asks how much the outcomes actually differ within tasks.

\section{Experimental Setup}
\label{sec:setup}

\paragraph{Benchmarks.} LRB is our main test, with 13 models and 10 datasets spanning domains including mathematics, programming and knowledge questions. RouterBench (RB)~\citep{routerbench} has 11 models and 67 tasks, 57 of them MMLU subjects. A single model dominates much of its accuracy frontier. The two pools span $47\times$ and $71\times$ in mean model cost, respectively. LLMFusionBench~\citep{fusionfactory} (FusionBench) has 20 models and 14 tasks. SPROUT~\citep{carrot} has 13 models and 19 tasks in our evaluation. We use LRB's fractional scores and binarize RB scores at 0.5. On LRB and RB all policies, including the query oracle, use model-mean costs. On FusionBench we also check charging each model its realized cost on each query. This moves the per-query gain from $-2.78$ to $-2.60$\,pp and the room from 19.8 to 20.1\,pp.

\paragraph{Router and splits.} The supervised router is a multilayer perceptron with two 256-unit hidden layers and one output per model. It minimizes masked binary cross-entropy on the training scores, with 15\% of the training queries reserved for early stopping. We encode all 12,448 LRB queries with E5-Mistral, BGE-large, MiniLM, MPNet, Nomic Embed, BGE-M3 and multilingual E5-large. We normalize each representation to unit length and concatenate the resulting 9,088 features. For each split we fit a standardizer and a 96-component PCA on the training queries, then apply both transforms to the test queries. The other benchmarks use 384-dimensional MiniLM embeddings. We train the head with AdamW at a learning rate of $2\times10^{-4}$, batch size 256 and dropout 0.1. We restore the checkpoint with the lowest validation loss after six epochs without improvement or a maximum of 80 epochs. Table~\ref{tab:crosswalk} identifies the inputs for each analysis.

\begin{table}[t]
\centering\small
\begin{tabular}{@{}>{\raggedright\arraybackslash}p{0.40\columnwidth}>{\raggedright\arraybackslash}p{0.54\columnwidth}@{}}
\toprule
Result & Model or representation \\
\midrule
LRB main estimate & Seven encoders, train-only PCA, supervised head \\
RB, FusionBench, SPROUT main estimates & MiniLM, supervised head \\
Single-split test accuracy, LRB/RB & Routing heads 68.6/79.6\%\newline MiniLM diagnostic MLP 66.0/75.1\% \\
Fine-tuning comparisons & Qwen2.5 with a prediction head \\
Information estimates & Cross-fitted classifiers on MiniLM \\
\bottomrule
\end{tabular}\normalsize
\caption{Models used in the routing comparisons and diagnostics. The single-split accuracies are measured without a cost penalty.}
\label{tab:crosswalk}
\end{table}

\paragraph{Budget summary and uncertainty.} We draw eight task-stratified train/test splits and train three router seeds per split. The training fraction is 70\% on LRB, RB and FusionBench and 82.4\% on SPROUT. On the first three benchmarks we retain distinct operating points where the unmixed router beats the fixed mixture by at least 1\,pp. This rule selects budgets using test accuracy, so inference is conditional on the rule and the benchmark's tasks. SPROUT has few qualifying points. There we use all distinct budgets and evaluate the unmixed router against the mixed baselines.

All 24 LRB fits retain every distinct operating point (30--35 per fit). Dropping the threshold gives the same LRB estimate. For each fit we take the median of the paired accuracy differences over the retained budgets. We average the three seed medians within a split and then the eight split means. To allow for overlap between train/test redraws, we use the approximate repeated-holdout correction of \citet{nadeau2003inference}. With $s$ the standard deviation of the eight split means, the standard error is $s\sqrt{1/8+n_{\rm test}/n_{\rm train}}$, with seven degrees of freedom. This interval includes variability from retraining on the benchmark. It does not quantify variation across new task families.

\section{Results}
\label{sec:results}

\subsection{How Much Does Per-Query Selection Add?}
\label{sec:headline}

On LRB, the router's gain over the task policy averages $+0.19$\,pp across eight splits (Table~\ref{tab:main}). Six split means are positive. Across the 24 individual fits, estimates range from $-1.47$ to $+2.45$\,pp. Refitting on a fixed split changes the estimate by up to 1.9\,pp. Within-split seed variation accounts for about 19\% of the variance of the split means. Two one-sided equivalence tests on the split means support a budget-median difference within $\pm2$\,pp ($p=0.008$). The data do not establish equivalence within $\pm1$\,pp ($p=0.103$). This precision matters when a one-point improvement would justify deploying a router.

\begin{table*}[t]
\centering\small
\begin{tabular}{@{}lrrrr@{\qquad}rrrr@{}}
\toprule
 & \multicolumn{4}{c}{LLMRouterBench} & \multicolumn{4}{c}{RouterBench} \\
\cmidrule(lr){2-5}\cmidrule(l){6-9}
Budget & Cost & vs.\ mix & vs.\ task [95\% CI] & Room & Cost & vs.\ mix & vs.\ task [95\% CI] & Room \\
\midrule
Overall & .0240 & $+4.51$ & $+0.19$ [$-1.18, 1.56$] & 16.7 & .0029 & $+1.72$ & $-0.21$ [$-0.65, 0.23$] & 13.6 \\
Low     & .0027 & $+4.85$ & $-1.35$ [$-2.63,-0.07$] & 19.7 & .0020 & $+2.83$ & $-2.67$ [$-3.33,-2.00$] & 13.8 \\
Middle  & .0236 & $+5.01$ & $+0.06$ [$-1.42, 1.55$] & 16.7 & .0028 & $+1.79$ & $-0.27$ [$-0.76, 0.21$] & 13.6 \\
High    & .0302 & $+3.66$ & $+0.62$ [$-0.86, 2.10$] & 16.7 & .0030 & $+1.25$ & $-0.07$ [$-0.42, 0.27$] & 13.6 \\
\midrule
 & \multicolumn{4}{c}{FusionBench} & \multicolumn{4}{c}{SPROUT} \\
\cmidrule(lr){2-5}\cmidrule(l){6-9}
Overall & 38.48 & $+6.60$ & $-2.78$ [$-3.54,-2.02$] & 19.8 & .0028 & $+0.53$ & $-1.05$ [$-2.03,-0.07$] & 10.0 \\
Low     & 29.27 & $+4.88$ & $-3.79$ [$-4.48,-3.10$] & 15.9 & .0008 & $+0.58$ & $-1.31$ [$-2.22,-0.41$] & 10.4 \\
Middle  & 38.24 & $+7.32$ & $-2.57$ [$-3.39,-1.76$] & 20.0 & .0027 & $+0.46$ & $-1.12$ [$-2.15,-0.09$] & 10.0 \\
High    & 44.07 & $+6.03$ & $-2.78$ [$-3.61,-1.95$] & 19.9 & .0034 & $+0.56$ & $-0.84$ [$-1.84, 0.16$] & 10.0 \\
\bottomrule
\end{tabular}\normalsize
\caption{Accuracy differences at matched mean cost, in percentage points. The two comparisons subtract the fixed mixture and the training-selected task policy from router accuracy. Room is the query oracle minus the task oracle. For each fit we summarize all eligible operating points and each third in order of cost. Costs are representative medians per query (dollars, except for FusionBench's native cost units). On SPROUT we use all operating points of the unmixed router.}
\label{tab:main}
\end{table*}

\begin{figure}[t]
\centering
\includegraphics[width=\columnwidth]{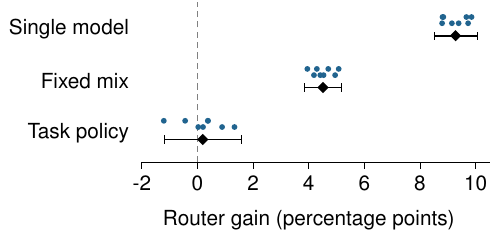}
\caption{LRB accuracy gain of the same router against three baselines. Each dot is one split mean over three seeds. Diamonds and bars give the eight-split mean and approximate overlap-corrected 95\% confidence interval.}
\label{fig:comparators}
\end{figure}

The fixed mixture provides a second way to compare the policies. The router improves on the mixture by $4.51$\,pp on LRB (95\% CI $[3.84,5.19]$). To test whether the task policy recovers more than half that gain, we compute $(T-H)-\tfrac12(R-H)$ at each retained budget before taking medians. This contrast is $+2.17$\,pp $[0.99,3.35]$ on LRB and $+1.07$\,pp $[0.60,1.53]$ on RB. This contrast is positive on all eight splits of each benchmark. Computing it within each budget avoids dividing two separately estimated medians. Figure~\ref{fig:comparators} shows how the choice of comparator changes the result across splits.

\paragraph{One budget in detail.} Consider the first LRB split and head (seeds 1001 and 0). The middle of its 35 operating points, ordered by cost, is \$0.0256 per question. The best affordable model scores 58.02\% and a fixed mixture reaches 62.61\%. Choosing a model by task brings accuracy to 66.11\%. The query router reaches 67.42\% at the same budget. At this operating point the estimated advantage of using the query falls from 9.40 points against a single model to 1.31 against the task policy. Table~\ref{tab:main} reports the comparison across all splits and budgets.

\paragraph{Budget dependence.} In the lowest-cost third on LRB, the representative budget is \$0.0027 per question and the task policy leads by 1.35\,pp. In the highest third, at about \$0.030 per question, the router leads by 0.62\,pp with an interval spanning zero. On FusionBench the task policy leads in all three thirds, even though the router outperforms fixed mixing in each. SPROUT has the smallest overall gain over mixing (0.53\,pp) and the smallest nominal room (10.0\,pp).

\paragraph{Sensitivity to the original split.} Figure~\ref{fig:frontier} shows the original accuracy curves. Across much of the plotted range, a rule that groups queries by length follows the learned routers. These curves use one split and one seed per learned router. On that split (seed 42), the router exceeded the task policy by 1.58\,pp with only the comparator randomized. Allowing the router the same mixing raised the estimate to 2.00\,pp. The original realized-cost comparison gave $+1.71$\,pp, above all eight refits on that split. The original fixed-budget 95\% interval, obtained by resampling datasets, was $[-0.5,3.3]$\,pp on LRB (RB estimate $+0.3$\,pp, interval $[-4.0,0.9]$). On the original LRB split, the standardizer and PCA were fitted on the 8,710 training queries and applied to the 3,738 test queries. Each redraw moves some of those training queries into the test set. We therefore refitted both transforms on each new LRB training set. With both policies randomized, the gain averaged $+0.19$\,pp across the eight splits (Table~\ref{tab:main}). The two intervals summarize different sources of uncertainty.

\paragraph{Task labels and granularity.} When a service receives only the query text, it can first predict a task and then look up a model. We fit a logistic classifier on MiniLM embeddings of the training queries and use the predicted label at test time. On LRB it classifies 97.0\% of test queries correctly, or 83.4\% when each task gets equal weight. The router's gain over this lookup policy is $+0.19$\,pp $[-1.00,1.38]$ on LRB and $-0.12$\,pp $[-0.33,0.08]$ on RB.

An alternative is to learn the groups themselves. We fit $k$-means on training embeddings and assign each test query to the nearest center. The router predictions, test queries, costs and dataset weights stay fixed as we vary the partition. With five groups serving ten LRB datasets, the router gains 2.05\,pp over the cluster policy. With twenty groups its gain is 0.09\,pp (Table~\ref{tab:partition}). Finer groups also reduce how much more an oracle can gain by choosing a model for each question. On RB the task policy matches or exceeds the router at every granularity we tested.

\begin{table}[t]
\centering\small
\begin{tabular}{@{}lrr@{}}
\toprule
Task partition & Router gain [95\% CI] & Room \\
\midrule
\multicolumn{3}{l}{\emph{LLMRouterBench}} \\
10 dataset labels & $+0.19$ [$-1.18,1.56$] & 16.7 \\
5 clusters & $+2.05$ [$1.17,2.94$] & 19.6 \\
10 clusters & $+0.91$ [$-1.08,2.89$] & 17.7 \\
20 clusters & $+0.09$ [$-1.03,1.20$] & 16.6 \\
\midrule
\multicolumn{3}{l}{\emph{RouterBench}} \\
67 dataset labels & $-0.21$ [$-0.65,0.23$] & 13.6 \\
34 clusters & $-0.38$ [$-0.68,-0.08$] & 14.0 \\
67 clusters & $-0.36$ [$-0.63,-0.08$] & 13.9 \\
134 clusters & $-0.24$ [$-0.65,0.18$] & 13.7 \\
\bottomrule
\end{tabular}\normalsize
\caption{Effect of changing the groups available to the task policy. Gain compares the router with one training-selected model per group at matched cost. Room compares the query oracle with an oracle that uses those same groups. Both columns are in percentage points.}
\label{tab:partition}
\end{table}

\paragraph{Task composition and weights.} The ORB-mixed slice of OpenRouterBench~\citep{openrouterbench} shares 13 frontier models and 2,184 queries across five task subsets with LRB. The scores on their 28,392 shared model--query pairs match. On the original split, a MiniLM logistic router gains 3.35\,pp over the task policy both with and without the four smaller models. Restricting the comparison to the five shared tasks reduces the gain to 0.40\,pp. Across eight redraws of the full slice the gain averages $+1.51$\,pp ($95\%$ CI $[-0.17,3.19]$). A separate check weights each task by its query count times its mean spread between highest and lowest call costs. Under these dollar weights the mean per-query gain is $-0.51$\,pp on LRB and $+0.11$\,pp on RB.

\subsection{Training and Router Architecture}
\label{sec:stronger}

\paragraph{Fine-tuning.} To test whether the supervised head misses a distinction a larger encoder can learn, we evaluated 16 configurations on LRB across six splits. They include frozen Qwen2.5 models (1.5B, 7B and 14B parameters), rank-8 and rank-64 LoRA, full fine-tuning and a listwise training loss. We selected hyperparameters on validation data and pooled chunks for queries exceeding the encoder window. These comparisons evaluate the router at its own unmixed operating points. Paired training comparisons use cost-penalty settings retained by both configurations.

Table~\ref{tab:strong} gives individual estimates. The largest among the fine-tuning configurations is $+1.10$\,pp for 14B LoRA, positive on all six splits. Its unadjusted interval, $[0.24,1.95]$, is the only one among the 16 to exclude zero on the positive side. In a post hoc check, substituting a six-epoch run on one split gives $+0.57$\,pp $[-2.25,3.39]$. The primary three-epoch schedule had lower validation loss on that split. The paired gain from adding LoRA to the frozen encoder is $+1.23$\,pp $[-1.74,4.20]$ at 7B and $+1.24$\,pp $[-0.90,3.39]$ at 14B. Replacing LoRA with full fine-tuning changes the paired gain by $-0.07$ and $-0.49$\,pp, respectively. At 7B, LoRA gains $+0.75$\,pp over the task policy at rank 8 and $+0.29$\,pp at rank 64. The paired difference (rank 64 minus rank 8) is $-0.44$\,pp ($95\%$ CI $[-2.05,1.17]$). At 1.5B, replacing binary cross-entropy with the tested listwise loss lowers the paired routing gain by 1.68\,pp ($95\%$ CI on the change $[-3.33,-0.03]$). In longer training runs on the original split, validation loss reached its minimum within three epochs. For 1.5B full fine-tuning and 7B LoRA, subsequent improvements in within-task area under the ROC curve (AUC) were below 0.007.

\paragraph{Model descriptions and question difficulty.} The 7B and 14B cross-encoders score each query jointly with a model's name, price and per-task training accuracy. For each model and task, we measure how well the predictor distinguishes correct from incorrect answers using AUC. On LRB the 7B cross-encoder raises this within-task AUC from 0.666 to 0.696 over query-only LoRA. Its paired routing gain relative to LoRA is $-0.09$\,pp $[-1.02,0.84]$ at 7B and $-0.36$\,pp $[-1.70,0.98]$ at 14B. At 7B, the paired gain from supplying price and task scores in addition to the model name is $0.00$\,pp $[-0.37,0.38]$. On RB, the 7B cross-encoder and LoRA estimates against the task policy are $+0.06$ and $-0.10$\,pp.

A model can score well on correctness AUC by recognizing questions that every model finds difficult. We therefore also evaluate questions on which models disagree. For each model, we subtract the mean predicted logit across models on that question and ask whether the model scores above the question's mean observed score. We compute AUC within each task and model, then average. On LRB, adding LoRA to the frozen 7B encoder raises correctness AUC by 0.026 and model-relative AUC by 0.012, from 0.531 to 0.543. Switching from query-only LoRA to the 7B cross-encoder lowers model-relative AUC by 0.017 ($95\%$ CI $[-0.031,-0.003]$).

The distinction also matters on RB. There, 7B LoRA raises model-relative AUC from 0.517 to 0.696, yet its accuracy remains within 0.1\,pp of the task policy. A ranking statistic averaged over questions need not predict the value of the decisions that change at a given price. In a control on LRB, a synthetic predictor given question difficulty alone reaches within-task AUC 0.86 without a positive routing gain. Adding model-specific outcome information to a noisy task prior instead gives a model-relative AUC of 0.65 and a gain of $+3.18$\,pp $[1.72,4.65]$ over the task policy.

\begin{table}[t]
\centering\small
\setlength{\tabcolsep}{3pt}
\begin{tabular}{lrr}
\toprule
Router & LRB [95\% CI] & RB \\
\midrule
\multicolumn{3}{l}{\emph{Qwen2.5 configurations, $6$ splits}} \\
$1.5$B frozen & $+0.81$ $[-0.44,+2.06]$ & --- \\
$7$B frozen & $-0.06$ $[-2.26,+2.14]$ & $-0.13$ \\
$7$B LoRA & $+0.75$ $[-0.42,+1.93]$ & $-0.10$ \\
$7$B full FT & $+0.88$ $[-0.25,+2.00]$ & --- \\
$7$B cross-encoder & $+0.70$ $[-0.73,+2.13]$ & $+0.06$ \\
$14$B frozen & $-0.22$ $[-2.37,+1.93]$ & --- \\
$14$B LoRA & $+1.10$ $[+0.24,+1.95]$ & --- \\
$14$B full FT & $+0.57$ $[-1.75,+2.90]$ & --- \\
$14$B cross-encoder & $+0.79$ $[-1.16,+2.75]$ & --- \\
\midrule
\multicolumn{3}{l}{\emph{Open-source routers, $8$ splits}} \\
SaveRouter & $+1.15$ $[+0.02,+2.27]$ & $-0.01$ \\
Causal RM-Softmax & $+0.58$ $[-1.08,+2.24]$ & $+0.14$ \\
MODEL-SAT & $+0.36$ $[-0.91,+1.64]$ & --- \\
OmniRouter & $+0.32$ $[-1.05,+1.70]$ & $-0.48$ \\
EmbedLLM & $+0.30$ $[-1.49,+2.09]$ & $-0.58$ \\
UniRoute & $-1.21$ $[-3.50,+1.08]$ & $-0.02$ \\
CARROT ($k$NN) & $-2.16$ $[-3.43,-0.90]$ & $-0.36$ \\
GraphRouter & $-4.27$ $[-6.68,-1.86]$ & $-4.78$ \\
EquiRouter & $-4.29$ $[-6.53,-2.05]$ & $-1.80$ \\
RouteFM & $-7.61$ $[-8.78,-6.44]$ & $-2.61$ \\
\bottomrule
\end{tabular}\normalsize
\caption{Router gain in percentage points over the task policy. Qwen2.5 rows use dataset labels and open-source rows use predicted tasks. For open-source methods with too few qualifying budgets on some splits we use all budgets. Intervals are unadjusted. FT denotes full fine-tuning. Dashes indicate untested settings.}
\label{tab:strong}
\end{table}

\paragraph{Published routers.} Three lookup methods give a point of comparison for the supervised head. On LRB, Avengers-Pro and ProxRouter gain 3.93 and 4.42\,pp over the fixed mixture. Their differences from the task policy are $-1.24$\,pp $[-2.39,-0.09]$ and $-1.63$\,pp $[-2.63,-0.64]$. The per-model $k$-nearest-neighbor rule of \citet{shnitzer2023} falls 6.0\,pp below the task policy on LRB and 9.9\,pp below on RB.

We also evaluated ten recent routers against a policy that predicts the task. Table~\ref{tab:strong} covers methods trained to predict model performance, methods using model embeddings~\citep{embedllm,universalrouting} and cost-aware objectives~\citep{causalrouting,omnirouter,equirouter}. We used released code or benchmark adapters. Causal RM-Softmax, OmniRouter, UniRoute and EquiRouter used third-party implementations. For RouteFM we used the released checkpoint~\citep{routefm}. SaveRouter has the largest LRB estimate at $+1.15$\,pp $[0.02,2.27]$, about 7\% of the 16.7\,pp nominal room in Table~\ref{tab:main}. SaveRouter starts with estimated group means, then fits one residual predictor per model using queries pooled across groups. Removing the residual predictor gives $-0.22$\,pp $[-0.88,0.44]$ over the predicted-task policy on LRB. A Bonferroni sensitivity check allowing for 20 router--benchmark comparisons gives a 99.75\% interval of $[-1.04,3.33]$\,pp for the full model. Its point estimates are $-0.01$, $-0.18$ and $-1.26$\,pp on RB, FusionBench and SPROUT.

\paragraph{PROTEUS.} \citet{proteus} report 90.1\% on RouterBench at \$0.33 per thousand queries. We examined their accuracy claim separately using the benchmark's original fractional scores averaged over queries. On the public data available to us, even selecting the best model for each task on the test set without a cost limit gives 78.8\%. A comparable result of 90.1\% on these data would therefore require substantial within-task selection. In the absence of released code, we reimplemented the encoder, per-model prediction heads and policy trained by proximal policy optimization to meet an accuracy target (22 runs, seven head configurations). The higher-accuracy runs reached 77.4--78.4\% on held-out queries, at \$3.2--3.3 per thousand. The task policy reached 78.3\% and GPT-4 alone 78.2\%. The original paper reports 77.2\% for its nearest-neighbor baseline and 76.7\% for its MLP. Our public data omit MATH and HumanEval, and the per-query oracle scores 91.1\% compared with the reported 91.4\%. We could not reproduce the reported operating point on these data. The dataset and implementation differences prevent attribution of the original result.

\section{What Can the Query Predict?}
\label{sec:why}

\paragraph{Task and model identity.} How much does a question's embedding tell us about its task and about the model to choose within that task? On questions where at least one model earns full credit, we identify a correct model by lowest recorded cost, breaking ties by model order. EmbedLLM, a diagnostic pool of 112 models without prices, uses the first correct model in that order. We fit classifiers on MiniLM embeddings and estimate the reduction in cross-entropy on held-out folds relative to the target's entropy. For within-task estimates we fit and score within tasks with at least 50 eligible queries, clip each estimated reduction at zero and weight tasks by their eligible query counts. Percentages use unrounded entropies. Without clipping, the within-task estimate for LRB changes from 2.0\% to 1.75\%.

\begin{table}[t]
\centering
\begin{tabular}{@{}lrr@{}}
\toprule
Pool & Model within task & Task identity \\
\midrule
LLMRouterBench & 0.05 (2.0\%) & 2.30 (92.1\%) \\
RouterBench    & 0.04 (1.6\%) & 3.66 (85.7\%) \\
FusionBench    & 0.00 (0.2\%) & 3.16 (85.0\%) \\
EmbedLLM       & 0.00 (0.0\%) & 4.57 (83.3\%) \\
\bottomrule
\end{tabular}
\caption{Information recovered by the cross-fitted classifiers, in bits and as a percentage of each target's entropy. The within-task denominator is the entropy of model identity conditional on task.}
\label{tab:mi}
\end{table}

The classifier recovers 83--92\% of task entropy on the four pools, but at most 2\% of within-task model entropy (Table~\ref{tab:mi}). On LRB we tested MiniLM, Titan, Cohere and a Qwen-7B representation computed before decoding. The linear classifier recovered the most within-task entropy with Cohere (2.9\%), while nearest neighbors recovered 0.0\% on all four encoders. On LRB and RB, the tested neural and boosted-tree classifiers recovered at most 0.1\% of within-task model entropy and 82--99\% of task entropy. Holding the encoder fixed also tests whether truncating a query removes the relevant information. A linear classifier on BGE-M3 representations recovers 2.6\% within tasks from the first 256 tokens and 2.7\% using its full context window. These held-out estimates describe the information accessible to the fitted classifiers. Permuting model identities within each task gives zero measured recovery. Merging two datasets whose best models differ raises recovery by up to 4.8 percentage points. In a separate control we plant routing signals in subsets of queries and measure their detection by a nearest-neighbor probe. This calibrates that particular probe on the signals planted.

\paragraph{Specialist models.} Within-task choices may matter more among models with different strengths at similar prices. We formed LRB subpools of specialists in code, mathematics and knowledge and removed the cost penalty. The per-query oracle beat the training-selected task policy by 9--15\,pp. The supervised router fell 1.2--2.7\,pp below that policy, while nearest-neighbor routing gained at most 1.2\,pp. Treating all 57 MMLU subjects in RB as a single task also leaves a sizable oracle advantage (14.5\,pp) that the supervised router fails to recover. These checks isolate model choice from differences between price tiers.

\paragraph{Rare routing decisions.} On LRB, a per-model correctness classifier has mean ROC-AUC 0.795 when evaluated across tasks and 0.622 when evaluated within tasks. For rare events we use the area under the precision--recall curve, for which prevalence gives the random baseline. Predicting that a query needs a model beyond its task default gives PR-AUC 0.30 at prevalence 0.21. Predicting that it needs a frontier model gives 0.12 at prevalence 0.08. Predicting that no model answers correctly gives 0.40 at prevalence 0.18. These results show some predictive power even when the gain from selecting a model per question is small.

\paragraph{Repeatability of the oracle.} The 10--20\,pp of nominal room in Table~\ref{tab:main} comes from an oracle that can select a model because its one recorded answer happened to be correct. \citet{routinggapreal} distinguishes choosing a model before decoding from choosing among its observed outputs. In a sample of 299 questions, three models and five independent answers per model, selecting and scoring on the same five draws retains 87\% of the fresh single-draw room. Selecting on two to four draws and scoring on the remaining draws retains 55--66\%. The estimated share lost to sampling thus ranges from 13\% to 45\% depending on the estimator. Selecting and scoring on the same draws favors lucky models, while selecting on very few draws can miss the best model.

A second check uses LRB's prompts and graders for 60 AIME, 198 GPQA, 121 LiveMathBench and 90 MMLU-Pro questions. We sampled ten answers per question from each of six models on Bedrock (28,140 answers). One model matches the LRB release exactly and the other five are from the corresponding model families. Five accepted LRB's sampling temperature of 0.2. We selected a model per question and a model per task on five draws, scored both choices on the other five, then swapped the halves. For tied per-question scores we preferred the model with higher accuracy on that task in the selection half.

Across subsets of two to six models ordered by cost, 36--51\% of the single-draw room survives this test. With all six, the gap falls from 4.76 to 2.09\,pp, retaining 44\% (95\% interval 26--64\%, resampling questions within tasks). The denominator is the single-draw gap on these same models and questions, averaged over the ten draws. Applying 44\% to the 16.7\,pp in Table~\ref{tab:main} would mix results from different model pools.

\section{Discussion}
\label{sec:discussion}

A task table costs little to fit and gives a routing system a concrete baseline to beat. For a service with historical traffic, an evaluation can assign models to known tasks or learn groups from training queries, choose the mixture on validation traffic, then score the table and router on fresh queries. Reporting the task partition alongside the cost makes the comparison interpretable. The five- and ten-cluster results on LRB illustrate how much the choice of partition can matter.

Answers can supply information that is unavailable when the router first sees the question. On MATH-500, agreement among cheap models predicts correctness with ROC-AUC 0.78, compared with 0.65 using a query embedding. For an application that can afford the extra calls, disagreement is therefore another input worth evaluating. Its cost belongs in a comparison with a pre-generation policy.

\paragraph{Limitations.} These benchmarks have fixed model pools, recorded prices and tasks observed during training. Equal mean model cost does not enforce a hard cap on each query or account for encoder latency. The budget filter favors points where the router already beats the fixed mixture, and the oracle uses a finite sample of responses. Two LRB tasks use model-based grading. We do not propagate uncertainty in their grades. Transfer to held-out task families, changing prices and online traffic remain open. The fine-tuning and open-router results concern the implementations we evaluated. In particular, Lookahead and cost-aware contrastive routing were outside the experiments.

\paragraph{Reproducibility.} We provide the original LRB PCA features, MiniLM embeddings and single-split predictions. The repeated-split results include per-query predictions for LRB, RB and FusionBench and per-budget results for SPROUT. The scripts regenerate the seven LRB encoder views and fit PCA on each training split.

\section*{Ethical Statement}
A routing policy can change which users receive a less capable model when task categories correspond to user groups. Compared with the best single model on the original LRB split, the task policy raises macro accuracy by 1.2\,pp without a cost penalty. Three of ten tasks lose accuracy, with an 11.1\,pp loss on the smallest. Reporting accuracy for each task alongside the mean exposes losses that aggregate comparisons can conceal~\citep{madras2018}. The experiments use public benchmarks and involve no human participants.

\bibliography{custom,appendix}
\clearpage
\input{appendix}
\end{document}

%% file: appendix_preamble.tex
\usepackage{amssymb}
\usepackage{amsthm}
\usepackage{multirow}
\usepackage{tikz}
\usetikzlibrary{arrows.meta}
\newtheorem{proposition}{Proposition}

\definecolor{cwithin}{HTML}{2C7FB8}
\definecolor{cbetween}{HTML}{C7E9B4}
\definecolor{cbar}{HTML}{41B6C4}
\definecolor{cbarhi}{HTML}{225EA8}
\definecolor{cgray}{HTML}{969696}
\newcommand{\hist}[6]{%
  \draw[gray!45] (#1,#2) -- (#1+0.78,#2);
  \fill[#6] (#1+0.04,#2) rectangle (#1+0.22,#2+#3*0.5);
  \fill[#6] (#1+0.28,#2) rectangle (#1+0.46,#2+#4*0.5);
  \fill[#6] (#1+0.52,#2) rectangle (#1+0.70,#2+#5*0.5);
}

%% file: appendix.tex
\appendix
\makeatletter
\renewcommand{\thesection}{%
  \ifnum\value{section}>26 A\@Alph{\numexpr\value{section}-26\relax}%
  \else\@Alph{\value{section}}\fi}
\makeatother
\setcounter{table}{0}
\setcounter{figure}{0}
\renewcommand{\thetable}{S\arabic{table}}
\renewcommand{\thefigure}{S\arabic{figure}}

\section{Repeated-split experiments}
\label{apx:postreview}

Table~\ref{tab:main} reports the main comparison. This appendix gives
the split protocol, paired model comparisons and sensitivity checks.
Appendix~\ref{apx:proofs} gives the formal results. The remaining appendices
document the original experiments, most of which use one train/test split
(seed 42). In those appendices, \textsc{taskpol} denotes the training-selected
task policy, \textsc{taskorc} the task oracle, and \textsc{orc} the query
oracle. The \emph{within-task residual} is the router's gain over the task
policy. Bare section numbers in descriptions of the original analyses refer
to the submitted paper. Accuracy differences are in percentage points (pp).

For details on the fine-tuned models and published routers, see
Appendices~\ref{apx:pr-ft} and~\ref{apx:pr-open}. The repeated-generation
estimates are in Appendix~\ref{apx:pr-repeat}. For the original
split, the decision-overlap results, latency measurements and model
sub-pools are in Appendices~\ref{apx:overlap-robust}, \ref{apx:latency}
and~\ref{apx:subpoolrobust}.

\subsection{Protocol and estimator}
\label{apx:pr-protocol}

\paragraph{Splits and seeds.} We drew eight task-stratified splits (seeds
1001--1008) and trained three heads on each. The training fraction was
70\% on LRB, RB and FusionBench and 82.4\% on SPROUT. On LRB we fitted
the standardizer and the 96-component PCA to the training queries of
each split. The inputs were the concatenated, normalized embeddings of
seven encoders. The other three benchmarks used MiniLM embeddings.

\paragraph{Operating points and uncertainty.} The 40 cost penalties in
Section~\ref{sec:framework} yield a set of distinct operating points for
each fit. On LRB, RB and FusionBench, a point qualifies if the unmixed
router beats the fixed mixture by at least 1\,pp at that mean cost.
We then evaluate both the router and the task policy on their upper
concave envelopes. On SPROUT, we include every distinct budget and
compare the unmixed router with the mixed baselines. We take the median
of the paired accuracy differences across budgets for each fit, average
the three fits within a split, then average the eight split means.
The 95\% interval uses seven degrees of freedom and a variance factor
of $1/8+n_{\rm test}/n_{\rm train}$ to account approximately for overlap
between splits. For the filtered comparisons, it is conditional on the
operating points selected by test accuracy.

\paragraph{Fine-tuned arms.} The fine-tuning and cross-encoder arms
(\S\ref{apx:pr-ft}, \S\ref{apx:pr-xenc}) use six splits (seeds $0$--$4$ and
$42$). Paired comparisons between two arms use the $\lambda$ values common
to all seed cells of both arms. We evaluate each router at its unmixed operating points. The paired difference can consequently differ from the difference of the two reported levels.

\subsection{The ladder of comparators}
\label{apx:pr-ladder}

Table~\ref{tab:pr-ladder} gives the router against each comparator at the
router's own cost, with the router randomized (``symmetric'') as in the
main text. The first row is the headline router. The other rows are three
published lookup routers re-run on the same splits.

\begin{table*}[t]
\centering\small\setlength{\tabcolsep}{3pt}
\begin{tabular}{llrrr}
\toprule
pool & router & $-$ single & $-$ mix & $-$ task policy \\
\midrule
LRB & supervised head & $+9.28$ & $+4.51$ & $+0.19$ $[-1.18,+1.56]$ \\
    & ProxRouter & --- & $+4.42$ & $-1.63$ $[-2.63,-0.64]$ \\
    & Avengers-Pro & --- & $+3.93$ & $-1.24$ $[-2.39,-0.09]$ \\
    & Shnitzer $k$NN & --- & $+1.34$ & $-6.00$ $[-8.63,-3.37]$ \\
\midrule
RB  & supervised head & $+13.85$ & $+1.63$ & $-0.17$ $[-0.57,+0.23]$ \\
    & ProxRouter & --- & $+1.75$ & $-0.44$ $[-0.84,-0.05]$ \\
    & Avengers-Pro & --- & $+2.29$ & $-0.32$ $[-0.62,-0.01]$ \\
    & Shnitzer $k$NN & --- & $-1.85$ & $-9.91$ $[-12.65,-7.17]$ \\
\bottomrule
\end{tabular}\normalsize
\caption{Router minus the best affordable single model, the mix of models
and the task policy, all budgets, router randomized ($8$ splits; $3$ seeds
for the head and Avengers-Pro, $1$ for the others). This table uses every
saved budget, without the $1$pp filter; with the filter the RB head row
reads $+1.72$ and $-0.21$ $[-0.65,+0.23]$, the values quoted in the main
text. Source: \url{baseline_ladder_results.json}.}
\label{tab:pr-ladder}
\end{table*}

Without randomization for the router, the LRB head row reads $+9.09$,
$+4.29$ and $-0.01$ $[-1.30,+1.28]$. With the task predicted from the query
(logistic regression on MiniLM, fitted on the training split) the last
column is $+0.19$ $[-1.00,+1.38]$ on LRB and $-0.12$ $[-0.33,+0.08]$ on RB.

\subsection{Equivalence, share of the gain, and variance}
\label{apx:pr-majority}

\paragraph{Equivalence.} Two one-sided tests on the eight split means of
the LRB headline, with the Nadeau--Bengio variance: $p=0.31$ at a margin of
$0.5$pp, $p=0.10$ at $1$pp, $p=0.008$ at $2$pp. On RB: $p=0.08$, $0.002$
and $<0.001$ (\url{headline_tost_8x3.json}).

\paragraph{Share of the gain.} $D=(T-H)-\tfrac12(R-H)$ per retained budget,
median over budgets, mean over splits
(Table~\ref{tab:pr-majority}). The older figure of $64\%$ $[19,112]$ in the
submitted version is a different estimator on one split.

\begin{table*}[t]
\centering\small\setlength{\tabcolsep}{3pt}
\begin{tabular}{lrrrr}
\toprule
pool & $D$ & share & $R-H$ & $R-T$ \\
\midrule
LRB & $+2.17$ $[+0.99,+3.35]$ & $98\%$ & $+4.51$ & $+0.19$ $[-1.18,+1.56]$ \\
RB  & $+1.07$ $[+0.60,+1.53]$ & $113\%$ & $+1.72$ & $-0.21$ $[-0.65,+0.23]$ \\
\bottomrule
\end{tabular}\normalsize
\caption{Share of the router's gain over the mix that the task policy
earns. ``Share'' is the median of $(T-H)/(R-H)$. $D$ is positive on $8/8$
splits of both pools. Source:
\url{p1_dollar_weighted/results/majority_variance_8x3_*.json}.}
\label{tab:pr-majority}
\end{table*}

\paragraph{Variance.} On LRB the variance of a single run across seeds is
$0.342$, the split component is $0.492$ and the variance of the split means
is $0.606$; seed noise is $19\%$ of the last ($8\%$ on RB). The $24$
single-run values of $R-T$ range from $-1.47$ to $+2.45$ on LRB ($15$
positive, $9$ negative) and from $-0.72$ to $+0.14$ on RB ($8$ positive,
$16$ negative). The LRB split means are $+0.89$, $+0.38$, $+0.20$, $-0.44$,
$+1.33$, $+0.37$, $+0.03$ and $-1.21$; within a split the three seeds span
$0.55$ to $1.90$pp.

\subsection{Budget thirds}
\label{apx:pr-thirds}

For a fit with $n$ eligible operating points, we sort by mean cost and cut
the sequence after $\lfloor n/3\rfloor$ and $\lfloor 2n/3\rfloor$ points.
Within each third we take the median of the paired differences. The
overall row uses the median over all eligible points in the same fit.
For LRB, RB and FusionBench we calculate the operating points from the
saved per-query predictions. On SPROUT we use the saved per-budget
results. The calculation for all four benchmarks is implemented in
\url{budget_thirds_8x3.py}. Table~\ref{tab:main} gives all 16 estimates.

\subsection{Partition and pricing}
\label{apx:pr-partition}

Table~\ref{tab:partition} changes the groups seen by the task policy
while preserving the dataset-macro weights. The coarse LRB partition
leaves more room for the query router. The two finer LRB partitions
give smaller point estimates.

On FusionBench, using each model's mean cost gives a gain over the task
policy of $-2.78$\,pp $[-3.54,-2.02]$ and 19.81\,pp of oracle room.
Using its cost on each query gives $-2.60$\,pp $[-3.26,-1.95]$ and
20.12\,pp of room.

\subsection{Fine-tuning}
\label{apx:pr-ft}

\paragraph{Setup.} Qwen2.5 at $1.5$B, $7$B and $14$B parameters with a
supervised head. Queries are encoded at full length; queries longer than
the context are encoded in chunks with exact chunked gradients. The
fine-tuning ladder of the submitted version truncated queries to $128$ or
$512$ tokens (LRB's SWE-bench queries have a median of $13.6$K tokens) and
is superseded by this section. Learning rates were selected on the
validation loss of one split.

\begin{table*}[t]
\centering\small\setlength{\tabcolsep}{3pt}
\begin{tabular}{lrr}
\toprule
comparison & per-query gain change & within-task AUC \\
\midrule
$7$B LoRA $-$ frozen & $+1.23$ $[-1.74,+4.20]$ & $+0.026$ \\
$14$B LoRA $-$ frozen & $+1.24$ $[-0.90,+3.39]$ & $+0.022$ \\
$7$B full FT $-$ LoRA & $-0.07$ $[-0.86,+0.73]$ & $+0.004$ \\
$7$B full FT $-$ frozen & $+0.89$ $[-0.72,+2.51]$ & $+0.029$ \\
$7$B LoRA rank $64$ $-$ rank $8$ & $-0.44$ $[-2.05,+1.17]$ & $+0.002$ \\
$14$B full FT $-$ LoRA & $-0.49$ $[-2.40,+1.41]$ & $+0.004$ \\
$14$B full FT $-$ frozen & $+0.62$ $[-1.79,+3.04]$ & $+0.026$ \\
$1.5$B full FT $-$ frozen & $+0.05$ $[-0.83,+0.92]$ & --- \\
$1.5$B full FT $-$ frozen$^{\ast}$ & $+0.14$ $[-1.01,+1.28]$ & --- \\
listwise $-$ BCE ($1.5$B FT) & $-1.68$ $[-3.33,-0.03]$ & --- \\
listwise $-$ BCE ($1.5$B frozen) & $-1.03$ $[-2.99,+0.94]$ & --- \\
\bottomrule
\end{tabular}\normalsize
\caption{Paired comparisons between fine-tuning arms on LRB ($6$ splits;
$^{\ast}$$9$ splits $\times$ $3$ seeds). FT: fine-tuning. Sources:
\url{experiments/p1_ft_scale/results/analysis_E_20261029.json},
\url{analysis_20261028.json}, \url{merged_3seed.json}.}
\label{tab:pr-ft}
\end{table*}

\begin{table}[t]
\centering\small
\begin{tabular}{@{}lr@{}}
\toprule
LRB configuration & Gain [95\% CI], pp \\
\midrule
1.5B cross-encoder & $+0.63$ $[-0.39,1.64]$ \\
7B LoRA, rank 64 & $+0.29$ $[-1.61,2.19]$ \\
7B cross-encoder, name only & $+0.51$ $[-0.83,1.84]$ \\
7B cross-encoder, $k$NN descriptor & $+0.55$ $[-0.71,1.81]$ \\
7B cross-encoder, full fine-tuning & $+0.97$ $[-0.35,2.29]$ \\
$k$NN descriptor used directly & $-1.06$ $[-2.07,-0.05]$ \\
\bottomrule
\end{tabular}
\caption{Additional LRB comparisons with the training-selected task
policy. Estimates use six splits. The last row uses nearest-neighbor
estimates of model accuracy directly to route queries.}
\label{tab:pr-additional-models}
\end{table}

\paragraph{Levels.} Tables~\ref{tab:strong} and~\ref{tab:pr-additional-models}
give the models' per-query gains
against the task policy. The within-task and relative AUC of the arms are:
$1.5$B frozen $0.635$/$0.532$; $7$B frozen $0.640$/$0.531$; $7$B LoRA
$0.666$/$0.543$; $7$B LoRA rank $64$ $0.668$/$0.542$ (gain $+0.29$
$[-1.61,+2.19]$); $7$B full fine-tuning $0.669$/$0.543$; $14$B frozen
$0.641$/$0.536$; $14$B LoRA $0.663$/$0.543$; $14$B full fine-tuning
$0.667$/$0.544$. \emph{Relative AUC} is computed per (task, model) cell as
the AUC of the de-meaned score against ``better than the query's mean
model''; it ignores cost.

\paragraph{The $14$B LoRA arm.} Its interval excludes zero ($+1.10$
$[+0.24,+1.95]$, $6/6$ splits positive). On one split, a six-epoch run
without early stopping, which was planned as a training-trend diagnostic
and has a worse validation loss than the primary three-epoch cell, gives
$-2.20$ instead of $+0.95$. Substituting it would give $+0.57$
$[-2.25,+3.39]$. We did not substitute it, because diagnostic runs were
never meant to replace cells and validation prefers the primary cell; we
report it as a post-hoc sensitivity. The interval in this single-split substitution includes zero.

\paragraph{Convergence.} Validation loss per epoch on one split: $1.5$B
full fine-tuning $0.503$, $0.491$, $0.506$, $0.514$, $0.567$, $0.613$; $7$B
LoRA $0.507$, $0.489$, $0.504$, $0.509$, $0.531$; $14$B LoRA $0.509$,
$0.489$, $0.502$, $0.514$, $0.537$, $0.550$; $7$B cross-encoder $0.522$,
$0.490$, $0.479$, $0.498$, $0.520$, $0.538$. All reach their minimum within
three epochs.

\subsection{Cross-encoders}
\label{apx:pr-xenc}

The cross-encoder reads the query together with a descriptor of the
candidate model. The \emph{capability} descriptor contains the model's
name, price rank, price per thousand queries and per-task training
accuracy; the \emph{name-only} descriptor omits the accuracies; the
\emph{$k$NN} descriptor replaces per-task accuracy by the model's accuracy
on the query's nearest training neighbours.

\begin{table*}[t]
\centering\small\setlength{\tabcolsep}{2.5pt}
\begin{tabular}{lrrr}
\toprule
comparison & gain change & within AUC & relative AUC \\
\midrule
$7$B xenc $-$ $7$B LoRA & $-0.09$ $[-1.02,+0.84]$ & $+0.030$ & $-0.017$ \\
$7$B xenc $-$ $7$B frozen & $+0.72$ $[-0.78,+2.22]$ & $+0.056$ & $-0.005$ \\
capability $-$ name-only & $+0.00$ $[-0.37,+0.38]$ & $+0.000$ & $-0.008$ \\
$k$NN descriptor $-$ capability & $-0.01$ $[-1.11,+1.09]$ & $-0.001$ & $+0.005$ \\
$1.5$B xenc $-$ $1.5$B frozen & $-0.42$ $[-1.24,+0.41]$ & $+0.037$ & $-0.009$ \\
$14$B xenc $-$ $14$B LoRA & $-0.36$ $[-1.70,+0.98]$ & $+0.032$ & $-0.010$ \\
$14$B xenc $-$ $14$B frozen & $+0.89$ $[-1.24,+3.01]$ & $+0.053$ & $-0.002$ \\
xenc full FT $-$ xenc LoRA ($7$B) & $+0.25$ $[-0.66,+1.16]$ & $+0.007$ & $+0.010$ \\
xenc full FT $-$ query-only full FT & $-0.04$ $[-0.94,+0.87]$ & $+0.033$ & $-0.008$ \\
\midrule
\multicolumn{4}{l}{\emph{RouterBench, $7$B}} \\
LoRA $-$ frozen & $+0.09$ $[-0.73,+0.90]$ & $+0.153$ & $+0.179$ \\
xenc $-$ LoRA & $+0.16$ $[-0.22,+0.53]$ & $+0.009$ & $+0.009$ \\
xenc $-$ frozen & $+0.18$ $[-0.48,+0.83]$ & $+0.162$ & $+0.188$ \\
\bottomrule
\end{tabular}\normalsize
\caption{Cross-encoder (xenc) comparisons ($6$ splits). The relative AUC of
the $7$B cross-encoder is lower than that of the query-only LoRA router
($-0.017$ $[-0.031,-0.003]$). Sources:
\url{analysis_E_20261029.json}, \url{analysis_K_20261029.json}.}
\label{tab:pr-xenc}
\end{table*}

The accuracy matrix of the $k$NN descriptor used directly as a router is
below the task policy ($-1.06$ $[-2.07,-0.05]$). On RB fine-tuning does
learn which model is better (relative AUC about $0.70$ against $0.52$ for
the frozen encoder), and the per-query gain still does not rise. We have
no tested explanation; an earlier analysis found that much of RB's
model-relative signal on multiple-choice tasks follows the position of the
correct option.

\subsection{Planted-signal calibration of the estimator}
\label{apx:pr-calib}

To see what the estimator reports when a signal exists, we replaced the
router's scores on each split's test set by synthetic scores and ran the
same code (Table~\ref{tab:pr-calib}). Construction (a) adds a fraction
$\beta$ of each model's true outcome to a noisy task prior. Construction
(c) adds only the query's difficulty (the mean outcome over models), which
is the same for every model.

\begin{table*}[t]
\centering\small\setlength{\tabcolsep}{3pt}
\begin{tabular}{llrrr}
\toprule
signal & $\beta$ & within AUC & relative AUC & per-query gain \\
\midrule
(a) per-model & $0.5$ & $0.631$ & $0.600$ & $+0.12$ $[-1.42,+1.66]$ \\
 & $0.75$ & $0.694$ & $0.647$ & $+3.18$ $[+1.72,+4.65]$ \\
 & $1.0$ & $0.751$ & $0.691$ & $+5.94$ $[+5.06,+6.82]$ \\
 & $2.0$ & $0.911$ & $0.825$ & $+14.03$ $[+12.61,+15.45]$ \\
(c) difficulty & $2.0$ & $0.703$ & $0.499$ & none retained$^{\ast}$ \\
 & $8.0$ & $0.863$ & $0.499$ & $-7.26$ $[-8.18,-6.33]$ \\
\bottomrule
\end{tabular}\normalsize
\caption{Planted signals on LRB. $^{\ast}$Budgets are retained on one split
only, where the value is $-7.6$. At small $\beta$ construction (a) is below
the task prior because of its added noise ($-3.71$ at $\beta=0.25$), so the
mapping from AUC to gain depends on the construction. On RB a planted
signal with relative AUC $0.70$ gives $+3.76$ $[+2.67,+4.85]$. Source:
\url{calib_I_LRB_20261029.json}, \url{calib_I_RB_20261029.json}.}
\label{tab:pr-calib}
\end{table*}

\subsection{Open-source routers}
\label{apx:pr-open}

\paragraph{Setup.} Same eight splits; MiniLM features, L2-normalized; all
fitting and tuning on training rows; comparator: the task policy with the
task predicted out of split. SaveRouter and CARROT use their official
code. EquiRouter, OmniRouter, UniRoute, RouteFM and Causal RM-Softmax use
the ORBIT collection (third-party reimplementations with default settings,
one seed per split; RouteFM runs its released checkpoint with its own
encoder). EmbedLLM and GraphRouter use the LLMRouterBench authors' adaptors,
with the checkpoint selected on $10\%$ of the training rows.
MODEL-SAT uses the LLMRouterBench reproduction (Qwen2.5-$7$B, full
fine-tuning); queries above $2{,}048$ tokens are cut to the first $1{,}536$
and last $512$ tokens ($4.3\%$ of queries). Raising the cut to $6{,}144$
tokens on one split gives $+0.89$ against $+1.34$pp, within run-to-run
noise.

\paragraph{Results.} Table~\ref{tab:strong} gives the main rows. SaveRouter's
variants on LRB: with dense instead of TF-IDF residual features $+1.15$
$[+0.52,+1.77]$; its task-only arm $-0.22$ $[-0.88,+0.44]$. With a
Bonferroni correction for about $20$ router $\times$ pool tests the LRB
interval is $[-1.04,+3.33]$. On RB the three variants give $-0.01$
$[-0.24,+0.23]$, $-0.59$ $[-0.79,-0.38]$ and $-2.79$ $[-3.19,-2.39]$; on
FusionBench the official variant gives $-0.18$ $[-0.65,+0.28]$ and on
SPROUT $-1.26$ $[-2.53,+0.02]$. SaveRouter shrinks task-group means and
adds one ridge regression per model on the residual, pooled across tasks;
a per-task ridge on the same embeddings gives $-0.29$. An audit finds
$0.013\%$ duplicated queries, and the gain is on non-duplicated rows.

The RB intervals of the other routers are: Causal RM-Softmax
$[-0.07,+0.34]$, OmniRouter $[-1.13,+0.16]$, EmbedLLM $[-1.22,+0.07]$,
UniRoute $[-0.28,+0.24]$, CARROT $[-0.62,-0.10]$, GraphRouter
$[-5.55,-4.02]$, EquiRouter $[-3.30,-0.30]$, RouteFM $[-3.55,-1.68]$.
GraphRouter on LRB, EquiRouter and RouteFM on both pools and Causal
RM-Softmax on RB are aggregated over all budgets, because fewer than eight
splits have a budget where they beat the mix by $1$pp.

\paragraph{Convergence.} At twice the default epochs on LRB the estimates changed as follows. Causal
RM-Softmax $+0.24\to+0.49$, OmniRouter $+0.32\to+0.69$, UniRoute
$-1.15\to-1.67$, EquiRouter $-4.29\to-6.33$ (all-budget aggregates).
GraphRouter moved by more than $0.5$pp on three splits at twice the
epochs, so all eight splits were re-run and the doubled-epoch value
($-4.27$; default $-5.06$) is reported. GraphRouter's training is not
bit-reproducible (about $1$pp between runs).

\subsection{PROTEUS}
\label{apx:pr-proteus}

We reimplemented PROTEUS from the paper ($22$ runs, $7$ recipes for the
performance head). The public RouterBench files lack two of the paper's
datasets (MATH and HumanEval); the zero-shot file matches the paper's
reference numbers (query oracle $91.1\%$ against $91.4\%$). On this data
the best single model (GPT-4) reaches $78.2\%$, the task oracle at any cost
$78.8\%$, the train-selected task policy $78.3\%$.

Choosing the model with the highest predicted score from each query-only head
gave 77.8--78.4\% accuracy on held-out queries. The higher-accuracy
trained policies reported in Section~\ref{sec:stronger} reached
77.4--78.4\% at \$3.2--3.3 per thousand queries. As diagnostics,
scoring with the known outcomes or testing a head on its own training
rows could produce 88--91\% at \$0.2--0.5 per thousand. The latter
head scored 62--68\% on held-out rows. None of our held-out runs
reproduced the published operating point. Differences in datasets and
implementations preclude an inference about its cause.

\subsection{Repeated-generation audits of the room}
\label{apx:pr-repeat}

\paragraph{Cross-fit on the original samples.} The submitted version
re-sampled $3$ LRB models $5$ times on $300$ GPQA and MMLU-Pro queries and
reported that the room of the $5$-draw mean is $86.8\%$ of the room of a
fresh single draw. That estimator selects and scores on the same draws. A
cross-fitted estimator on the same samples (select the best model per
query on $s$ draws, score it on the others) keeps $39\%$ ($s=1$), $55\%$
$[41,70]$ ($s=2$), $62\%$ ($s=3$) and $66\%$ $[49,83]$ ($s=4$)
(\url{experiments/p1_noise_crossfit}).

\paragraph{New pool.} $300$ questions (MMLU-Pro, GPQA-Diamond, MATH-500,
AIME), $13$ current models, $10$ generations each
(Table~\ref{tab:pr-repeat}). The tie-break between equally good models was
fixed in advance (cheaper model); a second tie-break (better model on the
task) was added after seeing the results and is labelled post hoc.

\begin{table*}[t]
\centering\small\setlength{\tabcolsep}{3pt}
\begin{tabular}{lrrr}
\toprule
models allowed & single draw & cross-fit & cross-fit, post hoc \\
\midrule
$13$ (all) & $+3.61$ & $-4.28$ $[-5.94,-2.67]$ & $+0.94$ $[+0.06,+1.83]$ \\
$12$ & $+10.00$ & $-0.22$ $[-2.00,+2.97]$ & $+3.00$ $[+1.25,+5.86]$ \\
$9$ & $+9.72$ & $+0.17$ $[-2.00,+2.67]$ & $+2.72$ $[+0.94,+5.03]$ \\
$4$ & $+7.50$ & $-0.56$ $[-2.50,+1.47]$ & $+2.64$ $[+1.03,+4.22]$ \\
\bottomrule
\end{tabular}\normalsize
\caption{Room on a new $13$-model pool: on one draw, and cross-fitted
(select on $5$ generations, score on the other $5$). With all $13$ models
one expensive model is best on every task and little room exists. Source:
\url{experiments/p1_repeat_oracle}.}
\label{tab:pr-repeat}
\end{table*}

\paragraph{LRB questions and graders.} $469$ LRB questions with LRB's
prompts, graders and temperature ($0.2$), current versions of $6$ of LRB's
model families ($1$ exact model, $5$ successors), $10$ draws. With $2$ to
$6$ models allowed, the mean single-draw room is $5.03$, $8.67$, $9.60$,
$10.09$ and $4.76$; the cross-fit keeps $0.36$ $[0.19,0.54]$, $0.39$
$[0.25,0.52]$, $0.41$ $[0.30,0.57]$, $0.51$ $[0.38,0.66]$ and $0.44$
$[0.26,0.64]$ of it. The estimator of the submitted version ($5$-draw mean
over a fresh draw) gives $0.84$ to $0.96$ on the same data, close to the
$87\%$ it gave originally. This is not LRB's own pool and does not
re-estimate LRB's room (\url{experiments/p1_repeat_oracle_lrb}).

\subsection{ORB-mixed and dollar weights}
\label{apx:pr-orb}

\paragraph{ORB-mixed.} The pool is rerun with its original protocol
(MiniLM logistic router, realized-cost accounting) on four arms
(Table~\ref{tab:pr-orb}).

\begin{table*}[t]
\centering\small\setlength{\tabcolsep}{3pt}
\begin{tabular}{lrrrr}
\toprule
arm & models & subsets & submitted split & $8$ re-draws \\
\midrule
full & $17$ & $8$ & $+3.35$ & $+1.51$ $[-0.17,+3.19]$ \\
frontier models only & $13$ & $8$ & $+3.35$ & $+1.50$ $[-0.30,+3.30]$ \\
subsets shared with LRB & $17$ & $5$ & $+0.40$ & $-1.87$ $[-4.77,+1.03]$ \\
both restrictions & $13$ & $5$ & $+0.40$ & $-1.38$ $[-3.78,+1.02]$ \\
\bottomrule
\end{tabular}\normalsize
\caption{What drives the ORB-mixed value. Source:
\url{experiments/p1_orb_pool_ablation}.}
\label{tab:pr-orb}
\end{table*}

\paragraph{Dollar weights.} With task $d$ weighted by $n_d S_d$, where
$S_d$ is the mean spread between the most and least expensive model on the
task's training queries, the per-query gain is $-0.51$ on LRB and $+0.11$
on RB (router randomized; split-bootstrap intervals $[-0.72,-0.26]$ and
$[+0.01,+0.20]$). With weights $S_d$ alone it is $+0.02$ and $-2.32$
(\url{symmetric_dollar_8x3.json}).

\subsection{Comparison with the original protocol}
\label{apx:pr-corrections}

On the original LRB split, the standardizer and PCA were fitted to the
8,710 training queries and applied to the 3,738 test queries. A new
split moves some of those original training queries into the test set,
so each redraw requires a new fit of both transforms. On the original
split the router's gain over the task policy was $+1.58$\,pp with only
the comparator randomized, $+2.00$\,pp with both policies randomized,
and $+1.71$\,pp under realized-cost accounting. Eight refits on that
split gave $+0.62\pm0.50$\,pp under the last convention. Table~\ref{tab:main}
gives the repeated-holdout interval for the eight new splits.

Table~\ref{tab:crosswalk} distinguishes the routing heads from the
MiniLM diagnostic MLP whose original test accuracies were 66.0\% on LRB
and 75.1\% on RB. All policies and oracles on these two benchmarks use
model-mean prices. Appendix~\ref{apx:pr-repeat} reports both the
same-draw and the cross-fitted estimates of oracle room, and
Appendix~\ref{apx:pr-orb} quantifies the overlap of ORB-mixed with LRB.

\subsection{Disclosed deviations}
\label{apx:pr-deviations}

The $14$B full fine-tuning ran on $4$ GPUs instead of the planned $8$ (same
gradients up to summation order). The $1.5$B frozen arm has two seeds on
one split. While monitoring a job we saw a test-set diagnostic of one
non-selected $14$B cross-encoder cell; learning rates were still selected
on validation loss only. A rule added during the runs (re-run any cell that
selects its last epoch with six epochs, and substitute it) was withdrawn
thirty minutes later, before any re-run finished, because the last-epoch
minimum is produced by the learning-rate schedule; no cell was replaced.
In the open-router comparison the plan named both the $1$pp-filtered and
the all-budget aggregate as primary; both are reported.

\section{Proofs}
\label{apx:proofs}
\begin{proposition}[Between-task and within-task oracle gain]\label{prop:decomp}
At a common mean cost, the query oracle's gain over the best fixed
mixture is the sum of the task oracle's gain over that mixture and the
query oracle's gain over the task oracle. Both terms are nonnegative.
\end{proposition}
A task policy can use a fixed model for every task, and a per-query
policy can use any task policy. Allowing randomization preserves these
inclusions at every budget. Subtracting the oracle accuracies gives the
identity in Section~\ref{sec:framework}. The same argument applies
without a cost constraint. By the law of total expectation
$\mathbb{E}_x[\cdot]=\mathbb{E}_t\mathbb{E}_{x\mid t}[\cdot]$, so
$\mathrm{ORC}=\mathbb{E}_t\mathbb{E}_{x\mid t}\max_m c_m$. Adding and
subtracting $\mathrm{TASK}=\mathbb{E}_t\max_m\mathbb{E}_{x\mid t}c_m$
gives $\mathrm{ORC}-\mathrm{BS}=(\mathrm{TASK}-\mathrm{BS})+(\mathrm{ORC}-\mathrm{TASK})$.
The within-task term $\mathrm{ORC}-\mathrm{TASK}=\mathbb{E}_t[\mathbb{E}_{x\mid t}\max_m c_m-\max_m\mathbb{E}_{x\mid t}c_m]\ge0$
since the maximum of means is at most the mean of the maximum. \qed

\smallskip
\noindent\textbf{Normalized utility (used by form (b) below).} Fix $\lambda$
and write $u_m=c_m-\lambda\,\mathrm{cost}_m$. Since $c_m\in[0,1]$ and
$\mathrm{cost}_m$ is a model-level constant, $u_m$ ranges over an interval of
width $R_\lambda=1+\lambda\max_m\mathrm{cost}_m$. The \emph{normalized}
utility is $\tilde u_m=(u_m+\lambda\max_m\mathrm{cost}_m)/R_\lambda\in[0,1]$;
it is an affine, $\phi$-independent relabelling of $u_m$, so it induces the
same argmax and the same routing decisions. Form (b) is stated for $\tilde u$,
which is why its right-hand side carries no range factor; the unnormalized
statement is form (b) multiplied by $R_\lambda$, recorded in Remark~(iii).

\begin{proposition}[Within-task gain is bounded by the information a
fixed representation carries]\label{prop:info}
Let $C(x)=(c_1(x),\dots,c_M(x))\in[0,1]^M$ be the per-model correctness
profile of query $x$. For \emph{any} router that selects a model
$\hat m(\phi(x))$ using only a representation $\phi(x)$---whatever
per-query target it was trained on---the within-task gain over the
per-task-best comparator is bounded by the conditional mutual information
between $\phi$ and that profile (Pinsker requires nats; measured values are
reported in bits and converted). \emph{(a) Accuracy-only form}, whose
comparator is the per-task accuracy-best fixed model:
\[
\mathbb{E}_t\!\big[\mathbb{E}_{x\mid t}c_{\hat m(\phi(x))}-\max_m\mathbb{E}_{x\mid t}c_m\big]\le\sqrt{\tfrac{1}{2}\,I(\phi(X);C(X)\mid T)}.
\]
\emph{(b) Cost-aware form}, whose comparator is
$\textsc{taskorc}_\lambda$ of Prop.~\ref{prop:decomp}, i.e.\ the per-task
best model under the \emph{normalized} utility $\tilde u_m$ defined above:
\begin{multline*}
\mathbb{E}_t\!\big[\mathbb{E}_{x\mid t}\tilde u_{\hat m(\phi(x))}-\max_m\mathbb{E}_{x\mid t}\tilde u_m\big]\\
\le\sqrt{\tfrac{1}{2}\,I(\phi(X);C(X)\mid T)},
\end{multline*}
i.e.\ exactly the same right-hand side as (a). The reason nothing is lost is
that $u_m$ is an affine, $\phi$-independent relabelling of $c_m$, so no
information about the cost term can be gained from $\phi$; normalizing removes
the only residual difference, the payoff \emph{range}. In unnormalized units
the same statement reads
$\mathbb{E}_t\Delta^u_t\le R_\lambda\sqrt{\tfrac12 I(\phi;C\mid T)}$ with
$R_\lambda=1+\lambda\max_m\mathrm{cost}_m$, which we do not track because the
bound is used only qualitatively (Remark~(iii) states the same inequality with
$I(\phi;(C,\mathrm{cost})\mid T)$ on the right, which is weaker but never
smaller: $\mathrm{cost}$ is a model-level constant, so
$I(\phi;(C,\mathrm{cost})\mid T)=I(\phi;C\mid T)$ here). Form (b) is the one that
matches the decomposition; (a) is stated because it is what the proof
establishes directly and what the accuracy-only estimands of
App.~\ref{apx:costdecomp} use.
In particular the gain is $0$ when $I(\phi;C\mid T)=0$ and grows at most as
$\sqrt{I}$. This proposition is stated here rather than in the main text
because it does \emph{no} quantitative work: see Remark (v) below, and
\S3 of the main paper, where we note that we substitute no measured value
into it.
\end{proposition}

\noindent\emph{Proof.} Fix a task $t$ and bound the
within-task gain $\Delta_t=\mathbb{E}_{x\mid t}[c_{\hat m(\phi(x))}]-\max_m\mathbb{E}_{x\mid t}c_m$,
where $C(x)=(c_1(x),\dots,c_M(x))\in[0,1]^M$ is the correctness profile and
the $\phi$-router scores models through $\phi(x)$ only. For each model
$m$ define the function $g_m(C)=c_m\in[0,1]$. The router's expected
correctness is
$\mathbb{E}_\phi\,\mathbb{E}[\,g_{\hat m(\phi)}(C)\mid\phi\,]$, an average
under the \emph{conditional} laws $P_{C\mid\phi,t}$; the best
$\phi$-blind fixed model uses the \emph{marginal} $P_{C\mid t}$, attaining
$\max_m\mathbb{E}_{C\mid t}[g_m(C)]$. Since each $g_m\in[0,1]$, for any
fixed $\phi$ and any chosen $m$,
$\big|\mathbb{E}_{C\mid\phi,t}g_m-\mathbb{E}_{C\mid t}g_m\big|\le
\mathrm{TV}\!\big(P_{C\mid\phi,t},P_{C\mid t}\big)$
(a $[0,1]$ payoff moves by at most $\mathrm{TV}$ when its integrating law
moves by $\mathrm{TV}$). Hence the per-$\phi$ advantage of acting on the
conditional rather than the marginal profile is at most
$\mathrm{TV}(P_{C\mid\phi,t},P_{C\mid t})$, and averaging over $\phi$,
$\Delta_t\le\mathbb{E}_\phi\,\mathrm{TV}\!\big(P_{C\mid\phi,t},P_{C\mid t}\big)
=\mathrm{TV}\!\big(P_{\phi,C\mid t},\,P_{\phi\mid t}P_{C\mid t}\big)$.
Pinsker's inequality~\citep{coverthomas} gives
$\mathrm{TV}\le\sqrt{\tfrac12\,\mathrm{KL}(P_{\phi,C\mid t}\,\|\,P_{\phi\mid t}P_{C\mid t})}=\sqrt{\tfrac12 I(\phi;C\mid T{=}t)}$,
the KL of a joint from the product of marginals being exactly the
conditional mutual information. Averaging over $t$ and applying Jensen
($\mathbb{E}\sqrt{\cdot}\le\sqrt{\mathbb{E}\,\cdot}$) yields
$\mathbb{E}_t\Delta_t\le\sqrt{\tfrac12 I(\phi(X);C(X)\mid T)}$. At
$I(\phi;C\mid T)=0$ the joint equals the product, $\phi\perp C\mid t$, and
$\Delta_t\le0$. Because the gain depends on the conditional means
$\mathbb{E}[c_m\mid\phi]$, the relevant quantity is the information about
the \emph{profile} $C$; a single best-model label $M^\star(x)$ is a
deterministic function of $(C,\mathrm{cost})$, so $I(\phi;M^\star\mid T)\le I(\phi;(C,\mathrm{cost})\mid
T)$ and a label target gives only a \emph{lower} bound on the controlling
information---we therefore bound and measure $I(\phi;C\mid T)$. The bound
is a property of the data and of $\phi$'s information content: for a
\emph{fixed} $\phi$, no amount of capacity in the \emph{decoder} that maps
$\phi$ to a routing decision can raise the within-task gain above
$\sqrt{\tfrac12 I(\phi;C\mid T)}$.

\smallskip
\noindent\emph{Form (b).} The argument above is stated for the payoffs
$g_m(C)=c_m$, giving the accuracy-only comparator $\max_m\mathbb{E}c_m$.
For the cost-aware comparator, take $\tilde g_m(C)=u_m=c_m-\lambda\,\mathrm{cost}_m$.
Under the model-level cost constant used throughout (App.~\ref{apx:costdecomp}),
$\mathrm{cost}_m$ does not depend on $x$, so $\tilde g_m$ is $g_m$ shifted by a
constant that is the same under $P_{C\mid\phi,t}$ and $P_{C\mid t}$: the
shift cancels in the difference
$\mathbb{E}_{C\mid\phi,t}\tilde g_m-\mathbb{E}_{C\mid t}\tilde g_m
=\mathbb{E}_{C\mid\phi,t}g_m-\mathbb{E}_{C\mid t}g_m$, so the TV step is
unchanged and every subsequent step goes through verbatim with $u$ in place
of $c$. The payoffs now lie in $[-\lambda\max_m\mathrm{cost}_m,1]$, an
interval of width $R_\lambda$, rather than $[0,1]$. Dividing by $R_\lambda$
is exactly the normalization $\tilde u$ defined before the proposition, and
$\tilde u_m\in[0,1]$, so the TV argument applies to $\tilde u$ unchanged and
gives (b) as stated; multiplying back through by $R_\lambda$ gives the
unnormalized form. This is why the two forms share a right-hand side: $\phi$
can carry information about $C$ but there is nothing left to learn about a
per-model constant.
\qed

\smallskip
\noindent\textbf{What the bound does \emph{not} say.} It is not a
statement about encoder capacity. A larger or better-trained encoder
computes a \emph{different} $\phi$, with its own---possibly
larger---$I(\phi;C\mid T)$, so the bound cannot rule out that some
representation carries more within-task information than the ones we
measure---and the capacity ladder (Table~\ref{tab:ft}) reports exactly that: a
probe-AUC lift from scaling the encoder ($0.78\!\to\!0.82$) with no
accompanying macro gain. The bound localises our
negative result rather than universalising it: given the representations
tested, the failure is not a decoder-capacity failure, which is what
Table~\ref{tab:ft} and the fine-tuning sweep of App.~\ref{apx:ftsweep}
test directly. The empirical claim that the extra encoder information does
not \emph{transduce} into macro gain is measured, not proved.

\smallskip
\noindent\textbf{Remark (scope, addressing common questions).}
(i) \emph{Range of $C$.} The proof needs only $c_m\in[0,1]$; $c_m$ may be
a binary correctness indicator or a bounded benchmark score, and---since
only boundedness is used---$c_m$ may be an \emph{expected} correctness
estimated from repeated samples (as in the ladder control,
Appendix~\ref{apx:ladder}), not a single draw. (ii) \emph{No dependence on
$M$.} The TV step bounds a single chosen model's payoff shift, so the
constant $\tfrac12$ and the bound are independent of the number of models
$M$; only the constant does not grow with $M$. (iii) \emph{Cost-aware
utility.} For $u_m=c_m-\lambda\,\mathrm{cost}_m$, rescale $u_m$ to $[0,1]$
by its ($\lambda$-dependent) range; the identical argument gives
$\mathbb{E}_t\Delta_t^{u}\le R_\lambda\sqrt{\tfrac12 I(\phi;(C,\mathrm{cost})\mid T)}$
with $R_\lambda$ the range, which we do not track since the bound is used
only qualitatively. (iv) \emph{Continuous $\phi$, finite $C$.} $I(\phi;C\mid T)$
with continuous $\phi$ and finite $C$ is finite and equals
$H(C\mid T)-H(C\mid\phi,T)$; empirically we estimate the variational lower
bound $H(C\mid T)-\mathrm{CE}$ with a cross-fit classifier
$\hat P(C\mid\phi)$ (Appendix~\ref{apx:mi-robust}), which is why every
reported value is a \emph{lower} bound. (v) \emph{Why $M^\star$.} $M^\star$
(cheapest-correct) is the deployed decision, so its recoverability is the
operationally relevant quantity; as shown above it lower-bounds the
controlling $I(\phi;(C,\mathrm{cost})\mid T)$, so a small recovered
$I(\phi;M^\star\mid T)$ is evidence \emph{for}, never against, the claim.
Figure~\ref{fig:bound} sketches what the bound measures.

\begin{figure}[t]
\centering
\begin{tikzpicture}[font=\footnotesize]
  \node[draw,rounded corners,inner sep=4pt,align=center,fill=gray!4,dashed] (marg) at (0,0)
     {\textbf{baseline:}\\marginal $P(C)$};
  \node[draw,circle,inner sep=1pt,align=center,fill=cbar!18,minimum size=12mm] (phi) at (3.0,0)
     {condition\\on $\phi$};
  \node[draw,rounded corners,inner sep=3pt,align=center,fill=cbar!12]  (cA) at (5.9,1.25)
     {query $x_1$\\$P(C\!\mid\!\phi(x_1))$};
  \node[draw,rounded corners,inner sep=3pt,align=center,fill=cbarhi!12](cB) at (5.9,-1.25)
     {query $x_2$\\$P(C\!\mid\!\phi(x_2))$};
  \draw[-{Latex[length=2mm]},thick] (phi) to[out=60,in=180] (cA.west);
  \draw[-{Latex[length=2mm]},thick] (phi) to[out=-60,in=180] (cB.west);
  \draw[gray!45,dashed] (marg) -- (phi);
  \hist{-0.38}{-1.45}{0.6}{0.5}{0.55}{cgray}
  \node[font=\scriptsize\itshape,gray!45!black] at (0,-1.7) {one fixed model};
  \hist{5.2}{2.05}{0.9}{0.3}{0.4}{cbar}
  \hist{5.2}{-2.6}{0.25}{0.45}{0.95}{cbarhi}
\end{tikzpicture}
\[
\text{gain}\;\le\;\underbrace{\mathrm{TV}\!\big(P(C\!\mid\!\phi),P(C)\big)}_{\text{how far }\phi\text{ splits the law}}\;\le\;\sqrt{\tfrac12\,I(\phi;C\mid T)}
\]
\caption{\textbf{Information bound (Prop.~\ref{prop:info}).} Bars are the
correctness profile $C=(c_1,\dots,c_M)$: one height per model. The
baseline (dashed, grey) is the marginal $P(C)$---what a router knowing
nothing must use, i.e.\ one fixed model. Conditioning on the query
$\phi$ splits this into per-query laws $P(C\!\mid\!\phi)$---two example
queries $x_1,x_2$ shift the profile in different directions
(top/bottom), each compared against the same dashed baseline. The gain is at most how far $\phi$
moves the conditional from the marginal (total variation), which Pinsker
converts to $\sqrt{\tfrac12 I(\phi;C\mid T)}$: profiles shift
$\Rightarrow$ room to route; no shift ($I{=}0$) $\Rightarrow$ gain
$0$---independent of model capacity.}
\label{fig:bound}
\end{figure}

\section{Cost-aware value decomposition (details)}
\label{apx:costdecomp}
On the original split, matching the router's cost to the task-policy
envelope gave a gain of $+1.58$\,pp on LRB. Also allowing the router to
mix its operating points gave $+2.00$\,pp. The original dataset
bootstrap conditioned on this split and the fitted router. The
equivalence margin of 3.77\,pp under realized-cost accounting also
applies to this split. Appendix~\ref{apx:pr-majority} reports the tests
for Table~\ref{tab:main} across splits and training seeds.

The table below collects every policy class and every ratio in one
place, since the distinctions between them---in particular
$\textsc{taskpol}$ vs.\ $\textsc{taskorc}$, and realized-gain vs.\
oracle-room share---carry the accounting.
Figure~\ref{fig:waterfall} then redraws the decomposition as a waterfall; the
rest of this appendix gives the accounting behind it.

\begin{table*}[tbp]
\centering\footnotesize
{\raggedright\textbf{Notation.} All values are macro AvgAcc under the utility
$u_m=c_m-\lambda\,\mathrm{cost}_m$; $t$ indexes tasks, $x$ queries, $m$ pool
models. Both task policies use the task label. The training-selected
policy can use a supplied label, or predict one from the question as in
Section~\ref{sec:headline}. The task oracle selects each model with
evaluation outcomes.\par}
\medskip
\setlength{\tabcolsep}{4pt}
\begin{tabular}{@{}llp{8.4cm}@{}}
\toprule
symbol & definition & role \\
\midrule
$\textsc{bs}_\lambda$ & $\max_m\mathbb{E}_x u_m$
  & best single model; the baseline every gain is measured from \\
$\textsc{rtr}_\lambda$ & the deployed query router
  & what a router actually delivers \\
$\textsc{taskpol}_\lambda$ & per-task best, \emph{train}-selected
  & one training-selected model per task, assigned here by the observed task label \\
$\textsc{taskorc}_\lambda$ & $\mathbb{E}_t\max_m\mathbb{E}_{x\mid t}u_m$
  & per-task best, \emph{eval}-selected; upper limit of between-task value \\
$\textsc{orc}_\lambda$ & $\mathbb{E}_x\max_m u_m$
  & per-query oracle \\
\midrule
router gain & $\textsc{rtr}-\textsc{bs}$
  & the value delivered \\
between-task & $\textsc{taskorc}-\textsc{bs}$
  & cost-tier matching \\
within-task value & $\textsc{orc}-\textsc{taskorc}$
  & the \emph{room}: what per-query re-ranking could add \\
\textbf{within-task resid.} & $\textsc{rtr}-\textsc{taskpol}$
  & \textbf{the headline}: what the router adds over a per-task policy at one
    budget \\
\midrule
realized-gain share & term\,/\,$(\textsc{rtr}-\textsc{bs})$
  & how the delivered value is composed; may exceed $100\%$ \\
oracle-room share & term\,/\,$(\textsc{orc}-\textsc{bs})$
  & how the available value is composed; $\le100\%$ \\
\bottomrule
\end{tabular}
\end{table*}
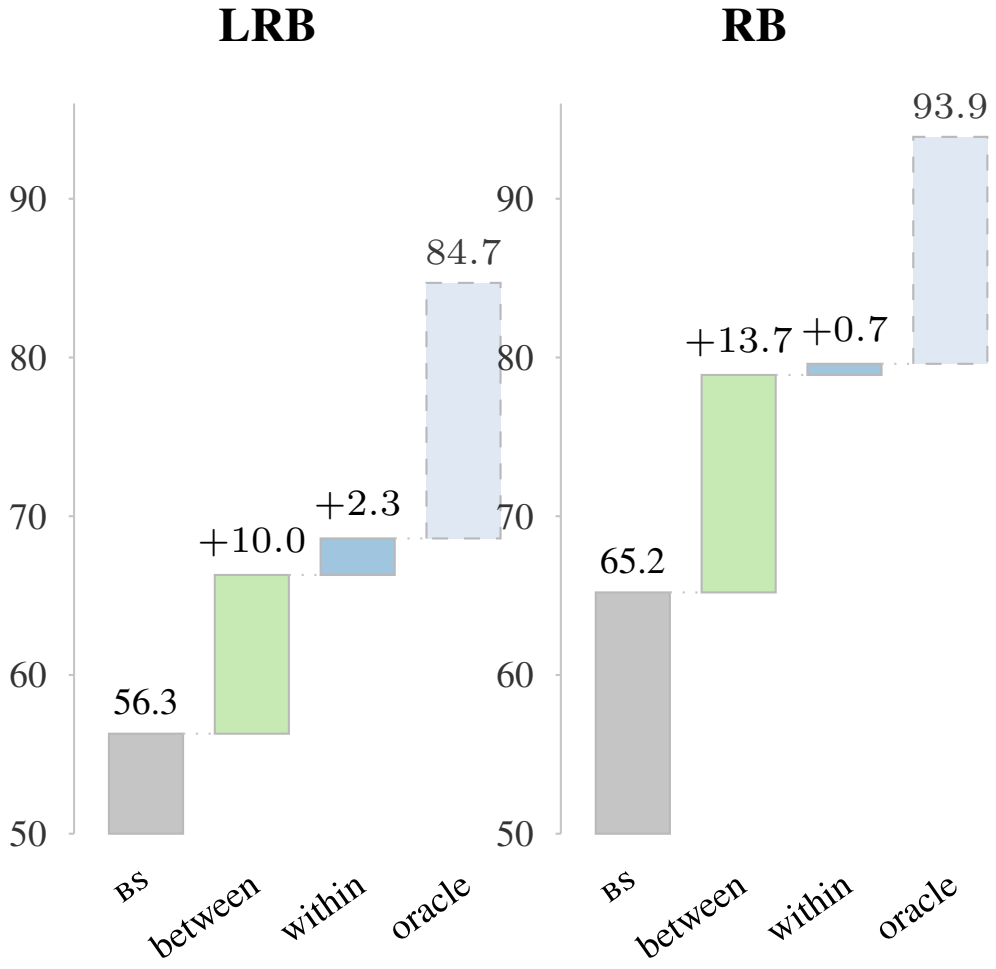
\begin{figure}[t]
\centering
\begin{tikzpicture}[font=\footnotesize,x=0.70cm,y=0.105cm]
\foreach \pool/\dx/\bs/\tp/\rt/\orc in {LRB/0/56.3/66.3/68.6/84.7,
                                        RB/4.60/65.2/78.9/79.6/93.9}{
  \begin{scope}[shift={(\dx,0)}]
    \draw[gray!45] (-0.28,50) -- (-0.28,96);
    \foreach \y in {50,60,70,80,90}{
      \draw[gray!45] (-0.33,\y) -- (-0.28,\y);
      \node[anchor=east,font=\scriptsize,gray!40!black] at (-0.36,\y) {\y};}
    \node[font=\footnotesize\bfseries] at (1.55,101) {\pool};
    \fill[cgray!55]   (0.05,50) rectangle (0.75,\bs);
    \fill[cbetween]   (1.05,\bs) rectangle (1.75,\tp);
    \fill[cwithin!45] (2.05,\tp) rectangle (2.75,\rt);
    \fill[cbarhi!14]  (3.05,\rt) rectangle (3.75,\orc);
    \draw[gray!55] (0.05,50) rectangle (0.75,\bs);
    \draw[gray!55] (1.05,\bs) rectangle (1.75,\tp);
    \draw[gray!55] (2.05,\tp) rectangle (2.75,\rt);
    \draw[gray!55,dashed] (3.05,\rt) rectangle (3.75,\orc);
    \draw[gray!45,dotted] (0.75,\bs) -- (1.05,\bs);
    \draw[gray!45,dotted] (1.75,\tp) -- (2.05,\tp);
    \draw[gray!45,dotted] (2.75,\rt) -- (3.05,\rt);
    \node[anchor=south,font=\scriptsize] at (0.4,\bs) {\bs};
    \node[anchor=south,font=\scriptsize] at (1.4,\tp) {$+$\pgfmathparse{\tp-\bs}\pgfmathprintnumber[fixed,fixed zerofill,precision=1]{\pgfmathresult}};
    \node[anchor=south,font=\scriptsize] at (2.4,\rt) {$+$\pgfmathparse{\rt-\tp}\pgfmathprintnumber[fixed,fixed zerofill,precision=1]{\pgfmathresult}};
    \node[anchor=south,font=\scriptsize,gray!45!black] at (3.4,\orc) {$\orc$};
    \foreach \i/\lab in {0.4/{\textsc{bs}}, 1.4/{between}, 2.4/{within}, 3.4/{oracle}}{
      \node[anchor=north,font=\scriptsize,rotate=35,anchor=north east] at (\i,49.4) {\lab};}
  \end{scope}}
\end{tikzpicture}
\caption{\textbf{The decomposition as a waterfall}, redrawn from the
\emph{realized}-cost accounting of Table~\ref{tab:budget}---no new
numbers. Left bar: cost-matched best single model (\textsc{bs}). Second:
the \emph{between-task} step to the train-selected per-task policy. Third:
the \emph{within-task} residual the learned router adds on top. Dashed:
the room to the per-query oracle that no method here reaches. On both
pools the second bar is most of the climb and the third is a sliver, which
is the paper's claim in one picture. Bar widths carry no meaning; the axis
is macro AvgAcc (\%), truncated at $50$.}
\label{fig:waterfall}
\end{figure}

\paragraph{Two shares, two denominators.} Two distinct ratios could each
be called the between-task ``share'', and we keep them apart by name
throughout both documents. The \textbf{realized-gain share} of a
term divides it by the router's own gain
$\textsc{rtr}_\lambda-\textsc{bs}_\lambda$ and answers \emph{how the value
a router actually delivered is composed}; the \textbf{oracle-room share}
divides by $\textsc{orc}_\lambda-\textsc{bs}_\lambda$ and answers \emph{how
the value available is composed}. Composition percentages in this single-split analysis are
realized-gain shares unless indicated otherwise, which is also why some exceed
$100\%$: when a router recovers less than the train-selected
$\textsc{taskpol}$, the between-task term is larger than the gain it is
divided by. An oracle-room share cannot exceed $100\%$, since both its
terms are nonnegative by Proposition~\ref{prop:decomp}. The two answer
different questions and we report the realized one because it is the one a
practitioner faces: a router that could have captured more is still only
credited with what it captured.

\paragraph{The mixing hull: what the fixed-budget comparator is.} The
main text's headline accounting compares every policy class at one
\$/query, which requires a comparator defined at \emph{arbitrary} budgets,
not just at the $M$ discrete costs the fixed models happen to occupy. We
use the standard device: allow randomization between complete policies.
A policy class $\Pi$ contributes the finite point set
$\{(\mathbb{E}\,\mathrm{cost}(\pi),\,\mathrm{AvgAcc}(\pi)):\pi\in\Pi\}$;
mixing $\pi_1$ with probability $\alpha$ and $\pi_2$ with $1-\alpha$
attains exactly the segment between their two points, because both
coordinates are expectations and hence affine in $\alpha$. The set of
attainable pairs is therefore the convex hull of the point set, and the
best accuracy at budget $c^\star$ is its \textbf{upper concave envelope}
evaluated at $c^\star$, with money allowed to go unspent (the envelope is
made monotone by taking $\max$ over all $c\le c^\star$).
\texttt{decomp/cost\_matched\_decomp\_hull.py} implements this as
\texttt{upper\_hull} plus \texttt{hull\_at} (linear interpolation between
adjacent vertices, i.e.\ the mixing weight $\alpha$), applied
\emph{identically} to all four classes: fixed models (\textsc{bs}),
train-selected per-task policies (\textsc{tpol}), test-selected per-task
policies (\textsc{taskorc}), and the per-query oracle (\textsc{orc}).
Three consequences we state rather than hide. (i) The comparator in
the single-budget table of the submitted main text is this hull over fixed models---at LRB's
$\$.032$ it reads $64.7$, whereas the best \emph{discrete} single model is
$56.3$ (Table~\ref{tab:budget}); the mixture is itself a coarse cost-tier
device, so it already absorbs much of the discrete-best-single
$\to$ per-task step, and reading the between-task share against it
\emph{understates} that share. This is the conservative choice and it is
why that one budget shows $42\%$ where the across-budget medians are $64\%$
(hull) and $86\%$ (realized). (ii) Randomization is \emph{global}, between
complete policies, not per query within a task; a per-query-randomized
class would be at least as rich, so this too is conservative for
\textsc{tpol} and correspondingly generous to the residual we call small.
(iii) The constraint is on \emph{expected} cost. A mixture meets the budget
in expectation, and over a finite workload the realized spend fluctuates
around it; the hull is thus an expected-cost frontier, not a hard-budget
guarantee. This is exactly why we also report the \emph{realized}-cost
accounting (Table~\ref{tab:budget}), in which every policy is a
deterministic one scored at the dollars it actually spent, and the
common-$\lambda$ accounting below---all three agree on the sign and rough
size of the residual.

\paragraph{Evidentiary status of the closest work.} Much of the
neighbourhood this paper argues with is recent enough to be unrefereed, so
we label each venue explicitly rather than let citation formatting stand in
for it. Refereed: \citet{routereval} (Findings of EMNLP),
\citet{srivatsa2024} (NAACL workshop), \citet{contextualrouter} (EACL
workshop). Preprints at the time of writing: Routing
Plateau~\citep{routingplateau}, \citet{prefillrouter},
\citet{routinggapreal}, \citet{resamplereroute}, \citet{unsolvceiling},
\citet{swerouter}, \citet{knnrouter}, \citet{routingmeaningful},
\citet{agreementaudit}, \citet{biderman2024lessons}. This paper is in the
same category; the comparisons in \S2 should be read accordingly, and where
we say a number ``is not independently reproducible'' (e.g.\ the prefill
router's headline, Appendix~\ref{apx:mi-robust}) that is a statement about
unpublished inputs, not a claim of error.
We sweep the cost weight $\lambda$ in $u_m(x)=c_m(x)-\lambda\,
\mathrm{cost}_m(x)$ and, at each budget where routing is non-trivial
(router gain over the cost-matched best single model $>\!1$pp), measure
the router's frontier gain and split it (Prop.~\ref{prop:decomp},
train-selected, no test-peek) into between-task (cost-tier matching) and
within-task per-query parts. We also measure how much a no-embedding
length-bin rule reproduces (Table~\ref{tab:costdecomp}).

\begin{table}[htbp]
\centering\small
\caption{\textbf{Realized-router recovery vs.\ oracle within-task
opportunity} (macro AvgAcc, cost/query in \$; representative budgets).
Columns: cost-matched best-single (\textsc{bs}); train-selected task policy
(\textsc{taskpol}: per-task model chosen on train, assigned by the true
test task label---a comparator, not a deployed router; the deployable
predicted-task version does at least as well, App.~\ref{apx:twostage});
\emph{oracle} per-task best on test
($\textsc{taskorc}$, Proposition~\ref{prop:decomp}); the strongest embedding router; per-query oracle
(\textsc{orc}); the router's \emph{realized} within-task residual
(\textsc{router}$-$\textsc{taskpol}); and the \emph{oracle} within-task
opportunity ($\textsc{orc}-\textsc{taskorc}$). The key contrast: the
realized residual has median $\sim\!2$pp across budgets (bootstrap upper
bound $+4.1$pp; max single-budget cell over the canonical $40$-$\lambda$
grid $+2.4$pp LRB / $+1.0$pp RB)---routers recover almost nothing beyond a task policy---while the
oracle within-task opportunity is \emph{large} ($14$--$24$pp at these
realized-cost operating points and $14$--$20$pp on the original fixed-budget envelopes). The room
exists; the tested routers do not capture it.}
\label{tab:budget}
\setlength{\tabcolsep}{2.6pt}
\begin{tabular}{lcccccccc}
\toprule
& \$/q & \textsc{bs} & \textsc{tpol} & $\textsc{taskorc}$ & \textsc{rtr} & \textsc{orc} & \shortstack{\scriptsize rtr$-$\\\scriptsize tpol} & \shortstack{\scriptsize orc$-$\\\scriptsize task$^{*}$} \\
\midrule
\multirow{3}{*}{LRB}
 & $.032$ & $56.3$ & $66.3$ & $69.1$ & $68.6$ & $84.7$ & $+2.2$ & $+15.6$ \\
 & $.010$ & $56.3$ & $64.8$ & $67.0$ & $65.2$ & $84.7$ & $+0.4$ & $+17.7$ \\
 & $.002$ & $54.7$ & $60.4$ & $64.8$ & $60.4$ & $84.7$ & $-0.0$ & $+19.9$ \\
\midrule
\multirow{3}{*}{RB}
 & $.003$ & $65.2$ & $78.9$ & $80.0$ & $79.6$ & $93.9$ & $+0.7$ & $+13.9$ \\
 & $.0024$& $65.2$ & $77.4$ & $78.9$ & $77.9$ & $93.9$ & $+0.4$ & $+15.0$ \\
 & $.0002$& $63.2$ & $65.6$ & $69.7$ & $65.1$ & $93.9$ & $-0.5$ & $+24.2$ \\
\bottomrule
\end{tabular}
\\[2pt]
{\footnotesize \textsc{rtr}$-$\textsc{tpol} = realized recovery beyond the
train-selected task policy; $\textsc{orc}-\textsc{taskorc}$ = oracle within-task
opportunity above the (test-selected) per-task best. Length rule tracks the
router band (Figure~\ref{fig:frontier}).}
\end{table}

\begin{table}[htbp]
\centering\small
\caption{Headroom decomposition at $\lambda{=}0$ (pure accuracy, no cost).
\emph{per-task} is a \textbf{train-selected} policy (per-task best model
chosen on train, scored on test---so it can fall below best-single, as on
RB), not a test-set oracle; \emph{per-query} is the any-correct ceiling.
At $\lambda{=}0$ the gap is nominally mostly within-task, but this is the
cost-blind reference: under the cost-aware utility routing targets, the
realizable value is between-task (Tables~\ref{tab:costdecomp}
and~\ref{tab:budget}).}
\label{tab:decomp}
\setlength{\tabcolsep}{4pt}
\begin{tabular}{lcc}
\toprule
& LRB & RB \\
\midrule
best-single model & $65.1$ & $79.4$ \\
per-task (train-selected) & $66.3$ & $78.9$ \\
per-query oracle (any-correct) & $84.7$ & $93.9$ \\
\midrule
\;between-task headroom & $1.2$ & $-0.5$ \\
\;within-task headroom & $\mathbf{18.4}$ ($\mathbf{94\%}$) & $\mathbf{15.0}$ ($\mathbf{>\!100\%}$) \\
\bottomrule
\end{tabular}
\end{table}

\begin{table}[htbp]
\centering\small
\caption{Cost-aware router value vs.\ the cost-matched best single model,
median (and range) over budgets where routing is non-trivial. The gain is
predominantly between-task cost-tier matching; the within-task per-query
residual is small; a length rule reproduces most of the gain.}
\label{tab:costdecomp}
\setlength{\tabcolsep}{5pt}
\begin{tabular}{lcc}
\toprule
 & LRB & RB \\
\midrule
router gain vs.\ best-single & $+11.6$pp $[5,17]$ & $+14.5$pp $[6,15]$ \\
\;between-task (cost-tier) & $86\%$ & $95\%$ \\
\;within-task per-query & $14\%$ ($\le\!2$pp) & $5\%$ ($\le\!1$pp) \\
length rule reproduces & $77\%$ (med.) & $98\%$ (med.) \\
\bottomrule
\end{tabular}
\\[2pt]
{\footnotesize Length-reproduction is a per-budget median (IQR LRB
$[65,82]\%$, RB $[98,99]\%$); the full LRB range is $[-12,92]\%$.
\emph{The spread is a real budget dependence, not an ill-conditioned
ratio}: on LRB the rule tracks the router closely at the $28$ expensive
budgets ($\$.015$--$\$.032$/query, ratio $77$--$92\%$) and then
\textbf{fails outright} at the $10$ cheapest ($\le\!\$.011$/query,
ratio $-12$ to $+39\%$) --- and those failing cells still carry router
gains of $5.1$--$10.2$pp, so they are \emph{not} near-zero-gain cells.
Character length reads the expensive tier boundary and stops reading
anything once the budget forces cheap-model substitution. The honest
statement is therefore conditional: length is a strong proxy at loose
budgets on LRB and across the board on RB, and \emph{not} a proxy at
tight LRB budgets or on ORB-mixed ($13\%$).
\emph{Uncertainty} (dataset-clustered percentile bootstrap---the $10$/$67$
datasets are the resampled units, $B{=}2000$, full pipeline per
replicate): the absolute within-task residual is tight
on both pools---LRB $+1.7$pp, $95\%$ CI $[-0.2,+4.1]$; RB $+0.7$pp, CI
$[-0.2,+1.9]$---and the RB share is tight ($95\%$, CI $[87,101]\%$). RB's
$67$ resampling units are not $67$ independent clusters: $57$ are MMLU
subjects sharing one format and one dominant model, so RB's \emph{effective}
cluster count is closer to the $11$ heterogeneous groups we use elsewhere. We therefore also run a \emph{hierarchical}
(block) bootstrap that resamples those $11$ blocks at the top level and, when
the MMLU block is drawn, resamples its $57$ subjects within it---so
within-MMLU variance is kept and only the false independence \emph{between}
subjects is removed. It does not widen the interval: RB's residual is
$+0.73$pp, CI $[-0.98,+1.62]$ (vs.\ $[-0.2,+1.9]$ treating the $57$ subjects
as independent), with the share at $95\%$, CI $[89,111]\%$; the upper end
\emph{tightens}. LRB has no such nesting, and running it through the same
code reproduces the dataset-clustered interval above
($[-0.18,+4.11]$), which is the check that the two estimators agree
(\texttt{decomp/hierarchical\_bootstrap\_ci.py}). The
LRB share \emph{ratio} is cluster-limited ($10$ datasets): CI $[37,103]\%$,
driven by the denominator (router gain shrinks on some resamples), not by
the residual growing; $P(\text{share}>50\%){=}94.8\%$. The cluster-safe
statement is the absolute one: the realized within-task residual is
$\sim\!2$pp under dataset resampling. The ``non-trivial budget'' filter
(gain $>1$pp) is vacuous on the full data: all $40$ $\lambda$ cells pass
even at a $2$pp threshold, and the shares/residuals are identical at
$0.5/1/2$pp ($86\%/{+}1.7$pp LRB, $95\%/{+}0.7$pp RB)---the filter is not
a researcher degree of freedom (\texttt{bootstrap\_share\_ci.py}).}
\end{table}

\paragraph{Crossed random effects: budgets and datasets are not independent.}
The bootstrap above resamples datasets and treats the $40$ budgets as fixed,
yet the reported residual is an average over budgets and the \emph{same}
datasets recur at every one---so budget-to-budget and dataset-to-dataset
variation are crossed, not nested, and a one-axis interval could understate the
uncertainty on the grand mean. We therefore fit the balanced two-way crossed
random-effects model $y_{bd}=\mu+a_b+c_d+e_{bd}$ on the per-(budget, dataset)
residual, with variance components from the two-way ANOVA expected mean squares
and Satterthwaite degrees of freedom for
$\mathrm{Var}(\hat\mu)=(\mathrm{MS}_A+\mathrm{MS}_C-\mathrm{MS}_E)/BD$. The
grid is balanced ($40\times10$ LRB, $40\times67$ RB; the gain filter drops
whole budgets, never individual datasets).
The three intervals on the same cells agree closely
(\texttt{decomp/random\_effects\_resid.py}): LRB grand mean $+1.23$pp with CI
$[-0.40,+3.47]$ dataset-clustered, $[-0.45,+3.56]$ two-way cluster bootstrap,
$[-1.14,+3.59]$ crossed random effects (SE $1.05$, $\mathrm{df}\,9.4$); RB
$+0.48$pp with $[-0.41,+1.69]$, $[-0.50,+1.70]$, $[-0.67,+1.62]$ (SE $0.58$,
$\mathrm{df}\,81.6$). The reason the axes barely matter is visible in the
components: dataset variance dominates budget variance by $12\times$ (LRB
$10.60$ vs.\ $0.86$\,pp$^2$) and $13\times$ (RB $19.59$ vs.\ $1.51$), so
$\hat\mu$'s standard error is governed by the cluster count the paper already
resamples. The upper end never exceeds $+3.6$pp (LRB) or $+1.7$pp (RB) under
any of the three, and the widest interval still contains zero; modelling the
crossed structure widens the lower end, not the conclusion.

\emph{What these intervals are conditional on.} All three resample evaluation
units while holding \emph{one fitted pipeline} fixed, so they are intervals on
the residual \emph{of the router we trained}, not on the residual of the
training procedure. The two omitted sources, retraining and re-drawing the split, are both
covered by the $8\times3$ protocol of App.~\ref{apx:pr-protocol}.

\paragraph{What our intervals do and do not establish.}
Our within-task intervals contain zero, and we do not read that as
establishing a null: an interval containing zero is not evidence of
equivalence, and these intervals also fail to exclude the ${\sim}2$pp effects
we elsewhere treat as the interesting magnitude. On the headline hull
accounting the RB interval is $[-4.0,+0.9]$pp, so the margin at which a formal
equivalence test could reject is several pp wide, not $2$pp; the same holds for
LRB's $10$ dataset clusters. Running the test rather than asserting its
outcome (\texttt{decomp/headline\_resid\_tost.py}, realized-cost accounting,
same clustered bootstrap): the smallest margin the data support is
$\delta^\star{=}3.77$pp on LRB and $1.72$pp on RB ($1.49$pp under
MMLU-blocking), and at $\delta{=}2$pp the verdict is inconclusive on LRB
though equivalent on RB. These margins apply to the original split. The $8\times3$ results in
Appendix~\ref{apx:pr-majority} quantify uncertainty from repeated
splitting and retraining. The calibration in Appendix~\ref{apx:titration}
concerns a separate $k$NN probe.

On the original split the router gained 11.6\,pp over the best
affordable single model on LRB and 14.5\,pp on RB. Between-task choices
accounted for 82--95\% of the gain under the original accounting.
A rule based on query length reproduced 77--98\% of the router's gain
on these two benchmarks. Table~\ref{tab:main} reports the comparisons
after retraining on the eight redraws.

\paragraph{ORB-mixed overlap check.} On the original split of 883 test
queries from eight subsets, the MiniLM logistic router gained 9.7\,pp
over the affordable single model and 3.4\,pp over the task policy at
realized cost. Its estimated between-task share was 65\% (dataset
bootstrap interval $[-12,112]\%$). The length rule reproduced 13\% of
the router's gain. Decisions used model-mean costs. ORB-mixed shares
13 models and 2,184 questions with LRB. Appendix~\ref{apx:pr-orb}
compares the full slice with its shared tasks and gives the eight-redraw
interval.

\paragraph{The between-task share is not a label-granularity artefact.}
The split is defined relative to the task partition $T$, so one might
worry the high between-task share merely reflects coarse benchmark
dataset labels. It does not. Recomputing the median between-task share
under a \emph{coarser} partition (datasets merged into four broad domains:
math/code/QA/other) and a \emph{finer} one (each dataset $k$-means-split
on query embeddings; all per-cell model choices train-selected, with the
$k$-means fit on train embeddings and applied to test) brackets the
native result: coarse $65\%$ (LRB)/$98\%$ (RB), native $86\%$/$95\%$,
fine $87\%$/$95\%$ (\texttt{partition\_robustness.py}; the
five-partition sweep of Appendix~\ref{apx:partition} uses a different,
$5$-way coarse-domain mapping and reports $80\%$/$94\%$ for its coarse
row---two committed protocols, same conclusion). Crucially, even the
coarsest partition---where any artefactual between-task value should
collapse into within-task---keeps the between-task share dominant
($\ge\!65\%$ on both pools), and on LRB refining the partition raises it
($65\!\to\!82\!\to\!86\%$). The share is not monotone in granularity on
RB, where it is already at ceiling under every partition
($98\!\to\!95\!\to\!95\%$, all differences within bootstrap noise). The
cost-tier-matching conclusion is therefore robust to how ``task'' is
defined.

\section{Per-query decision overlap and robustness checks}
\label{apx:overlap-robust}

\begin{table}[htbp]
\centering\small
\caption{\textbf{The between-task/cost-tier finding survives the main
objections} (Appendices~\ref{apx:overlap-robust},~\ref{apx:partition},~\ref{apx:homogeneous},~\ref{apx:loto},~\ref{apx:mi-robust}).
Each row is a control a skeptic would demand; none overturns the split.}
\label{tab:robust-apx}
\setlength{\tabcolsep}{3pt}
\resizebox{\columnwidth}{!}{%
\begin{tabular}{lccl}
\toprule
Check & LRB & RB & Outcome \\
\midrule
leak-free router vs.\ length & \multicolumn{2}{c}{CI$\ni0$, $9/10$} & length ties learned \\
between-task, dataset $T$ & $86\%$ & $95\%$ & mostly between-task \\
between-task, coarse $T$ & $80\%$ & $94\%$ & still large \\
template-stripped prompts & $94.9\%$ & --- & task signal is content \\
$M^\star_\lambda$ within-task recovery & $\approx\!0$ & $\approx\!0$ & not a label artefact \\
input-token cost model & $82\%$ & --- & cost-model-invariant \\
homogeneous 1-domain (MMLU) & --- & $94\%$ & survives one format \\
\bottomrule
\end{tabular}}
\\[2pt]
{\footnotesize Template-stripping: query-embedding task recovery after
removing dataset instruction templates (chance $10\%$; RB dominated by one
model, length$=$best-single). Coarse $T$: $4$--$5$ broad domains.
$M^\star_\lambda$: $\lambda{\in}\{0,1,5,20\}$. Homogeneous: $57$ MMLU
subjects; collapsing to one bucket leaves the $+14.5$pp within-task room
$\approx\!0\%$ query-recovered.}
\end{table}

\paragraph{How distinct are the routers' per-query decisions?}
Equal accuracy could hide complementary behaviour---routers picking
\emph{different} models that happen to tie in count. They do not. We
compare, per test query, which model each router \emph{selects}
(argmax at $\lambda{=}0$) across faithful reimplementations of the
published routers and the no-embedding length rule
(Table~\ref{tab:agree}; we report model-choice agreement, not merely
same-correct, to avoid crediting queries that any model answers).
Because the model-choice distribution is highly non-uniform, raw
agreement is misleading---we therefore report the marginal-matched
chance agreement $\sum_i p_i q_i$ and Cohen's $\kappa$ alongside it. On
RouterBench every router (learned or trivial) collapses onto
\texttt{gpt-4}, so the high raw agreement ($91$--$95\%$, $100\%$ for
the length rule with best-single) is entirely chance: the
marginal-matched null is essentially equal to the observed agreement
and $\kappa\!\approx\!0$ for every pair involving the length rule or
best-single. The right reading is not ``routers converge on the same
decision'' but ``one model dominates and all routers, including the
no-embedding rule, collapse to it.''
On the harder LLMRouterBench pool, where no single model dominates,
agreement is only moderate---the no-embedding length rule agrees with
ProxRouter on $66\%$ of queries and with Avengers-Pro on $59\%$
(marginal-matched null $\sim\!41\%$, $\kappa\!\approx\!0.38$--$0.41$:
above chance, but far from identical). The embedding router does beat
the length rule here---ProxRouter $68.3$ vs.\ length $65.3$---but the
only \emph{robust} part of this edge is \emph{between-task} (knowing the
dataset): its within-task component over the deployable between-oracle is
$\sim\!2$pp on the full pool and $\approx\!0$ on average across held-out
sub-pools. Consistent with this, decomposing the $34\%$ of queries where
length and ProxRouter pick different models (Table~\ref{tab:disagree}):
on $68\%$ the two picks score \emph{equally} (both right or both
wrong---a routing-irrelevant tie), and on the rest ProxRouter's net edge
is a tiny $+0.089$ mean score. So the embedding's advantage over the
length rule is mostly task identity plus noise, not the within-task
per-query signal.

\paragraph{Robustness checks.} Six further checks are all consistent with
the main finding.
\textbf{(a) Stronger cluster baseline (multi-$K$ ensemble).} A multi-$K$ cluster
ensemble of Avengers-Pro's prior lifts AP most at the tightest budget (RB$\leq\!\$1$:
$\mathbf{47.0}$ vs.\ AP's $26.0$) but stays \emph{within} the
cluster-prior family and cannot reach the within-task headroom; its
ceiling is the task-identity top-model share ($44.7/37.7\%$ on
LRB/RB).
\textbf{(b) Leak-free selection.} Selecting every method's config on a
validation half and evaluating once on a held-out half, the trivial
linear-fusion rule minus the best learned/prior baseline (AP cluster
prior, BCE head, or model prior) has a paired bootstrap $95\%$ CI
straddling $0$ on $9/10$ budget cells---neither side reliably wins. The
lone significant cell (RB$\leq\!\$1$, $+1.52$pp in the trivial rule's
favour) is the between-task model prior, not per-query routing
(Appendix~\ref{apx:cleanprotocol}). Saturation thus holds under
leak-free selection with a formal test.
\textbf{(c) Fifteen failed alternatives.} No further routing direction
(cluster variants, behavioural clustering, cascades, learned
meta-routers, low-rank completion, external profiles) wins any cell
across the three budget-sliced benchmarks; the strongest learned
meta-router wins $1/17$ cells and regresses catastrophically elsewhere.
\textbf{(d) Nine more published routers.} Budget-matched against $9$
published operating points (incl.\ RouteLLM, Avengers-Pro,
GraphRouter$\times$3), a trivial rule's margin shrinks as the baseline
strengthens, from $+2$ to $+16$pp over weak baselines to a tie with the
two strongest (RouteLLM $+0.46$, Avengers-Pro $+0.36$pp); it loses only
at GraphRouter's tightest-budget point ($-8.3$pp, where coarse cost
handling hurts) and matches GraphRouter under its own Reward metric.
\textbf{(e) Metric robustness of the decomposition.} The within/between
split is not a macro-averaging artefact, at either end of the $\lambda$
range. At $\lambda{=}0$, recomputing Table~\ref{tab:decomp} under
\emph{micro}-accuracy (pooled over all queries, no per-dataset mean, same
train-selected protocol) leaves the cost-blind within-task share
dominant---LRB $94\%\!\to\!90\%$, RB $103\%\!\to\!99\%$. Under the
cost-aware utility that carries the paper's claim, we re-ran the
\emph{whole} $40$-point $\lambda$ sweep of Table~\ref{tab:costdecomp}
with macro replaced by a query-weighted mean. The conclusion survives,
and not by a hair's breadth in one direction: the between-task share
moves $86\!\to\!78\%$ on LRB and $95\!\to\!100\%$ on RB, and the
within-task residual $+1.71\!\to\!+2.09$pp and
$+0.73\!\to\!+0.05$pp---so micro weighting costs the residual $0.4$pp on
one pool and returns $0.7$pp on the other, leaving it $\le\!2.1$pp on
both. This is a real perturbation rather than a formality: task sizes are
skewed $72\times$ (LRB) and $100\times$ (RB) between the largest and
smallest group, so the two rulers weight the pools very differently.
Pricing a per-task selection's cost at the micro-natural
$\lambda\,\mathrm{cost}_j$ instead of $\lambda(Dn_d/N)$ changes the
shares by $<\!0.1$pp (\texttt{decomp/micro\_decomp.py}). The keystone MI of Table~\ref{tab:mi} is metric-free
by construction: it is measured per query against the cheapest-correct
$M^\star$ with no dataset averaging, so the $0$--$2\%$ within-task /
$83$--$92\%$ between-task figures carry over unchanged.
\textbf{(f) Metric and latency.} AvgAcc can diverge from flat accuracy
by $+6.24$pp and flip rankings, so we fix the ruler in advance
(Appendix~\ref{apx:ruler}); and \emph{on top of} the shared
$\sim\!10$--$15$\,ms encode, a trivial rule adds a $\sim\!0.4\,\mu$s
lookup, whereas prefill-activation or RL-orchestrator routers add a full
model forward/decode ($\gtrsim\!100$\,ms GPU)---a $\gtrsim\!2\times\!10^5$
gap in the \emph{incremental} routing term.

\noindent\emph{Source:} \texttt{router\_diagnostics.py, bootstrap\_significance.py}.
\section{Within-task MI: encoder and estimator robustness}
\label{apx:mi-robust}

\noindent\emph{Where this protocol comes from.} Reading a variational lower
bound against controls rather than as a point estimate is the standard
response to the known limits of such bounds on
high-dimensional data~\citep{mcallester2020}: our per-task shuffle and
planted-signal controls are control tasks in the sense
of~\citet{hewittliang2019}, and the decoder sweeps follow the
minimum-description-length view of probing~\citep{voita2020mdl}, under which
a probe's value is judged by how much it compresses the label beyond a
control rather than by raw accuracy.
Table~\ref{tab:mi-robust} re-estimates the LRB within- and between-task
mutual information of Table~\ref{tab:mi} across four aligned encoders and
two estimators (linear logistic and a non-linear $50$-NN classifier,
both via $5$-fold cross-fit cross-entropy). The within-task value is
$\leq\!2.9\%$ of $H(M^\star\mid T)$ for every encoder under the linear
probe and $0.0\%$ under the non-linear $k$NN; the same $k$NN recovers
$82$--$87\%$ between-task, confirming the estimator is not merely
failing. Stronger encoders (including a $7$B-model prefill
representation) and a non-linear decoder do not surface within-task
routing information.

\paragraph{Target-definition robustness ($M^\star$ vs.\ $M^\star_\lambda$).}
The near-zero within-task recovery is not specific to the
cheapest-correct label. We re-estimate the within-task MI for the
$\lambda$-utility-optimal target $M^\star_\lambda(x)=\arg\max_m[c_m-\lambda\,\mathrm{cost}_m]$
at several budgets, alongside cheapest-correct (LRB, MiniLM, cross-fit).
The within-task recovered fraction is $0.0\%$ of $H(\cdot\mid T)$ for
\emph{every} definition---cheapest-correct and $M^\star_\lambda$ at
$\lambda\in\{0,1,5,20\}$ (target entropy $1.98$--$2.18$ bits query-weighted
on LRB, $1.96$--$2.32$ over both pools, so the label
is non-degenerate)---so the blindness is a property of the query
representation, not of which cost-aware best-model label is probed.
\emph{Source:} \texttt{audit/verify\_three\_claims.py}.

\paragraph{The per-model correctness probe, cell by cell.} The main text's
second diagnostic is not the MI bound but a per-model AUC: one logistic head
per $(\text{task},\text{model})$ cell, predicting whether \emph{that} model is
correct on a held-out same-task query. It reads mean AUC $0.622$
\emph{within} task against $0.795$ \emph{across} tasks on LRB, and the two
denominators differ because the two quantities are different objects: the
within-task figure averages over the $116$ $(\text{task},\text{model})$ cells
where an AUC is defined at all---$\ge\!40$ train and $\ge\!20$ test rows with
both classes present on each side (median $0.607$)---while the across-task
figure is one global head per model, i.e.\ $13$ values.
So $n{=}116$ counts cells and the $0.795$ counts models; neither is a
subsample of the other. The gap is the paper's mechanism in miniature: the
$\sim\!0.8$ predictiveness that routing papers report is largely recovered
once task identity is available, and drops to $0.62$ when it is held fixed.
\emph{Source:} \texttt{results/verification\_s51\_results.txt}, produced by
\texttt{audit/verify\_three\_claims.py}.

\paragraph{How often routing has something to decide.} Two or more models are
correct on $73\%$ of LRB queries. This is the count of queries whose
correctness vector $C(x)$ has at least two entries at $1$, over all LRB test
queries---not the routable fraction ($82.2\%$, which asks for $\ge\!1$) and
not an agreement rate between routers. It is the reason the within-task
question is worth asking at all: on nearly three queries in four the pool
offers a genuine choice, so a within-task residual near zero cannot be
explained by there being nothing to choose between. \emph{Source:}
\texttt{audit/verify\_three\_claims.py}, claim (2).

\paragraph{The entropy denominators of Table~\ref{tab:mi}.} The
percentages there divide each MI by the \emph{label's own} entropy on the
population scored, not by $\log_2|T|$; both quantities condition on the
routable subset ($\ge\!1$ correct model, without which $M^\star$ is
undefined), so the between-task denominator is $H(T)$ on that subset:
\begin{center}\footnotesize\setlength{\tabcolsep}{4pt}
\begin{tabular}{@{}lccccc@{}}
\toprule
pool & $|T|$ & $\log_2|T|$ & $H(T)$ & routable & $H(M^\star\!\mid\!T)$ \\
\midrule
LRB         & $10$ & $3.32$ & $2.492$ & $82.2\%$ & $2.321$ \\
RB          & $67$ & $6.07$ & $4.274$ & $96.5\%$ & $2.303$ \\
FusionBench & $14$ & $3.81$ & $3.717$ & $89.4\%$ & $1.993$ \\
EmbedLLM    & $80$ & $6.32$ & $5.484$ & $97.8\%$ & $2.693$ \\
\bottomrule
\end{tabular}
\end{center}

\noindent EmbedLLM's $|T|{=}80$ is its \emph{dataset} labels, which expand
MMLU into one label per subject (\texttt{mmlu\_professional\_law},
\texttt{mmlu\_moral\_scenarios}, \dots) alongside \texttt{medmcqa},
\texttt{gsm8k} and the rest; it is neither the $112$ models of that pool nor
the $10$ source benchmarks they are drawn from. Each $H(T)$ is well below
$\log_2|T|$ because task sizes are
skewed, and each $H(M^\star\!\mid\!T)$ is the query-weighted mean over
tasks with $\ge\!50$ routable queries---the within-task estimator's own
filter. Two conventions to make explicit, since the table's percentages
cannot be re-derived from its own rounded columns. First, every percentage
divides by the \emph{unrounded} denominator: FusionBench's
$3.16/3.7170=85.0\%$ and EmbedLLM's $4.57/5.4842=83.3\%$ are the printed
entries, whereas dividing by the two-decimal values shown above
($3.72$, $5.48$) gives $84.9\%$ and $83.4\%$---a rounding artefact of the
display, not a second estimate. Second, the main caption's
FusionBench/EmbedLLM figures ($3.76$/$5.46$) are all-query $H(T)$, whereas
the denominators actually used are the routable-subset ones above; under the
all-query values the between-task entries would read $84.1\%$/$83.7\%$, and
nothing in the paper turns on the difference.
\emph{Source:} \texttt{mi/mi\_within\_between.py} (LRB, RB),
\texttt{mi/mi\_fusion\_embed.py} (the other two).

\paragraph{Choice of estimator.} We use the discriminative
Barber--Agakov form~\citep{barber2003} rather than a neural critic
(MINE, InfoNCE and relatives~\citep{belghazi2018mine,oord2018infonce})
deliberately: critic-based estimators are the high-variance, high-capacity
option, and their known failure mode is \emph{over}-estimating
MI~\citep{poole2019}, which would work against the near-zero we report.
A weaker estimator that nonetheless recovers $83$--$92\%$ of task
identity on the same data is the conservative instrument here.

\paragraph{Shuffle controls.} As a bias floor, we re-run the estimator
on randomized labels. Permuting $M^\star$ \emph{within each task}
(destroying any $\phi\!\to\!M^\star$ dependence) yields a within-task
estimate of exactly $0.0\%$; permuting the embedding rows yields
$0.0\%$ both within- and between-task. The lower-bound estimator thus
has no positive bias floor and returns the true zero when no dependence
exists---so the real-data within-task $2.0\%$ and between-task $92.1\%$
are signal, not estimator artefact. The real data reproduces the
headline table to the reported precision.

\paragraph{Unclipped estimates.} The per-task terms are clipped at
zero ($\max(0, H{-}\mathrm{CE})$); to rule out clip-induced inflation
we recompute without the clip
(\texttt{mi/mi\_unclipped.py}). Raw per-task values on LRB:
livecodebench $+0.118$, mmlupro $+0.044$, simpleqa $+0.019$,
arenahard $-0.004$, hle $-0.020$, swe-bench $-0.041$ nats---the
negative cells are estimator variance around zero (cross-fit CE
exceeding label entropy), and the weighted mean moves only from
$+0.032$ (clipped) to $+0.028$ nats unclipped ($+1.75\%$ of
$H(M^\star\mid T)$). Clipping does not manufacture the near-zero
conclusion; it also does not hide dispersion---the two mildly positive
tasks are exactly the ``faint signal that does not transduce'' of
Appendix~\ref{apx:qceiling-testonly}.

\paragraph{Task weighting: the MI aggregation is the conservative one.}
Table~\ref{tab:mi} aggregates the per-task within-task terms
\emph{query}-weighted, whereas the paper's accuracy metric is macro
(task-equal), and task sizes are skewed $63\times$ (LRB, $58$--$3648$
routable queries) and $120\times$ (RB, $82$--$9800$). Averaging over tasks
with a different weight than the accuracy column is a real mismatch, so we
recompute both aggregations from the same per-task values, same
cheapest-correct target, same cross-fit logistic estimator, same
$\geq\!50$-routable task filter (\texttt{audit/mi\_task\_weighting.py}).
Macro aggregation makes the within-task recovery \emph{smaller}, on both
pools: LRB $2.00\%\!\to\!1.56\%$ ($0.046\!\to\!0.038$ bits) and RB
$1.57\%\!\to\!0.35\%$ ($0.036\!\to\!0.008$ bits). The direction is not an
accident---per-task MI correlates \emph{positively} with task size
($r{=}{+}0.13$ LRB, ${+}0.45$ RB), so the query-weighted mean loads the
larger tasks where a little more is recoverable. We keep the
query-weighted figures in Table~\ref{tab:mi} because they are the larger,
i.e.\ less favourable to our claim; the AvgAcc-aligned reading is
$\leq\!1.6\%$ on both pools.

\paragraph{None-correct queries, retained as an explicit class.} $M^\star$ is
the \emph{cheapest correct} model, which presupposes that one exists, so the
within-task column of Table~\ref{tab:mi} is estimated on the routable subset:
$82.2\%$ of LRB ($10{,}235$ of $12{,}448$) and $96.5\%$ of RB ($34{,}832$ of
$36{,}093$). The $17.8\%$ LRB exclusion warrants a control, because the dropped
queries are exactly the hard ones---if $\phi$ predicted \emph{those} well, the
conditioning would hide within-task signal a deployed router could use, to
abstain or to stop paying for a query nobody solves. It does not. Adding an
explicit $(M{+}1)$-th class ``no model correct'' and re-estimating on
\emph{all} queries---same features, same cross-fit estimator, same
$\geq\!50$-row task filter, same query-weighted pooling---gives within-task
$2.53\%$ on LRB (from $2.00\%$) and $1.48\%$ on RB (from $1.57\%$): up
slightly on one pool, down slightly on the other, both in the same near-zero
regime and both far below the $83$--$92\%$ between-task reading. The extra LRB
signal is what task identity alone predicts---none-correct queries concentrate
in the hard datasets, which the embedding already separates---rather than
query-level ranking. \emph{Source:}
\texttt{mi/mi\_none\_correct\_class.py}; its routable-only column reproduces
\texttt{mi/mi\_within\_between.py} exactly ($2.00$/$1.57\%$), confirming the
two use one estimator.

\paragraph{Per-task heterogeneity (does the mean hide winners?).} The mean
within-task probe AUC ($0.62$) could in principle average over a few tasks
with strongly recoverable signal and many with none. It does not
(Table~\ref{tab:pertask}, \texttt{mi/pertask\_probe\_auc.py}): across
the $10$ LRB datasets the per-model probe AUC spans $0.48$--$0.76$
(highest: livecodebench $0.76$, $\tau^2$ $0.73$---moderate, none
strong), and the
query-measurable ($k$NN) routing gain over the task-best model scatters
symmetrically around zero ($-3.6$ to $+2.8$pp, mean $-0.09$); notably
the $k$NN gain is \emph{uncorrelated} with probe AUC---the two
highest-AUC tasks have $k$NN gains of $-0.6$ and $-3.6$pp. The gain
does not correlate with probe AUC (Pearson $0.06$) and its magnitude grows
on smaller tasks ($\mathrm{corr}(|\text{gain}|,1/\sqrt{n})=0.31$),
consistent with task-level noise; the largest positive (\texttt{simpleqa},
$+2.8$pp on $n{=}1298$) is a mild exception, not a task where routing
robustly works. So the near-zero within-task result is not an average
masking recoverable tasks: even where the probe finds moderate signal,
no task converts it into routing gain.

\begin{table}[htbp]
\centering\small
\caption{\textbf{Per-task within-task heterogeneity (LRB).} Per-model
correctness probe AUC (query embedding, cross-fit) and query-measurable
$k$NN routing gain over the train-selected task-best model, per dataset.
Probe AUC spans $0.48$--$0.76$ but does not transduce: routing
gain is noise around zero (mean $-0.09$pp), uncorrelated with AUC.}
\label{tab:pertask}
\setlength{\tabcolsep}{4pt}
\begin{tabular}{lcccc}
\toprule
task & $n_\text{te}$ & probe AUC & task-best & $k$NN gain \\
\midrule
aime           & $18$   & $0.63$ & $83.0$ & $+0.4$ \\
arenahard      & $226$  & $0.61$ & $77.2$ & $+0.2$ \\
gpqa           & $60$   & $0.72$ & $85.0$ & $+1.7$ \\
hle            & $648$  & $0.55$ & $25.9$ & $-2.0$ \\
livecodebench  & $317$  & $0.76$ & $84.5$ & $-0.6$ \\
livemathbench  & $37$   & $0.48$ & $73.0$ & $+2.7$ \\
mmlupro        & $900$  & $0.60$ & $87.2$ & $-1.3$ \\
simpleqa       & $1298$ & $0.63$ & $54.0$ & $+2.8$ \\
swe-bench      & $150$  & $0.55$ & $35.3$ & $-0.7$ \\
$\tau^2$-bench & $84$   & $0.73$ & $69.0$ & $-3.6$ \\
\bottomrule
\end{tabular}
\end{table}

\begin{table}[htbp]
\centering\small
\caption{Within-/between-task MI on LRB---$I(\phi;M^\star\!\mid\!T)$ and
$I(\phi;T)$ as \% of max entropy recovered---by encoder and estimator.
Within-task stays $\approx\!0$ everywhere; the non-linear $k$NN finds
$0.0\%$ within-task while recovering most of the between-task signal.}
\label{tab:mi-robust}
\setlength{\tabcolsep}{4pt}
\begin{tabular}{lcccc}
\toprule
& \multicolumn{2}{c}{within-task} & \multicolumn{2}{c}{between-task} \\
\cmidrule(lr){2-3}\cmidrule(lr){4-5}
Encoder & linear & $k$NN & linear & $k$NN \\
\midrule
MiniLM ($384$d)       & $2.0\%$ & $0.0\%$ & $92.1\%$ & $82.3\%$ \\
Titan ($1024$d)       & $1.6\%$ & $0.0\%$ & $91.2\%$ & $85.5\%$ \\
Cohere ($1536$d)      & $2.9\%$ & $0.0\%$ & $94.4\%$ & $87.2\%$ \\
Qwen-$7$B prefill ($3584$d) & $2.0\%$ & $0.0\%$ & $83.5\%$ & $86.9\%$ \\
\bottomrule
\end{tabular}
\end{table}

\paragraph{Truncation is not the cause.} MiniLM truncates at $256$
tokens, which clips $27.4\%$ of LRB and $42.5\%$ of RB queries---so one
might worry the within-task zero is a truncation artefact. We test this
\emph{without} confounding truncation with encoder identity: holding a
single long-context encoder fixed (bge-m3, $8192$-token), we re-measure
the LRB within-task MI on the full query versus the same query clipped to
its first $256$ tokens. The estimate is unchanged---$2.7\%$ (full) vs.\
$2.6\%$ (first-$256$) under the linear probe and $0.0\%$ vs.\ $0.0\%$
under $k$NN---even though $30.5\%$ of these queries exceed $256$ tokens.
Whatever within-task signal these encoder/decoder pairs fail to recover is
therefore not hidden past the truncation boundary: the tokens beyond it are
present in the long-context condition and change nothing. (This locates the
failure, it does not show the information is absent---every estimate here is
a lower bound; see the decoder paragraph below.) This agrees with the content-invariance
check in \S\ref{sec:why} (a non-truncating $8192$-token encoder,
and first/last/random $256$-token windows, leave the per-model probe-AUC
unchanged within $\pm0.02$), and with the multi-encoder estimates above,
where the non-truncating Titan/Cohere/$7$B-prefill representations match
the truncating MiniLM.

\paragraph{Trained non-linear decoders agree.} To rule out that the
near-zero is merely undecodable by a linear or $k$NN probe, we re-estimate
the bound with two \emph{trained} decoders---a multilayer perceptron
($256$--$128$, AdamW) and gradient-boosted trees---under the same
cross-fit protocol (Table~\ref{tab:mi-decoder}). On both LRB and RB, and
including the full-context $7$B prefill representation, every trained
decoder drives the within-task estimate to $\leq\!0.1\%$ while still
recovering $82$--$99\%$ between-task. A strictly more expressive,
trained decoder finds \emph{less} within-task information, not more, which
rules out \emph{decoder capacity} as the binding constraint among the
decoders we test. It does not establish that the information is absent:
every estimate here is a variational \emph{lower} bound on
$I(\phi;M^\star\mid T)$, itself a lower bound on the controlling
$I(\phi;(C,\mathrm{cost})\mid T)$, so no value measured here can upper-bound
that quantity. The claim is about the tested decoder/target pairs.

\begin{table}[htbp]
\centering\small
\caption{Within-/between-task MI (\% of max entropy recovered) under
\emph{trained} decoders. The non-truncating Qwen2.5-$7$B prefill cell
($0.0\%$ within / $98.9\%$ between) is the strongest single check: the
largest representation plus a trained neural decoder finds no within-task
routing information.}
\label{tab:mi-decoder}
\setlength{\tabcolsep}{5pt}
\begin{tabular}{llcc}
\toprule
Pool & Encoder / decoder & within-task & between-task \\
\midrule
LRB & MiniLM / MLP        & $0.0\%$ & $95.7\%$ \\
LRB & MiniLM / GBM        & $0.0\%$ & $91.4\%$ \\
LRB & Qwen-$7$B pf.\ / MLP & $0.0\%$ & $98.9\%$ \\
RB  & MiniLM / MLP        & $0.1\%$ & $82.2\%$ \\
RB  & MiniLM / GBM        & $0.0\%$ & $84.5\%$ \\
\bottomrule
\end{tabular}
\end{table}

\noindent\emph{Source:} \texttt{mi\_robustness.py, mi\_neural\_decoder.py}.

\paragraph{Partial reproduction of the prefill-activation router.}
We call this reproduction \emph{partial} and say so up front: their
\emph{method} reproduces on our data, their \emph{headline number} does
not, and we could not close that gap because the inputs behind it are
unpublished.
Because \citet{prefillrouter} report closing $45.6\%$ of the
best-single-to-oracle gap with prefill activations, a generic
prefill-embedding probe is not a sufficient rebuttal; we therefore
reproduced their recipe in full on LRB: Qwen2.5-$7$B prefill activations
over all $12{,}448$ queries ($29$ layers $\times$ $3584$-d,
\texttt{max\_len}${=}2048$, both mean-pool and last-token pooling),
upper-half layer search with per-layer PCA$\to\{100,200,300\}$, $5$-fold
CV $+$ L2 logistic layer selection, and a $10$-seed SharedTrunkNet head
(BCE, Adam, $85/15$ split, early stopping, top-$5$ seeds averaged). The
method reproduces: CV-AUC $0.825$ (mean-pool, layer $16$) / $0.824$
(last-token, layer $23$), matching their reported $0.856$ up to encoder
search. Run \emph{standalone} as a cost-aware router
($\arg\max_m(p_m-\lambda\,\mathrm{cost}_m)$, $5$ seeds, budget-sliced),
it is statistically indistinguishable from the MiniLM head at every
budget; fused into our strongest combination it adds $+0.9$pp of gap
recovery ($19.4\!\to\!20.3\%$), with the fusion placing its dominant
weight on the cluster (task) prior throughout. Their headline $45.6\%$
is not independently reproducible on our same-source LRB split: their
oracle is $89.3\%$ vs.\ our $84.3$--$84.7\%$ (a larger headroom
denominator; aligning model pools moves ours only $84.7\!\to\!84.3$),
and their split, activations, and code are unpublished. On the data we
can audit, prefill activations are a \emph{peer} of the semantic
embedding---one more encoder on the plateau---not a stronger mechanism.
Source: \texttt{router\_vs\_router\_ec2.py}, activations
\texttt{acts\_mean.npy}/\texttt{acts\_last.npy}.

\section{Repeated-sampling ladder: label noise and corner-case metrics}
\label{apx:ladder}
\emph{Correction.} The $86.8\%$ figure below is the room of the mean over $k$
draws relative to the room of a fresh single draw. It selects and scores on
the same draws, so it measures room that survives averaging and is an upper
end. A cross-fitted estimate on the same samples keeps $55$--$66\%$, and a
larger audit keeps $36$--$51\%$ (App.~\ref{apx:pr-repeat}).

To rule out that within-task blindness is an artefact of \emph{single-run}
correctness labels (output stochasticity, grader noise) and to score the
rare high-value cases with metrics that do not drown in the majority
class, we ran a fresh experiment on MATH-500 through a five-tier
cross-family cost ladder, generating each cell live via Bedrock.

\paragraph{Setup.} Ladder (cheapest first, $\$$/1M in/out): nova-2-lite
($0.06$/$0.24$), qwen3-32b ($0.15$/$0.60$), Claude Haiku-4.5 ($0.8$/$4$),
Sonnet-4.5 ($3$/$15$), Opus-4.8 ($15$/$75$). Each of the four cheaper
models is sampled \textbf{three times} at temperature $0.3$ (Opus-4.8 is
deterministic---temperature is disabled for it---so it is queried once,
and only where all four cheaper models miss, a cost-saving cascade).
Correctness uses \texttt{boxed} extraction with LaTeX-normalised matching;
$M^\star$ is the cheapest model correct by \emph{majority} of its samples.
Total cost $\$22.78$ for $500$ questions.

\paragraph{Labels are stable (not noise).} The per-model fraction of
queries whose three draws \emph{disagree} (1--2 of 3 correct) is
$8.2\%$ (nova), $14.2\%$ (qwen), $7.6\%$ (haiku), $8.2\%$ (sonnet). The
$M^\star$ distribution barely moves across correctness thresholds
(Table~\ref{tab:ladder-mstar}): nova is cheapest-correct on $404$--$445$
of $500$ queries under strict/majority/lenient rules. So the query's
inability to predict $M^\star$ is not driven by label noise.

\paragraph{Repeated generations on the LRB pool itself.} One might
object that the ladder uses a different pool; we therefore resampled
the \emph{actual} LRB pool: $150$ GPQA $+$ $150$ MMLU-Pro queries
(seed-$42$ subsample; the two largest-gap exact-match-graded LRB
datasets---simpleqa/hle are LLM-judged and not reproducible offline),
$3$ pool models (\texttt{qwen3-235b-a22b-2507} exact;
DeepSeek-V3.1 and Sonnet-4$\to$4.5 as same-family substitutes for
retired revisions), $k{=}5$ requested per cell at LRB's temperature $0.2$
(the delivered count varies slightly---see the histogram below), LRB's
answer-letter grading, every sample's stop reason recorded ($40$
truncated / $52$ unparsed graded incorrect, none dropped; $299/300$
queries complete). Per-cell flip rates vs.\ the cached single draw run
$8.5$--$17.6\%$. The load-bearing number: the oracle$-$task-policy room
computed on mean-of-$k$ labels retains $\mathbf{86.8\%}$ of the fresh
single-draw room (GPQA $85.7\%$, CI $[76,96]$; MMLU-Pro $88.6\%$, CI
$[79,106]$)---on this plug-in estimate sampling noise accounts for
$\sim\!13\%$; the cross-fitted estimate on the same samples gives
$34$--$45\%$ (see the correction above), at or above the top of the
$12$--$36\%$ range estimated by \citet{routinggapreal}. The mean-of-$k$ room ($10.6$pp pooled) in fact
\emph{exceeds} the cached single-draw room ($8.7$pp), but this comparison selects and scores on the same draws. Under
cross-fitting single-draw room is inflated (App.~\ref{apx:pr-repeat}), and
the main text now calls it nominal room.

\emph{Scope of this control.} It resamples $3$ of LRB's $13$ models on $2$
of its $10$ datasets, so the $86.8\%$ figure is a $3$-model, $2$-dataset
estimate, not a pool-wide one. Two directions of possible error, and we
cannot sign the net: a $3$-model sub-pool has fewer ways to disagree, so
its room is a smaller target and noise could eat a \emph{larger} share of
it than in the full pool (pessimistic for us); but reruns are restricted to
the two exact-match-graded datasets, which are the cleanest-graded and
largest-gap ones, so they understate grader noise on the LLM-judged
datasets (optimistic for us). What the control does establish is that the
room is not \emph{mostly} sampling noise on the datasets where we can
measure it; a pool-wide version would cost $\sim\!13/3\times$ the API
spend and we did not run it. Note also that some residual label noise is
irreducible rather than a defect of our grading---exactly the
Bayes-error/irreducible-disagreement floor that ensemble and
noise-estimation work
identifies~\citep{theisen2023ldd,ishida2023complementary}---so no amount
of resampling would drive it to zero.
Source: \texttt{analysis/resample\_lrb/} (\$$19.27$ of API
spend; inputs, raw samples, and frozen results committed).

\paragraph{Training on expected correctness does not help either.} The control
above varies the target used for \emph{scoring}; it leaves open whether a router
\emph{trained} on expected correctness would recover more of the room, since a
head fit to a coin-flip label may be fitting sampling noise. We therefore refit
the committed head on the same queries and models with only the supervision
target changed (table below), always \emph{evaluating} against
mean-of-$k$ so that no target is scored on its own noise, and comparing against
the per-task best model selected on the evaluation labels---the tightest
within-task comparator, so any positive gain would be genuine re-ranking. Draws
per cell are not uniform ($850$ cells have $5$, $48$ have $6$, one $7$, one
$4$; the harness retried on transport errors), so each cell is averaged over the
draws it actually has and truncated/unparsed samples are kept and graded
incorrect, as the harness did.

Expected correctness does not help: against $+10.5$pp of oracle room on these
labels, mean-of-$k$ supervision reaches $-2.24$pp where the single draw reaches
$-0.94$pp, a paired difference of $-1.60$pp ($95\%$ CI $[-3.76,+0.50]$,
$p=0.153$, query-clustered bootstrap)---no detectable improvement, with the
point estimate moving the wrong way. Denoising while staying binary
(\texttt{hard\_majority}) does not help either, so the constraint is not label
noise in the target. The negative control validates the pipeline: permuting the
soft label within $(\text{dataset},\text{model})$ destroys query-level signal
while preserving each cell's marginal, and within-task AUC falls to $0.473$
against $0.586$ for the real soft target---a real but small gap, the same
real-but-unusable pattern reported throughout. So the plateau is not an artefact
of single-draw \emph{supervision}, and the conclusion need not be scoped to it
on this slice. Scope is that of the control above ($2$ datasets, $3$ models,
$300$ queries): every gain here is negative including the paper's own
supervision, which is what a $3$-model sub-pool with a test-selected comparator
on $150$ queries per task should produce, so the load-bearing quantity is the
comparison \emph{between} targets, not their common sign. Source:
\texttt{decomp/multidraw\_supervision.py} (no new API spend---it reuses the
committed samples).

\noindent{\footnotesize\textbf{Only the supervision target changes.} Same
queries, models, encoder and head recipe; evaluation labels are always
mean-of-$k$. Oracle within-task room is $+10.54$pp for all rows (it depends on
the labels, not the router). $5$-fold cross-fit $\times$ $5$ head seeds; gain
is mean $\pm$ sd over seeds.}

\begin{center}\footnotesize
\setlength{\tabcolsep}{4pt}
\begin{tabular}{@{}lccc@{}}
\toprule
training target & gain & AUC$_{\text{w}}$ & AUC$_{\text{pool}}$ \\
\midrule
\texttt{hard\_draw0} (paper's) & $-0.94\pm0.86$ & $0.584$ & $0.594$ \\
\texttt{hard\_majority}        & $-1.66\pm0.73$ & $0.569$ & $0.580$ \\
\texttt{soft\_mean}            & $-2.24\pm1.05$ & $0.586$ & $0.599$ \\
\texttt{soft\_shuffled} (ctrl) & $-0.44\pm1.50$ & $0.473$ & $0.460$ \\
\bottomrule
\end{tabular}
\end{center}

\paragraph{Corner-case predictability.} Because $M^\star$ is dominated
by the cheapest tier, accuracy and ROC-AUC are uninformative for the
escalation decisions that carry deployment ROI; the right metrics are
PR-AUC (random $=$ prevalence) and best minority $F_1$. The original
five-tier corner-case analysis could not be reproduced from committed
code (the underlying per-tier prediction data was not preserved), so we
report a reconstruction on the main LRB pool
(\texttt{ladder\_pr\_recompute.py}, committed): the same three
corner-case targets---needs escalation beyond the task default
(prevalence $0.21$), needs a frontier model ($0.08$), none-correct
($0.18$)---scored by $5$-fold CV class-balanced logistic regression on
the MiniLM embedding vs.\ a one-dimensional query-length feature. There
the embedding sits \emph{above} length on all three corners (PR-AUC
$0.30$/$0.12$/$0.40$ vs.\ $0.20$/$0.09$/$0.23$), consistent with the
main text's finding that the embedding's edge over length is real but
small and predominantly between-task. The load-bearing observation is
unchanged: both features remain far below usable operating points---every
PR-AUC is $\le 0.40$ at base rates $0.08$--$0.21$---so the rare
high-value corner cases stay essentially unpredictable from the query
alone, corroborating within-task blindness under expected-correctness
labels and under the correct metrics for rare high-value cases.

\begin{table}[htbp]
\centering\small
\caption{$M^\star$ distribution on MATH-500 through the five-tier ladder,
under three correctness rules ($n{=}500$). Robust to threshold.}
\label{tab:ladder-mstar}
\setlength{\tabcolsep}{4pt}
\begin{tabular}{@{}lcccccc@{}}
\toprule
Rule & nova & qwen & haiku & sonnet & opus & none \\
\midrule
any-correct   & $445$ & $12$ & $9$  & $6$ & $6$  & $22$ \\
majority (used)& $428$ & $13$ & $19$ & $5$ & $10$ & $25$ \\
all-correct   & $404$ & $16$ & $24$ & $7$ & $10$ & $39$ \\
\bottomrule
\end{tabular}
\end{table}

\noindent\emph{Source:} the ladder itself was generated live via
Bedrock (label-stability and $M^\star$ counts above); the corner-case
PR-AUC reconstruction is
\texttt{routers/ladder\_pr\_recompute.py} (committed).
\section{OpenRouterBench-mixed slice (datasets and models)}
\label{apx:orb-mixed}

The ``$8$ subsets where all $17$ models ran'' are: \texttt{aime/hybrid},
\texttt{arenahard}, \texttt{arenahard\_coding},
\texttt{arenahard\_creative\_writing}, \texttt{arenahard\_math},
\texttt{gpqa/test}, \texttt{livecodebench/test},
\texttt{livemathbench/test}. The $17$ models are the $13$ frontier
models from LLMRouterBench (\texttt{gpt-5}, \texttt{gpt-5-chat},
\texttt{gemini-2.5-pro}, \texttt{gemini-2.5-flash},
\texttt{claude-sonnet-4}, \texttt{deepseek-r1-0528},
\texttt{deepseek-v3-0324}, \texttt{deepseek-v3.1-terminus},
\texttt{glm-4.6}, \texttt{kimi-k2-0905},
\texttt{qwen3-235b-a22b-2507},
\texttt{qwen3-235b-a22b-thinking-2507}, \texttt{intern-s1})
plus four open-weight $\sim\!8$B models
(\texttt{Qwen3-8B}, \texttt{DeepSeek-R1-0528-Qwen3-8B},
\texttt{glm-4-9b-chat}, \texttt{gemma-2-9b-it}). All per-query
costs are real OpenRouter API tariffs at the time of dataset
collection; no synthetic cost imputation. We keep only queries for which
\emph{all} $17$ models have a recorded score and cost (a complete table),
yielding $2{,}934$ queries; scores and costs are taken verbatim from the
released OpenRouterBench JSON, so our only additions are the model/subset
selection, the complete-table filter, and the 70/30 seed=42 split.
Two naming hazards affect anyone locating these pools: the OpenRouterBench HuggingFace
repo is named \texttt{NPULH/LLMRouterBench} and so collides with
LLMRouterBench. The two are not independent: ORB-mixed's $13$ frontier models
and their per-query records on the shared subsets are those of LRB; and
FusionBench~\citep{fusionfactory} is called ``LLMFusionBench'' in its own
paper. Our RouterBench count of $11$ models $\times$ $67$ dataset splits
resolves the RB paper's own count of $8$ datasets\,/\,$64$ tasks by
treating each of the $57$ MMLU subjects as its own split. Best-to-worst
single-model accuracy spread is $1.57\times$ on LRB and $4.06\times$ on
RB. Finally, ORB-mixed ships no per-model correctness predictions, so
there the supervised head is a per-model logistic fit on the train
embedding.

\section{Faithful baselines under one matched protocol}
\label{apx:faithful}

\begin{table*}[tbp]
\centering
\caption{\textbf{Routers cluster in a narrow band far below the
oracle; a no-embedding length rule sits inside the band.} These are
\emph{unconstrained} ($\lambda{=}0$) numbers, where routing is trivial
by design---with no budget the right move is to call the strongest
model---so routers here need not beat best-single; the cost-aware gains
of \S\ref{sec:headline} arise under a budget. Faithful reimplementations,
one metric fixed per benchmark (band spans the same $4$ learned
routers); rows not cross-comparable.}
\label{tab:official}
\setlength{\tabcolsep}{6pt}\small
\begin{tabular}{lccccc}
\toprule
Benchmark & \#routers & band & length & best-single & oracle \\
\midrule
RouterBench    & $4$ & $67.8$--$79.5$ & $79.4$ & $79.4$ & $93.9$ \\
LLMRouterBench & $4$ & $60.6$--$68.6$ & $65.3$ & $65.1$ & $84.7$ \\
FusionBench    & $4$ & $66.4$--$73.7$ & $71.3$ & $68.5$ & $89.1$ \\
EmbedLLM       & $4$ & $60.5$--$70.4$ & $69.5$ & $69.5$ & $99.4$ \\
\bottomrule
\end{tabular}
\\[2pt]
{\footnotesize The \emph{length} column is the comparison of interest:
it lands within $\sim\!3$pp of the best of the four learned routers on
every benchmark (not above them), and is $14$--$30$pp below oracle on
each (the weakest learned routers fall further still, to $38.9$pp on
EmbedLLM). Published-split anchors agree, including the $21$-router
RouterBench plateau; EmbedLLM has no cost axis (routers collapse to
best-single). FusionBench prices every query individually and so also
carries the full cost-aware decomposition, in
App.~\ref{apx:costdecomp}.}
\end{table*}

\noindent\emph{Algorithm-selection lineage.}\label{apx:algsel} The
per-instance-oracle gap the main paper decomposes is the routing form of a
question posed in algorithm selection~\citep{rice1976,satzilla}: surveys of
that literature~\citep{kerschke2019survey}, its instance-space
methodology~\citep{smithmiles2014instance}, and its standard benchmark
library~\citep{aslib} all measure best-single-versus-oracle gaps, but do not
split them into between- and within-class parts, which is the step this
paper contributes.

\noindent\emph{Family coverage note.} The main text's router taxonomy
is representative, not exhaustive; recent additions to the
discriminative-scorer family include cross-attention and
structured-feature rankers~\citep{oneheadmany,llmrank} and
budget-constrained global assignment~\citep{omnirouter}---all
query-conditioned scorers whose gains our decomposition would attribute
the same way.

\paragraph{Supervised-head hyperparameters.}\label{apx:supphead} The supervised correctness
head---an MLP trained with binary cross-entropy (BCE) to predict each
model's per-query correctness---has
width $256$, depth $2$, dropout $0.1$, lr $2\!\times\!10^{-4}$,
weight decay $10^{-5}$, batch $256$, $80$ epochs, AdamW, fixed at
seed=42 values across all benchmarks. On LLMRouterBench its input is the
strongest representation we construct: a $7$-encoder multi-view---each
view L$_2$-normalised then concatenated and reduced to $96$ dims by
PCA---over \texttt{e5-mistral-7b}, \texttt{bge-large-en-v1.5},
\texttt{all-MiniLM-L6-v2}, \texttt{all-mpnet-base-v2},
\texttt{nomic-embed-v1.5}, \texttt{bge-m3}, and
\texttt{multilingual-e5-large}. This is our own construction (not part of
any baseline), given to the supervised head only, to stress-test it with
a deliberately rich input; its per-query gain over the task policy is still
near zero (\S\ref{sec:headline}). All other routers use the single MiniLM embedding.

\paragraph{Stress-test combinations of existing signals (not proposed
methods).} To check whether combining known signals more aggressively
breaks the ceiling, we form two trivial constructions, used only as
reference points alongside the length rule. The first, a \emph{linear
fusion}, combines three signals already used by the baselines above---for
query $q$ and model $m$,
\begin{equation}
\label{eq:method-d}
\begin{aligned}
\text{score}(q,m)=\ &\alpha\,\hat p^{\text{BCE}}(q,m)+\beta\,\hat p^{\text{prior}}(m)\\
&+\gamma\,\hat p^{\text{cluster}}(q,m)-\lambda\,\widetilde{\text{cost}}(m),
\end{aligned}
\end{equation}
where $\hat p^{\text{BCE}}$ is a multi-head MLP correctness probability,
$\hat p^{\text{prior}}(m)$ the per-model training-set mean correctness,
$\hat p^{\text{cluster}}$ the Avengers-Pro per-cluster prior ($K{=}60$),
$\widetilde{\text{cost}}$ the min-max-normalised per-model cost, and
$(\alpha,\beta,\gamma)\in\Delta^2$; the router takes $\arg\max_m$.
The second, a \emph{multi-$K$ cluster ensemble}, averages Avengers-Pro's
per-cluster priors over multiple $K$ before the $\alpha$-sweep. Both are
selected per budget cell on seed=42 and re-evaluated over $5$ seeds, like
every other router; neither is a contribution---they exist to be beaten.

For an apples-to-apples comparison we reimplement each published router
per its official algorithm (we read the official code where available:
Avengers-Pro and RouterDC repos; for IRT-Router its own MIRT
formulation; Shnitzer and ProxRouter from their papers), then score
\emph{all} methods under the single AvgAcc ruler of
Section~\ref{sec:setup}. Fidelity is anchored \emph{quantitatively}
only for Avengers-Pro, whose published headline we match within $0.1$pp
($68.61$ vs.\ $68.58$, \citealp{llmrouterbench} Table~12; the anchor run
used scikit-learn $1.5$---$K$-means cluster assignment is
version-sensitive, and re-runs under other versions land $\sim\!1$pp
lower); for the other
three we claim only same-plateau reproduction
(they land within the published band, Table~\ref{tab:official}), not a
number-for-number match, since their original splits/pools differ.
The budget-sliced results (Table~\ref{tab:headtohead}) confirm the
main text---every router, learned or trivial, sits within a few points
of the best single model and far below the oracle, and the
no-embedding length rule is among them. Note the plateau is not an
artefact of under-powered reimplementations: an under-powered router
would collapse \emph{toward} the best single model, whereas Shnitzer
routes the \emph{most} (it deviates most from best-single) and is the
weakest---the opposite signature; the clustering also holds with
Shnitzer excluded. Shnitzer's outcome is moreover stable in its
neighbour count: sweeping $k\!\in\!\{3,5,10,25,50\}$ its macro rises
monotonically ($59.9\!\to\!66.8$ on LRB, $62.9\!\to\!78.8$ on RB) but
stays below the best single model and far below the oracle at every
$k$, and it keeps routing across the full pool---so its weakness is not
a mis-set $k$. Per-method
implementation details: Avengers-Pro uses $K{=}60$ clusters
(validation-selected; reproduces the published seed-42 headline, vs
$66.5$ at the $K{=}32$ default), top-$p$
aggregation, $\beta{=}9$ softmax, $\alpha$-blended perf/cost;
Shnitzer is a per-model $k$NN ($k{=}5$) correctness classifier;
ProxRouter is variance-prior, distance-tilted weighted $k$NN
($k{=}200$ neighbours, kernel bandwidth $\sigma{=}0.5$ i.e.\ $1/\tau{=}2$,
selected on seed=42 over $k\!\in\!\{10,\dots,200\}$,
$\sigma\!\in\!\{0.05,\dots,0.5\}$); IRT-Router is multidimensional 2PL
with $a,b$ linear in the query embedding and $\theta$ from a
model-profile embedding ($N{=}25$).

Table~\ref{tab:headtohead} gives the comparisons by budget. We omit ORB-mixed for the four
single-signal routers (no public correctness cache for that slice).

Tables~\ref{tab:pool-rb}--\ref{tab:pool-embed} give the per-router
$\lambda{=}0$ numbers behind the bands summarised in
Table~\ref{tab:official}, \emph{one table per benchmark} because each
benchmark evaluates a different model pool---the per-model accuracies
are not comparable across benchmarks and so must not share a row. Each
table lists that benchmark's candidate models (standalone macro
accuracy, the routers' raw material) followed by the five faithful
routers, the best single model, and the per-query oracle. For
RouterBench/LLMRouterBench the router rows match the unconstrained
column of Table~\ref{tab:headtohead}; FusionBench ($20$ models,
$14$ tasks) and EmbedLLM ($112$ models) are run by us on the public
data (seed=42 $70/30$ split, MiniLM embedding). The pattern is
identical on all four: the routing-useful routers fall within a few
points of one another and of the no-embedding length rule, far below
the oracle, and Shnitzer is the one router that consistently deviates
from the best single model yet is the weakest of the set.

\begin{table}[tbp]
\centering\small
\caption{\textbf{RouterBench} ($11$ models, $67$ datasets). Native
metric: $\lambda{=}0$ routing accuracy (macro, \%).}
\label{tab:pool-rb}
\setlength{\tabcolsep}{4pt}
\begin{tabular}{lr}
\toprule
\multicolumn{2}{l}{\emph{Model pool (standalone accuracy)}} \\
\midrule
gpt-4-1106-preview        & $79.4$ \\
claude-v1                 & $65.2$ \\
gpt-3.5-turbo-1106        & $64.6$ \\
Yi-34B-Chat               & $63.2$ \\
mixtral-8x7b-chat         & $62.9$ \\
claude-v2                 & $62.4$ \\
claude-instant-v1         & $59.0$ \\
WizardLM-13B-V1.2         & $45.9$ \\
mistral-7b-chat           & $26.0$ \\
llama-2-70b-chat          & $8.9$ \\
code-llama-instruct-34b   & $6.1$ \\
\midrule
\multicolumn{2}{l}{\emph{Routers}} \\
\midrule
Avengers-Pro              & $79.3$ \\
ProxRouter                & $\mathbf{79.5}$ \\
IRT-Router                & $79.4$ \\
Shnitzer                  & $67.8$ \\
\textbf{Length (ours)}    & $79.4$ \\
\midrule
Best single (gpt-4)       & $79.4$ \\
Oracle                    & $93.9$ \\
\bottomrule
\end{tabular}
\end{table}

\begin{table}[tbp]
\centering\small
\caption{\textbf{LLMRouterBench} ($13$ frontier models, $10$ datasets).
Native metric: AvgAcc (macro, \%).}
\label{tab:pool-lrb}
\setlength{\tabcolsep}{4pt}
\begin{tabular}{lr}
\toprule
\multicolumn{2}{l}{\emph{Model pool (standalone accuracy)}} \\
\midrule
gpt-5                          & $65.1$ \\
gemini-2.5-pro                 & $59.5$ \\
qwen3-235b-a22b-thinking       & $56.3$ \\
deepseek-r1-0528               & $55.6$ \\
glm-4.6                        & $55.5$ \\
kimi-k2-0905                   & $54.8$ \\
qwen3-235b-a22b                & $54.7$ \\
deepseek-v3.1-terminus         & $51.7$ \\
claude-sonnet-4                & $46.4$ \\
gpt-5-chat                     & $45.8$ \\
gemini-2.5-flash               & $45.7$ \\
intern-s1                      & $43.0$ \\
deepseek-v3-0324               & $42.6$ \\
\midrule
\multicolumn{2}{l}{\emph{Routers}} \\
\midrule
Avengers-Pro                   & $\mathbf{68.6}$ \\
ProxRouter                     & $68.3$ \\
IRT-Router                     & $67.4$ \\
Shnitzer                       & $60.6$ \\
\textbf{Length (ours)}         & $65.3$ \\
\midrule
Best single (gpt-5)            & $65.1$ \\
Oracle                         & $84.7$ \\
\bottomrule
\end{tabular}
\end{table}

\begin{table}[tbp]
\centering\small
\caption{\textbf{FusionBench} ($20$ models, $14$ tasks). Native metric:
$\lambda{=}0$ routing accuracy (macro, \%); all numbers run by us.}
\label{tab:pool-fusion}
\setlength{\tabcolsep}{4pt}
\begin{tabular}{lr}
\toprule
\multicolumn{2}{l}{\emph{Model pool (standalone accuracy)}} \\
\midrule
llama-3.1-70b-instruct            & $68.5$ \\
llama-3.1-nemotron-51b            & $66.9$ \\
llama-3.3-nemotron-super-49b      & $65.4$ \\
mixtral-8x22b-instruct-v0.1       & $63.8$ \\
palmyra-creative-122b             & $63.6$ \\
deepseek-r1                       & $62.9$ \\
llama-3.1-8b-instruct             & $60.4$ \\
llama3-70b-instruct               & $60.2$ \\
qwen2.5-7b-instruct               & $59.0$ \\
\emph{(11 more, down to}          & $26.2)$ \\
\midrule
\multicolumn{2}{l}{\emph{Routers}} \\
\midrule
Avengers-Pro                      & $72.9$ \\
ProxRouter                        & $\mathbf{73.7}$ \\
IRT-Router                        & $72.2$ \\
Shnitzer                          & $66.4$ \\
\textbf{Length (ours)}            & $71.3$ \\
\midrule
Best single (llama-3.1-70b)       & $68.5$ \\
Oracle                            & $89.1$ \\
\bottomrule
\end{tabular}
\end{table}

\begin{table}[tbp]
\centering\small
\caption{\textbf{EmbedLLM} ($112$ models, $10$ benchmarks). Native
metric: $\lambda{=}0$ routing accuracy (macro, \%); all numbers run by
us. Pool truncated to the top models; the remaining $102$ span
$66.9$ down to $20.3$.}
\label{tab:pool-embed}
\setlength{\tabcolsep}{4pt}
\begin{tabular}{lr}
\toprule
\multicolumn{2}{l}{\emph{Model pool (standalone accuracy, top 10 of 112)}} \\
\midrule
CausalLM-34b-beta                 & $69.5$ \\
Meta-Llama-3-70B-Instruct         & $66.9$ \\
Meta-Llama-3-70B                  & $64.0$ \\
SUS-Chat-34B                      & $63.3$ \\
Luminex-34B-v0.2                  & $62.9$ \\
UNA-SimpleSmaug-34b               & $62.7$ \\
HermesBagel-34B-v0.1              & $62.7$ \\
Luminex-34B-v0.1                  & $62.2$ \\
Nous-Hermes-2-Yi-34B              & $62.1$ \\
CCK\_Asura\_v1                    & $61.9$ \\
\emph{(102 more, down to}         & $20.3)$ \\
\midrule
\multicolumn{2}{l}{\emph{Routers}} \\
\midrule
Avengers-Pro                      & $70.2$ \\
ProxRouter                        & $\mathbf{70.4}$ \\
IRT-Router                        & $70.1$ \\
Shnitzer                          & $60.5$ \\
\textbf{Length (ours)}            & $69.5$ \\
\midrule
Best single (CausalLM-34b)        & $69.5$ \\
Oracle                            & $99.4$ \\
\bottomrule
\end{tabular}
\end{table}

\noindent\emph{Source:} \texttt{baseline\_faithful.py, proxrouter\_baseline.py}.

\emph{Correction.} The fine-tuning runs in the next paragraph truncated queries to $128$ or
$512$ tokens. They are superseded by the full-length runs of
App.~\ref{apx:pr-ft} and are kept only as a record of the submitted version.

\paragraph{Fine-tuning hyperparameter sweep (ruling out
under-tuning).}\label{apx:ftsweep} The capacity ladder (Table~\ref{tab:ft})---full fine-tune of Qwen2.5-1.5B--- could in
principle sit below the frozen probe because of a mis-tuned recipe
rather than a recoverability ceiling. We therefore grid-searched the
fine-tuned configuration: backbone LR
$\{5\!\times\!10^{-6},10^{-5},2\!\times\!10^{-5},5\!\times\!10^{-5}\}$
$\times$ weight decay $\{0,10^{-4},10^{-2}\}$ ($12$ cells; head LR
$10^{-3}$; full FT in bf16 with $8$-bit AdamW, batch $16\times2$
accumulation, $10\%$ warmup, max $10$ epochs), with
\emph{validation-selected} early stopping on a $15\%$ by-dataset
carve-out of train---test is never used for selection. Same-run frozen
baseline: test macro $65.8$ (val $69.7$).

\begin{center}\small
\setlength{\tabcolsep}{5pt}
\begin{tabular}{lccc}
\toprule
backbone LR & wd$=0$ & wd$=10^{-4}$ & wd$=10^{-2}$ \\
\midrule
$5\!\times\!10^{-6}$ & $64.9$ & $64.9$ & $65.0$ \\
$10^{-5}$            & $65.4$ & $65.1$ & $66.3$ \\
$2\!\times\!10^{-5}$ & $66.7$ & $66.5$ & $65.6$ \\
$5\!\times\!10^{-5}$ & $64.4$ & $64.1$ & $61.6$ \\
\bottomrule
\end{tabular}
\end{center}

No cell's \emph{val-selected} configuration beats the same-run frozen
probe: the val-selected winner (LR $5\!\times\!10^{-6}$, wd
$10^{-2}$) gives $66.0\pm1.0$ test macro over $3$ seeds vs.\ frozen
$65.8$ ($+0.2$pp, within $1\sigma$); the best \emph{test} cell
($66.7$, LR $2\!\times\!10^{-5}$/wd $0$) is not val-selectable and
still within noise. Larger LRs monotonically hurt ($5\!\times\!10^{-5}$
row: $61.6$--$64.4$), and probe-AUC is flat at $0.80$--$0.82$ across
the entire grid---capacity rises nowhere. A MiniLM full-FT anchor
reproduces the same pattern ($66.3$--$67.0$). Two caveats: (i) the
same-run frozen baseline ($65.8$) is below Table~\ref{tab:ft}'s frozen row
($67.5$--$67.8$) because this protocol carves $15\%$ of train into
validation---the within-run comparison is the like-for-like one; (ii)
the grid is $1$ seed/cell with $3$ on the winner, and seed spread
($\sigma\!\approx\!1$pp) exceeds every FT-vs-frozen gap observed. Note
that probe-AUC is rank-based and so insensitive to
miscalibration~\citep{niculescu2005predicting}, which is why a flat AUC across
the grid does not by itself pin the macro gap. It does not follow that
calibration is irrelevant to routing: routing takes an argmax across models,
and per-model monotone maps $g_m$ leave each model's AUC untouched while
changing $\arg\max_m g_m(s_m(x))$. So a per-model-calibrated or a
pairwise/listwise-ranked head is a lever this sweep does not test; we flag it
as untested rather than excluded.
Under-tuning does not explain the plateau. Source:
\texttt{routers/finetune\_hparam\_sweep.py},
\texttt{results/ft\_hparam\_sweep\_results.json}.
\section{Label distribution: where routing is needed, tested decoders recover little}
\label{apx:labeldist}

A natural worry is that average accuracy is insensitive to routing
because the ground-truth routing label is degenerate. The label is not
degenerate, but it is also not what a naive count suggests, and the
distinction matters. Define a query's \emph{tied-best set} as all
models that achieve its maximum score. On these benchmarks that set is
large---the mean number of tied-best models is $6.5/11$ on RouterBench,
$8.3/13$ on LLMRouterBench, $13.2/20$ on FusionBench, and $47.9/112$ on
EmbedLLM---because on the many easy queries most models answer
correctly and tie. Any per-query ``oracle-best model'' distribution
must therefore be read with care: splitting each tie fractionally
across its members spreads the mass almost uniformly over the pool
(Table~\ref{tab:labeldist}, first block), but that apparent uniformity
reflects \emph{ties}, not genuine disagreement about a single best
model.

The decision-relevant quantity is how often the best single model is
\emph{not} in the tied-best set---i.e.\ how often routing must actively
move off it. That happens on only $11.7\%$ of queries on RouterBench,
$24.9\%$ on LLMRouterBench, $19.8\%$ on FusionBench, and $40.1\%$ on
EmbedLLM (Table~\ref{tab:labeldist}, ``routing needed''; RouterBench is
$11.7\%$ under either rule). The stricter tie rule gives $11.7$--$37.6\%$
($11.7$/$23.9$/$19.5$/$37.6\%$, \texttt{label\_distribution\_audit.py}), so that
range is the one a reader reproduces; the looser rule above is wider on
three pools and no conclusion turns on which is used. On the large
remainder the best single model is already (one of) the best, so a
router that collapses to it is \emph{correct}, not lazy---which is why
collapsing scores well under AvgAcc and is not a metric artefact.

The real failure is on the ``routing-needed'' subset, and it is a
within-task one. Restricted to those queries the per-query oracle is
$100\%$ by construction, but the routers recover little of it: on
RouterBench ProxRouter reaches $0.2\%$ and Shnitzer $25.7\%$; on
LLMRouterBench $20.8\%$/$29.4\%$; on FusionBench $46.5\%$/$40.0\%$; on
EmbedLLM $18.2\%$/$29.0\%$ (macro on the subset). The spread-out router
(Shnitzer) does better \emph{here} than the collapsed ones, but pays
for it on the $80$--$88\%$ of queries where moving off the best model
is wrong, so it is the weakest router overall
(Tables~\ref{tab:pool-rb}--\ref{tab:pool-embed}). No router---learned or
trivial---reliably tells the ``routing-needed'' queries apart from the
rest: the query carries only a faint signal for that distinction
(Section~\ref{sec:headline}), enough for an embedding router to recover a
few points on LLMRouterBench but nowhere near the subset oracle.
Average accuracy is then a fair ruler: it correctly credits collapsing
where collapsing is right, and no router comes close to closing the
within-task minority where it is wrong.

\begin{table}[tbp]
\centering\small
\caption{\textbf{Routing is needed on a minority of queries, and
tested decoders recover little there.} Top: mean tied-best set size. Middle: fraction
of queries where the best single model is \emph{not} tied-best (routing
must move off it). Bottom: macro on that subset (oracle $=100\%$
there). See text.}
\label{tab:labeldist}
\setlength{\tabcolsep}{4pt}
\resizebox{\columnwidth}{!}{%
\begin{tabular}{lcccc}
\toprule
& RouterBench & LLMR.Bench & FusionB. & EmbedLLM \\
\midrule
\multicolumn{5}{l}{\emph{Tied-best set size (mean \# of pool)}} \\
mean tied-best & $6.5/11$ & $8.3/13$ & $13.2/20$ & $47.9/112$ \\
\midrule
\multicolumn{5}{l}{\emph{Routing needed (best single not tied-best)}} \\
\% of queries & $11.7$ & $24.9$ & $19.8$ & $40.1$ \\
\midrule
\multicolumn{5}{l}{\emph{Macro on routing-needed subset (oracle $=100$)}} \\
ProxRouter & $0.2$ & $20.8$ & $46.5$ & $18.2$ \\
Shnitzer   & $25.7$ & $29.4$ & $40.0$ & $29.0$ \\
\bottomrule
\end{tabular}}
\end{table}

\begin{table*}[htbp]
\centering
\small
\caption{\textbf{Protocol audit} for naive score-level fusion
(unconstrained budget). Fair 5-seed: config on seed=42, mean$\pm$std
over 5 seeds. Oracle-per-seed: config chosen per seed after seeing test
(upper bound). Cross-seed: mean of the five $\hat p$/prior matrices,
single point. Best deployable bold.}
\label{tab:protocol}
\setlength{\tabcolsep}{4pt}
\resizebox{\linewidth}{!}{%
\begin{tabular}{lllll}
\toprule
Benchmark & Single seed=42 & Fair 5-seed (deployable) & Oracle-per-seed (upper bd.) & Cross-seed (deployable) \\
\midrule
LLMRouterBench & $69.43$ & $68.98 \pm 0.40$ & $69.13 \pm 0.24$ & $\mathbf{69.47}$ \\
RouterBench    & $79.64$ & $\mathbf{79.64 \pm 0.01}$ & $79.67 \pm 0.02$ & $\mathbf{79.68}$ \\
\bottomrule
\end{tabular}%
}
\end{table*}

\noindent\emph{Source:} \texttt{label\_distribution\_audit.py}.
\section{Metric ruler audit (details)}
\label{apx:ruler}

The paper's AvgAcc (per-dataset unweighted mean) and the more
common flat accuracy differ on LLMRouterBench by $+6.24$pp on a
single operating point, because dataset sizes are highly skewed
(\texttt{simpleqa} $34.7\%$ of test queries, \texttt{aime}
$0.5\%$). The ordering between Supervised and Avengers-Pro
reverses across rulers ($+1.26$pp lead under AvgAcc becomes
$-0.10$pp deficit under pooled per-query accuracy on the same
outputs); production deployment should therefore fix the ruler in
advance. We use AvgAcc throughout the main text, matching the
LLMRouterBench convention.

\paragraph{RB binarization-threshold sensitivity.}\label{apx:rbthresh} Our RouterBench
labels binarize the release's scores at $0.5$
(\texttt{scripts/prepare\_routerbench.py}, matching the
LLMRouterBench convention). Only $2$ of RB's $67$ datasets carry
fractional scores (\texttt{grade-school-math},
\texttt{consensus\_summary}), and their values are confined to
$\{0.25, 0.5, 0.75\}$ ($4$-sample partial credit, not continuous
judge scores). Sweeping the evaluation threshold over
$\{0.3,0.4,0.5,0.6,0.7\}$ with the router fixed (its predictions were
trained on the $0.5$ labels; only evaluation labels vary, isolating
the metric question): thresholds $0.3$--$0.5$ flip $0\%$ of cells and
reproduce the paper's numbers exactly; $0.6$--$0.7$ flip $3.3\%$ (the
score${=}0.5$ ties) and move the between-task share $95\%\!\to\!96\%$,
the within-task residual $+0.73\!\to\!+0.55$pp, the median gain
$14.46\!\to\!14.35$pp, with best-single (\texttt{gpt-4-1106-preview})
and the oracle ($93.9$) unchanged. Higher thresholds slightly
\emph{strengthen} the split. Reproducing this requires the release
\texttt{.pkl}, since the committed split files already carry the
$0.5$-binarized labels; re-deriving the split from the \texttt{.pkl} also
verifies row-by-row that those files are a faithful binarization of it, on
both train and test. One reproduction hazard is worth naming: ten of the
$67$ kept datasets have exactly $100$ queries, and because the per-dataset
shuffles draw from a single seeded generator in sequence, any tie-ordering
difference in the dataset list moves those ten datasets' rows across the
split ($300$ test rows). The script reads the original order back from the
committed split rather than relying on a library's tie-break. Source:
\texttt{decomp/rb\_threshold\_sensitivity.py}.

\subsection{Routing latency on cached representations}
\label{apx:latency}

We timed 20 batched runs on one Apple M2 CPU core with NumPy 1.26.
The score tables and query embeddings were in memory. Linear combination
of the cached scores took $0.4\,\mu$s per query. The cluster lookups used
by Avengers-Pro and the multi-$K$ ensemble took $0.4$--$1.8\,\mu$s.
A CPU edge MLP with the dimensions of the GraphRouter scoring layer took
about $3\,\mu$s. These timings exclude query encoding. Computing a MiniLM
embedding on the CPU took roughly 10--15\,ms per query in this setup.
Table~\ref{tab:main} charges for the selected model call. The table's
costs exclude these latencies.

\section{Selection-clean protocol (full results)}
\label{apx:cleanprotocol}

We split the test set by dataset into a validation half and an
evaluation half ($50/50$, stratified). For each budget cell and each
method family (the linear-fusion rule; and the strongest of the AP cluster prior,
the BCE head, and the model prior), we grid-search the configuration
that maximises validation macro at cost $\leq\!B$---an identical
selection budget for every family---then evaluate that locked
configuration on the held-out half, reporting it once. To attach a
formal significance test we then bootstrap the eval-half queries
($2000$ resamples) and take the $95\%$ CI of
the (linear-fusion)-minus-best-baseline macro gap, pooled over $5$
stratified val/eval splits (Table~\ref{tab:cleanprotocol}). A CI
excluding $0$ is a significant difference; one straddling $0$ is a
statistical tie. \textbf{$9$ of $10$ CIs straddle $0$} (saturation
under leak-free selection); the sole significant gain is RB$\leq\!\$1$
($+1.52$pp, CI $[+0.14,+3.06]$), the model-prior effect at the
cheapest budget.

\paragraph{Equivalence tests and detection floor
(\texttt{decomp/tost\_mde.py}).} CI-straddles-zero is not itself
evidence of equivalence, so we add TOST (two one-sided tests, same
percentile bootstrap) at margins $\delta=1$/$2$pp and a
minimum-detectable-effect analysis ($80\%$ power at $\alpha{=}.05$,
effect injected into each cell's centered bootstrap distribution).
Results: $6$ of $10$ cells are formally \textsc{equivalent} at
$\delta{=}1$pp ($7$ at $2$pp)---all four RB ties (MDE
$0.82$--$0.98$pp) plus LRB $\le\$100$/unc (MDE $0.63$--$0.64$pp);
RB$\le\$1$ is \textsc{different} (the $+1.52$pp gain above). The
remaining three LRB cells are \textsc{inconclusive}: their MDEs are
$2.2$--$4.2$pp, so those ties are power-limited rather than
demonstrated equivalence---at those budgets a $\sim\!2$pp true effect
would sit at the detection floor. The saturation claim therefore
rests on the six fully powered cells; the three power-limited cells
are consistent with, but do not independently establish, it.

\emph{Resampling unit (disclosure).} The bootstrap in this appendix
(\texttt{routers/clean\_sig.py}, \texttt{decomp/tost\_mde.py}) resamples
\emph{queries within each dataset}, keeping every dataset present---a
stratified, not clustered, bootstrap. It therefore treats datasets as
fixed and does not propagate between-dataset variation, so the CIs and
MDEs here are narrower than dataset-clustered ones would be. This affects
only the router-vs-router saturation tests of this appendix. The bootstrap intervals for the original split in
Appendix~\ref{apx:costdecomp} resample datasets with replacement,
giving a 95\% interval of $[-0.5,+3.3]$\,pp on LRB. The main estimate
in Table~\ref{tab:main} instead uses variability across training and
test redraws and corrects approximately for their overlap. Neither
interval is the minimum detectable difference for the router comparisons
reported here.

\begin{table}[tbp]
\centering\small
\begin{tabular}{ll cc}
\toprule
Bench & Budget & Gap pp & 95\% CI \\
\midrule
\multirow{5}{*}{LRB}
 & $\leq\!\$10$  & $+0.11$ & [$-1.53$,$+1.74$] \\
 & $\leq\!\$20$  & $-0.44$ & [$-2.63$,$+0.00$] \\
 & $\leq\!\$50$  & $-0.60$ & [$-3.62$,$+1.48$] \\
 & $\leq\!\$100$ & $+0.16$ & [$-0.32$,$+0.82$] \\
 & unc.          & $+0.16$ & [$-0.31$,$+0.86$] \\
\midrule
\multirow{5}{*}{RB}
 & $\leq\!\$1$  & $\mathbf{+1.52}$ & $\mathbf{[+0.14,+3.06]}$ \\
 & $\leq\!\$2$  & $-0.10$ & [$-0.73$,$+0.36$] \\
 & $\leq\!\$5$  & $-0.10$ & [$-0.72$,$+0.40$] \\
 & $\leq\!\$10$ & $-0.11$ & [$-0.75$,$+0.38$] \\
 & unc.         & $-0.10$ & [$-0.87$,$+0.35$] \\
\bottomrule
\end{tabular}
\caption{Selection-clean significance: $95\%$ bootstrap CI (queries
resampled \emph{within} each dataset---stratified, not dataset-clustered,
so these intervals do not carry between-dataset variance; see the
disclosure above. The paper's decomposition CIs resample datasets;
$2000$ resamples, $5$ val/eval splits) on the
trivial-rule-minus-best-baseline macro gap, config selected on a
held-out validation half. \textbf{$9$ of $10$ CIs straddle $0$} (tie =
saturation); only RB$\leq\!\$1$ is significant.}
\label{tab:cleanprotocol}
\end{table}

\noindent\emph{Source:} \texttt{clean\_sig.py}.
\section{Information-emergence timeline (details)}
\label{apx:emergence}
Table~\ref{tab:emergence} gives the generation-fraction sweep for the MATH-500 comparison in Section~\ref{sec:discussion}.

\paragraph{Query-only baseline on the same pool.} The
table's $f{=}0$ cell uses agreement features, which are constant by
construction before any answer exists---its chance AUC therefore shows
only that the \emph{agreement channel} is empty at the query, not that
the query itself is. The honest comparison embeds the actual question
text (MiniLM-L6, the routers' encoder) on the \emph{same} pool, same
target (plurality-correctness), same cross-fit splits: query-only AUC
$0.33$ on GSM8K (below chance: at base rate $0.97$ only $34$ negatives
remain and the $384$-d embedding overfits under cross-fitting) and
$0.65$ on MATH-500 (above chance, consistent with the weak-but-real
query signal of \S4)---versus answer-only $0.75$ / $0.78$.
The answer-side margin is $+0.43$ (paired bootstrap CI $[+0.28,+0.58]$)
on GSM8K and $+0.13$ $[+0.02,+0.25]$ on MATH-500, and adding the query
embedding on top of the agreement features moves the AUC by $-0.049$
$[-0.11,+0.01]$ / $+0.034$ $[+0.00,+0.07]$. So the query does carry some
pool-level difficulty signal (visibly so on MATH-500), but the
post-generation agreement features dominate it and largely subsume it,
on the same pool and protocol.
\emph{Source:} \texttt{samepool\_query\_baseline.py}.

\paragraph{The full-generation AUC is not inflated by easy unanimity.}
On $56\%$ of MATH-500 questions all parsed models emit the same answer;
these unanimous cases carry no disagreement to adjudicate and inflate any
aggregate AUC. Restricting to the $44\%$ ($N{=}193$) where models actually
disagree---the only cases where the signal must work---the full-generation
AUC falls to $0.60$ (GSM8K: full $0.75$, disagreement-subset $0.77$ over
$N{=}340$, $74\%$ unanimous). The signal is therefore real on the cases
that matter, but on MATH-500 weaker than the headline aggregate; we report
both so the aggregate is not mistaken for performance on the routable
subset.

\paragraph{Storage-clipping caveat (GSM8K intermediate cells).} The
committed GSM8K traces store each model's generated text clipped to
$400$ characters; the full generations were not retained. The $f{=}1.0$
endpoint therefore uses each model's \emph{stored} answer field (parsed
from the complete generation before clipping, gold-checked) and is
exact, as is $f{=}0$ by construction; the intermediate-$f$ GSM8K cells
re-parse prefixes of the clipped text and are approximate (prefix
fractions of the clipped, not original, generation). MATH-500 is
unaffected (its file stores full text).

\begin{table}[htbp]
\centering\small
\caption{\textbf{The routing signal emerges in the answer, not the
query.} Within-pool $5$-fold cross-fit AUC of gold-free agreement
features for predicting plurality correctness, computed by re-parsing the
answer from the first $f\%$ of each model's generated text.
\emph{Coverage} is the mean fraction of the $8$ models whose answer is
already parseable by $f$. At the query the signal is chance; it climbs as
answers complete. Intermediate MATH-500 cells are \texttt{n/a}: its
\texttt{\textbackslash boxed} answer sits at the end of a long derivation,
so coverage is near zero until late and the labelled sample is too small
for a stable AUC. GSM8K \emph{full} uses the stored per-model answers
(exact); its intermediate cells re-parse storage-clipped text
(approximate; see the clipping caveat above).}
\label{tab:emergence}
\setlength{\tabcolsep}{4pt}
\begin{tabular}{lcccccc}
\toprule
gen.\ fraction & query & $10\%$ & $25\%$ & $50\%$ & $75\%$ & full \\
\midrule
GSM8K AUC      & $0.49$ & $0.47$ & $0.48$ & $0.57$ & $0.62$ & $\mathbf{0.75}$ \\
\;coverage (GSM8K) & $0$ & $.45$ & $.89$ & $.99$ & $1.0$ & $1.0$ \\
MATH-500 AUC   & $0.49$ & n/a & n/a & $0.44$ & $0.51$ & $\mathbf{0.78}$ \\
\;coverage (MATH) & $0$ & $.00$ & $.00$ & $.03$ & $.14$ & $1.0$ \\
\bottomrule
\end{tabular}
\end{table}

\noindent\emph{Source:} \texttt{info\_emergence.py}.
\section{Length rule: construction, bin-count sweep, and control}
\label{apx:length}
\paragraph{Construction.} On the training split we tokenise each query,
take its token count, and partition training queries into $Q$
equal-frequency length bins by the $(Q\!-\!1)$ empirical length
quantiles; bin edges are frozen and applied to test queries. We tabulate
$\bar a_{b,m}$, the mean correctness of model $m$ over training queries
in bin $b$ (empty bins fall back to the global per-model mean). At
inference, query $q$ is assigned to its bin $b(q)$ and scored
$s_m(q)=\bar a_{b(q),m}-\lambda\tilde c_m$ (selecting $\arg\max_m$;
$\tilde c_m$ normalised per-model cost; $\lambda{=}0$ pure accuracy).
This is the exact length analogue of Avengers-Pro's cluster prior---bins
replace K-means clusters, the leak-free per-query-cost pipeline and
$\lambda$ sweep are identical; $Q$ is selected on validation as AP
selects $K$.

\paragraph{Bin-count sweep (Table~\ref{tab:bins}).} On \textbf{RouterBench
the rule is degenerate for every $Q$}: \texttt{gpt-4} is most accurate in
every bin, so the per-bin $\arg\max$ is always \texttt{gpt-4} and the
rule collapses to best-single ($79.4$ at $\lambda{=}0$), as expected when
one model dominates. On the other pools the rule assigns different models
to different bins and accuracy traces an inverted U in $Q$ (broad optimum
$Q\!\in\![3,20]$: LRB peak $67.4$, FusionBench $71.3$, EmbedLLM $70.0$).
We use $Q{=}5$ in the head-to-head---a conservative mid-range choice
($65.3/79.4$ on LRB/RB), not the per-benchmark peak ($67.4$ on LRB).

\paragraph{Control: what length actually measures is task identity, not
difficulty.}
The per-bin $\arg\max$ does shuffle a few high-accuracy models across
bins, but the modal \emph{cheapest-correct} model (the cost-aware
deployment choice) is nearly constant across quintiles (LRB:
\texttt{deepseek-v3-0324}; RB: \texttt{mistral-7b}), and
Spearman(length, cost-rank of best model) is only $-0.16/+0.04$.
Measuring directly (difficulty $=$ fraction of pool models that fail the
query): pooled Spearman(length, difficulty) is $-0.108$ (LRB) and
$-0.080$ (RB)---slightly \emph{negative}; on LRB the shortest task
(\texttt{simpleqa}, median $89$ chars) is among the pool's hardest
($3$rd of $10$ by mean failure rate, $0.66$; the hardest,
\texttt{hle} at $0.89$, has mid-range length). What
length \emph{does} predict is which dataset a query comes from: a
quintile binning alone recovers task identity at $62.4\%$ on LRB
($1.8\times$ the $34.7\%$ majority-class chance; $36.4\%\!\approx$ chance
on RB, whose $67$ tasks cannot fit $5$ bins). Per-task length
distributions explain both numbers: LRB tasks are nearly
length-disjoint (median lengths span $89$ chars to $44$k chars, mean
dominant-quintile share $0.61$), while RB tasks concentrate equally
($0.60$) but collide. The collisions are harmless there: the per-task
best model equals the per-bin best model for $97\%$ of RB queries
(everything prefers the dominant model) versus $68\%$ on LRB---and that
$32\%$ mismatch is precisely the slice the explicit two-stage task
classifier recovers over the length rule
(Appendix~\ref{apx:twostage}). Length nears the elaborate routers not
because it measures difficulty---it does not---but because it is a cheap
task-identity proxy, and task identity is all the routers themselves
recover. \emph{Source:} \texttt{length\_difficulty\_corr.py}.

\paragraph{LLMRouterBench performance pool (Table~\ref{tab:lrbperf}).}
We add the length rule to the published per-dataset comparison of
\citet{llmrouterbench} (their performance-oriented setting: $20$
lightweight ($\sim\!7$B) models, $15$ datasets, AvgAcc on the $30\%$ test
split). This is a \emph{different} model pool from the cost-pool LRB row
of the bin-count sweep (Table~\ref{tab:bins}, $13$ flagship models), and
the contrast is the point: there the rule selected $2$--$4$ models and
tracked the routers, here one model dominates. A single model,
\texttt{Qwen3-8B}, is the overall best single (macro $69.0$ on our seed-$42$
reconstruction; $68.0$ in the published five-seed table) and wins the
train-\!$\arg\max$ in four of the five token-length quintiles; the middle
quintile instead selects \texttt{NVIDIA-Nemotron-Nano-9B}. The length rule
therefore does \emph{not} collapse exactly onto best-single: it re-routes
that quintile to a different model and, per dataset, departs from
best-single on $9$ of $15$ tasks (from $-12.0$pp on HumanEval and $-6.6$
on Knights-and-Knaves to $+2.5$ on BBH). Net, those departures \emph{lose}
slightly---length macro $67.6$ versus best-single $69.0$
($-1.4$pp)---because the coarse length cut does not track which model wins
each query. This is the honest converse of the length rule's near-parity
with learned routers on pools \emph{without} a dominant model: where one
model dominates, coarse length carries no usable routing signal, it cannot
even match best-single, and a trained router is needed to recover the few
points that remain (EmbedLLM/Model-SAT/Avengers clear best-single by
$2$--$4$pp, all still far below the per-query oracle $91.6$)---points that,
by the budget-sliced grid above, are largely cost-tier (between-task)
structure.

\paragraph{Decomposition on the performance pool.} Do those few
recovered points come from within-task re-ranking? We run the full
decomposition on this pool (no cost axis, $\lambda{=}0$, pure
accuracy; kNN-$50$ router on the shared MiniLM embedding, our seed-$42$
reconstruction): best-single (Qwen3-8B) $62.7$, train-selected task
policy $65.3$ (between-task $+2.5$pp), router $64.9$---within-task
residual $\mathbf{-0.4}$pp (CI $[-2.6,+1.6]$, dataset-clustered
$B{=}2000$), i.e.\ the router does \emph{not} clear its own task
policy. The task-mean ablation agrees ($+0.75$pp), while the oracle
within-task room is again large ($+19.5$pp above the test-selected
task oracle $67.5$; per-query oracle $87.0$). The pool where the
length rule fails is therefore \emph{not} a counterexample to the
split: what the learned routers recover here beyond best-single is
still task-identity structure (which length happens to read badly on
this pool), not per-query re-ranking. Source:
\texttt{decomp/perfpool\_decomp.py}.

\begin{table}[htbp]
\centering\small
\caption{Length rule added to the LLMRouterBench performance-pool
comparison of \citet{llmrouterbench} (their Table~11; $20$ models, AvgAcc
over $15$ datasets, $30\%$ test split). Router/best-single/oracle rows are
the \emph{published} values; the \textbf{length rule is our computation} on
the same pool (seed-$42$ split, canonical token-length quintiles), macro
$67.6$---it re-routes one length quintile to
\texttt{NVIDIA-Nemotron-Nano-9B} and ends up $\sim\!1.4$pp \emph{below}
best-single. Both
single-signal entries trail the learned routers and sit far below the
oracle.}
\label{tab:lrbperf}
\begin{tabular}{lc}
\toprule
Method & AvgAcc \\
\midrule
Random Router            & $48.8$ \\
RouterDC                 & $61.3$ \\
\textbf{Length rule} ($Q{=}5$, ours) & $\mathbf{67.6}$ \\
Best single (\texttt{Qwen3-8B}) & $68.0$ \\
GraphRouter              & $70.3$ \\
EmbedLLM                 & $71.2$ \\
Model-SAT                & $71.9$ \\
Avengers                 & $71.9$ \\
\midrule
Dataset oracle           & $73.1$ \\
Per-query oracle         & $91.6$ \\
\bottomrule
\end{tabular}
\end{table}

\noindent\emph{Source:} \texttt{prompt\_normalization.py}.
\section{Budget-sliced head-to-head (full grid)}
\label{apx:headtohead}
\begin{table}[htbp]
\centering\small
\caption{Budget-sliced AvgAcc (\%) under one matched protocol. Bold:
within $1$pp of the row max (descriptive; inferential ties in
Table~\ref{tab:protocol}). $^\dagger$ marks mid-budget cells where a
router leads by cost-tier matching---the bulk of routing value, which a
length rule also captures (Appendix~\ref{apx:length}). On \textbf{LRB} the
embedding routers lead length/best-single by $\sim\!3$pp, whose robust
part is between-task (\S\ref{sec:headline}). Oracle: LRB $84.7$, RB
$93.9$. ORB-mixed (the third budget-sliced pool) has no public
correctness cache for the four single-signal routers, so it enters only
the robustness sweeps, not this grid.}
\label{tab:headtohead}
\setlength{\tabcolsep}{4.5pt}
\begin{tabular}{ll ccccc c}
\toprule
& Budget & AP & Shn & Prox & IRT & \textbf{Len} & BS \\
\midrule
\multirow{5}{*}{\rotatebox{90}{LRB}}
 & $\leq\!\$10$  & $45.0$ & $53.9$ & $\mathbf{55.9}$ & $\mathbf{56.1}$ & $55.0$ & $54.7$ \\
 & $\leq\!\$20$  & $\mathbf{59.6}$ & $55.4$ & $\mathbf{60.4}$ & $58.2$ & $55.0$ & $54.8$ \\
 & $\leq\!\$50$  & $60.7$ & $57.2$ & $\mathbf{61.8}^\dagger$ & $60.3$ & $56.1$ & $56.3$ \\
 & $\leq\!\$100$ & $\mathbf{66.2}$ & $60.6$ & $\mathbf{66.1}$ & $64.8$ & $\mathbf{65.1}$ & $56.3$ \\
 & unc.          & $\mathbf{68.6}$ & $60.6$ & $\mathbf{68.3}$ & $67.4$ & $65.3$ & $65.1$ \\
\midrule
\multirow{5}{*}{\rotatebox{90}{RB}}
 & $\leq\!\$1$   & $42.4$ & $29.5$ & $26.0$ & $26.0$ & $\mathbf{45.9}$ & $\mathbf{45.9}$ \\
 & $\leq\!\$2$   & $\mathbf{64.3}$ & $59.3$ & $\mathbf{63.9}$ & $\mathbf{63.4}$ & $\mathbf{63.5}$ & $62.9$ \\
 & $\leq\!\$5$   & $65.4$ & $63.7$ & $\mathbf{69.2}^\dagger$ & $65.0$ & $65.2$ & $64.6$ \\
 & $\leq\!\$10$  & $65.4$ & $67.8$ & $\mathbf{74.3}^\dagger$ & $70.0$ & $65.2$ & $64.6$ \\
 & unc.          & $\mathbf{79.3}$ & $67.8$ & $\mathbf{79.5}$ & $\mathbf{79.4}$ & $\mathbf{79.4}$ & $\mathbf{79.4}$ \\
\bottomrule
\end{tabular}
\end{table}

\noindent\emph{Source:} \texttt{length\_budget\_table.py}.

\section{Supporting tables}
\label{apx:supptables}
Tables moved from the body for space: the length-rule bin-count sweep (Table~\ref{tab:bins}), the $\lambda{=}0$ public-RouterBench plateau reproduction (Table~\ref{tab:plateau}), and the length-vs-ProxRouter disagreement decomposition (Table~\ref{tab:disagree}). We also place the full pairwise model-choice agreement matrix here (Table~\ref{tab:agree}).

\begin{table}[tbp]
\centering\small
\caption{Pairwise \textbf{model-choice} agreement (\%) at $\lambda{=}0$.
Upper triangle = RouterBench, lower = LLMRouterBench. Read against the
marginal-matched null (RB: $\kappa\!\approx\!0$, agreement is chance;
LRB Len-vs-Prox/AP: null $\sim\!41\%$, $\kappa\!\approx\!0.4$;
Appendix~\ref{apx:overlap-robust}). AP=Avengers-Pro, Shn=Shnitzer, Prox=ProxRouter,
IRT=IRT-Router, Len=Length, BS=Best-single.}
\label{tab:agree}
\setlength{\tabcolsep}{4pt}
\begin{tabular}{lcccccc}
\toprule
 & AP & Shn & Prox & IRT & Len & BS \\
\midrule
AP   & --     & $24$ & $95$ & $93$ & $92$ & $92$ \\
Shn  & $21$   & --   & $24$ & $24$ & $25$ & $25$ \\
Prox & $82$   & $21$ & --   & $95$ & $95$ & $95$ \\
IRT  & $57$   & $19$ & $66$ & --   & $95$ & $95$ \\
Len  & $59$   & $18$ & $66$ & $64$ & --   & $100$ \\
BS   & $34$   & $18$ & $31$ & $19$ & $22$ & --   \\
\bottomrule
\end{tabular}
\end{table}

\begin{table}[tbp]
\centering\small
\caption{\textbf{Length-rule accuracy ($\lambda{=}0$ macro AvgAcc, \%)
vs.\ bin count $Q$}, with the number of distinct models the rule ends
up selecting. RouterBench is flat at the best-single value for all $Q$
(it always picks \texttt{gpt-4}; length is unused); the others show an
inverted-U---collapse at small $Q$, overfit at large $Q$, optimum at
$Q\!\in\![3,20]$. ``\#m'' = distinct models selected.}
\label{tab:bins}
\setlength{\tabcolsep}{4pt}
\resizebox{\columnwidth}{!}{%
\begin{tabular}{lcccccccc}
\toprule
$Q$ & $1$ & $2$ & $3$ & $5$ & $10$ & $20$ & $50$ & $100$ \\
\midrule
RouterBench    & $79.4$ & $79.4$ & $79.4$ & $79.4$ & $79.4$ & $79.4$ & $79.4$ & $79.4$ \\
\;\#m          & $1$ & $1$ & $1$ & $1$ & $1$ & $1$ & $1$ & $1$ \\
LRB (cost pool) & $59.5$ & $64.4$ & $65.8$ & $65.3$ & $66.7$ & $\mathbf{67.4}$ & $66.9$ & $66.2$ \\
\;\#m          & $1$ & $2$ & $2$ & $3$ & $3$ & $3$ & $4$ & $7$ \\
FusionBench    & $68.5$ & $70.5$ & $70.9$ & $70.2$ & $70.3$ & $\mathbf{71.3}$ & $70.0$ & $68.8$ \\
\;\#m          & $1$ & $2$ & $3$ & $5$ & $5$ & $5$ & $7$ & $12$ \\
EmbedLLM       & $66.9$ & $66.3$ & $\mathbf{70.0}$ & $69.5$ & $67.7$ & $67.9$ & $67.5$ & $67.7$ \\
\;\#m          & $1$ & $2$ & $3$ & $3$ & $4$ & $7$ & $10$ & $16$ \\
\bottomrule
\end{tabular}}
\end{table}

\begin{table}[tbp]
\centering\small
\caption{Routing accuracy at $\lambda{=}0$ on the full public
RouterBench ($11$ models, $36$k queries), \citet{routingplateau}
protocol. All routers and the no-embedding length rule fall within
$0.2$pp of best-single, $\sim\!12$pp below oracle---the published
$21$-router plateau.}
\label{tab:plateau}
\begin{tabular}{lc}
\toprule
Method & Routing acc.\ ($\lambda{=}0$) \\
\midrule
Oracle (per-query) & $96.40$ \\
\midrule
IRT-Router & $84.93$ \\
ProxRouter & $84.82$ \\
$k$NN & $84.86$ \\
Avengers-Pro & $84.49$ \\
Best single model & $84.74$ \\
\textbf{Length rule (no embedding)} & $\mathbf{84.74}$ \\
\bottomrule
\end{tabular}
\end{table}

\begin{table}[tbp]
\centering\small
\caption{\textbf{Length-rule vs.\ ProxRouter disagreements}
($\lambda{=}0$, Len $Q{=}5$). Most ($68\%$) are score-ties; on the
rest ProxRouter's net edge is small ($\sim\!3$pp macro) and, as the
sub-pool analysis below shows, does not replicate beyond this pool
(Appendix~\ref{apx:overlap-robust}).}
\label{tab:disagree}
\setlength{\tabcolsep}{4pt}
\begin{tabular}{lcc}
\toprule
& LRB & RB \\
\midrule
agree on model & $66.1\%$ & $95.4\%$ \\
disagree & $33.9\%$ & $4.6\%$ \\
\midrule
\multicolumn{3}{l}{\emph{of the disagreements:}} \\
\;score-tie (routing-irrelevant) & $68\%$ & $80\%$ \\
\;ProxRouter better & $21\%$ & $11\%$ \\
\;Length better & $12\%$ & $\phantom{0}9\%$ \\
\midrule
mean score on disagree set & $.494/.583$ & $.838/.856$ \\
\;(Length\,/\,ProxRouter) & & \\
overall macro (L\,/\,Prox) & $65.3/68.3$ & $79.4/79.5$ \\
\bottomrule
\end{tabular}
\end{table}

\section{Query-measurable within-task routing across neighbourhood sizes}
\label{apx:qceiling-testonly}
The within-task $k$NN result of Section~\ref{sec:why} is robust to the
neighbourhood size. On the deployable test-split ruler (train fit, test
eval, $\lambda{=}0$), the per-task group-mean argmax over the query
embedding yields, over the between-oracle:
\begin{center}\small\setlength{\tabcolsep}{3pt}
\begin{tabular}{lccc}
\toprule
$k$ & $200$ & $50$ & $10$ \\
\midrule
LRB (between $66.3$) & $66.7$ ($+0.4$) & $66.3$ ($+0.0$) & $63.0$ ($-3.3$) \\
RB \;(between $78.9$) & $78.9$ ($+0.0$) & $78.9$ ($-0.0$) & $72.6$ ($-6.3$) \\
\bottomrule
\end{tabular}
\end{center}
At no neighbourhood size does the pure query-measurable router clear the
between-oracle by more than $0.3$pp; finer neighbourhoods only overfit
and fall well below best-single. So the query, conditioned on task and
used directly, buys essentially \emph{no} within-task routing---the
$+2.0$pp on full LRB in Table~\ref{tab:decomp} comes only from
ProxRouter's cross-task pooling, and even that does not replicate
(Appendix~\ref{apx:subpool}). The conclusion is not an artefact of
neighbourhood resolution.

\section{The within-task gain does not replicate: pool and benchmark robustness}
\label{apx:subpool}
On the original split the embedding router (ProxRouter, $\lambda{=}0$)
beats best-single by $+3.2$pp. That gain decomposes into a between-task part
(knowing which dataset a query belongs to, captured by the deployable
train-selected between-oracle, $+1.2$pp) and a within-task per-query
part (what the embedding adds \emph{on top} of the between-oracle,
$+2.0$pp). On this one pool the within-task part is actually the larger
of the two; the question is whether it is \emph{real} or an artefact of
this particular pool. We test whether
the within-task part is robust two ways: (i) across three held-out
non-dominated $7$-model sub-pools of the $13$ LRB models (a model is
kept only if it is train-best on at least one dataset, so each sub-pool
still has routing room), and (ii) on a second, independent non-dominated
benchmark, FusionBench ($20$ models, $14$ datasets), with the identical
router and ruler (Table~\ref{tab:subpool}).

The verdict is consistent and strong. ProxRouter beats best-single by
$+2.4$ to $+7.0$pp on \emph{every} pool of both benchmarks---the gain
over best-single replicates. But its gain over the deployable
between-oracle---the genuine within-task component---is at most $+2.0$pp
(full LRB, the optimistic outlier) and is $\approx\!0$ everywhere else:
$+0.3/-0.2/+1.9$ on the LRB sub-pools (mean $+0.7$), and $-0.9$ on full
FusionBench with $-1.4/-1.2/+1.4$ on its sub-pools (mean $-0.4$); across
all six sub-pools the mean is $+0.1$pp. So although on full LRB the
within-task part ($+2.0$) is nominally the larger half of the $+3.2$, it
does \emph{not replicate}: it vanishes the moment we change the pool,
whereas the between-task part persists. The only \emph{robust} component
of the embedding's advantage over best-single is therefore the
between-task one (knowing the dataset); the within-task per-query slice
is $\leq\!2$pp on the single most favourable pool and $\approx\!0$ on
average across pools and benchmarks. This is the operational form of the
plateau---a statement about what the tested query-side methods recover, not
an information-theoretic limit: even when routing has room, the query
reliably buys you the dataset prior and little more.

How much room a pool leaves is partly predictable from its structure.
Over $45$ random sub-pools (LRB/RB/Fusion), the embedding router's gain
over best-single correlates with a simple \emph{dominance} statistic
$\mathrm{BS}/\mathrm{ORC}$ (how close the best single model already is to
the oracle): $r{=}{-}0.43$, with pools at dominance $>\!0.84$ yielding
essentially zero gain (one model is already near-oracle---nothing to
route). The relationship is only moderate---at mid dominance the gain
still scatters several points---so dominance bounds the \emph{opportunity}
for routing, not the realized gain, consistent with the within-task
channel being near-empty regardless.

\begin{table}[tbp]
\centering\small
\caption{\textbf{The embedding router's within-task gain does not
replicate, on two independent non-dominated benchmarks.} ProxRouter
($\lambda{=}0$) vs.\ best-single and vs.\ the deployable (train-selected)
between-oracle, on each full pool and three held-out non-dominated
$7$-model sub-pools (drawn so $\geq\!2$ models are train-best on some
dataset, i.e.\ routing has room). The gain over best-single replicates
everywhere ($+2.4$ to $+7.0$pp); the within-task component (over
between-oracle) is $\approx\!0$ on average---the LRB full-pool $+2.0$ is
the only pool where it clears $2$pp.}
\label{tab:subpool}
\setlength{\tabcolsep}{4pt}
\begin{tabular}{llccccc}
\toprule
& Pool & best & btwn & Prox & $-$best & $-$btwn \\
& & single & oracle & ($\lambda{=}0$) & & \\
\midrule
\multirow{4}{*}{LRB}
 & Full ($13$)  & $65.1$ & $66.3$ & $68.3$ & $+3.2$ & $+2.0$ \\
 & Sub 1 ($7$)  & $55.6$ & $60.6$ & $60.9$ & $+5.3$ & $+0.3$ \\
 & Sub 2 ($7$)  & $59.5$ & $62.2$ & $62.0$ & $+2.4$ & $-0.2$ \\
 & Sub 3 ($7$)  & $65.1$ & $66.4$ & $68.3$ & $+3.2$ & $+1.9$ \\
\midrule
\multirow{4}{*}{Fusion}
 & Full ($20$)  & $68.5$ & $74.7$ & $73.7$ & $+5.3$ & $-0.9$ \\
 & Sub 1 ($7$)  & $65.4$ & $73.7$ & $72.3$ & $+7.0$ & $-1.4$ \\
 & Sub 2 ($7$)  & $66.9$ & $72.2$ & $71.0$ & $+4.2$ & $-1.2$ \\
 & Sub 3 ($7$)  & $68.5$ & $69.9$ & $71.3$ & $+2.8$ & $+1.4$ \\
\midrule
\multicolumn{6}{l}{\emph{mean within-task gain ($-$btwn), $6$ sub-pools} } & $+0.1$ \\
\bottomrule
\end{tabular}
\end{table}

\noindent\emph{Source:} \texttt{subpool\_decomp.py}.
\section{Task-partition sensitivity}
\label{apx:partition}
Because the between-/within-task split is defined relative to the task
partition $T$, a natural objection is that our dataset-label $T$ is
misaligned with latent capabilities---that a finer or more
capability-aware partition would reveal within-task signal the router is
actually exploiting. We test this directly by recomputing the cost-aware
decomposition (median over budgets where routing matters) under five
partitions of the \emph{same} LRB frontier: the benchmark dataset labels
(our default), a coarse $5$-way domain map,
length quintiles, the product dataset$\times$length-quintile, and
$K$-means clusters on the query embedding ($K$ set to the dataset count,
the semantic, capability-aligned partition the objection invokes). The
between-task share of the router's gain is reported in
Table~\ref{tab:original-partition}.
The domain map here is math/code/logic/knowledge/chat with an
\texttt{other} fallback, giving $5$ groups on each pool (LRB has no
\emph{logic} dataset, RB no \emph{chat} one). It is deliberately
\emph{not} the $4$-way math/code/QA/other map of
App.~\ref{apx:costdecomp}: two independent coarsenings, which is why
their coarse rows differ ($80\%$ here, $65\%$ there, on LRB).

The result is the opposite of the objection: \textbf{the between-task
share stays dominant under every partition, and is \emph{highest}---the
within-task residual \emph{smallest}---under the capability-aligned
partition the objection invokes.} The share is not monotone in partition
granularity (it is a property of each specific partition, not of its
resolution): on LRB the residual is largest under the crude
partitions (length quintiles: $+3.6$pp; coarse domains $+2.0$pp), yet
the intermediate dataset$\times$length product ($+2.2$pp) sits above the
native dataset labels ($+1.9$pp) rather than below them. What matters is
the endpoint: the residual is smallest under the
capability-aligned K-means partition the objection invokes ($90\%$
between, $+1.2$pp residual). RB is starker: the K-means partition
drives the residual \emph{negative} ($-0.5$pp; the task policy beats
the router), and every partition keeps it $\le\!+2.8$pp. In no
partition does the within-task residual become the dominant term; the
more the partition captures latent capability, the more the value is
between-task, confirming that the residual is small \emph{because} the
query mainly conveys coarse context, not because dataset labels hid a
per-query signal.

\begin{table}[htbp]
\centering\small
\caption{\textbf{Between-task share of the router's cost-aware gain under
five task partitions, on LRB and RB} (median over budgets with gain
$>\!1$pp). The between-task share is dominant under all five; it is
highest---and the within-task residual $\approx\!0$---under the
capability-aligned clusters, and the residual is largest under the
crudest partitions (length quintiles, coarse domains). The ordering is
not monotone in granularity. On RB (whose dataset labels are already $67$ fine MMLU
subjects) the residual is $\approx\!0$ under every partition---a
between-task share at the $\approx\!100\%$ ceiling means the router adds
nothing per-query beyond the cost tier.}
\label{tab:original-partition}
\setlength{\tabcolsep}{4pt}
\begin{tabular}{lcc cc}
\toprule
 & \multicolumn{2}{c}{LRB} & \multicolumn{2}{c}{RB} \\
\cmidrule(lr){2-3}\cmidrule(lr){4-5}
Partition $T$ & between & within & between & within \\
\midrule
coarse domain            & $80\%$ & $+2.1$ & $94\%$ & $+0.8$ \\
length quintile          & $63\%$ & $+3.6$ & $99\%$ & $+0.1$ \\
dataset (default)        & $86\%$ & $+1.7$ & $95\%$ & $+0.7$ \\
dataset $\times$ length  & $81\%$ & $+2.0$ & $80\%$ & $+2.8$ \\
K-means (capability)     & $\mathbf{92\%}$ & $\mathbf{+1.0}$ & $\mathbf{103\%}$ & $\mathbf{-0.3}$ \\
\bottomrule
\end{tabular}
\\[2pt]
{\footnotesize within-residual in AvgAcc pp; share $>\!100\%$ = the
train-selected task policy exceeds the realized router, i.e.\
within-task residual $<\!0$.}
\end{table}

\noindent\emph{Source:} \texttt{decomp/partition\_sweep\_full.py} (the
five-partition sweep; \texttt{partition\_robustness.py} covers the first
three). Every cell is computed from committed code and data. Individual
cells carry a few points of implementation sensitivity---which is why the
table is read for its ordering and for the dominance of the between-task
column rather than for cell-level precision; both of those are stable
across every variant of the sweep we ran.
\section{Format-homogeneous single-domain decomposition}
\label{apx:homogeneous}
A sharper form of the partition objection is that our ``tasks'' are
distinct public datasets with distinct \emph{formats} and length
distributions, so cost-tier value is trivially recoverable from surface
features and the within-task question is conditioned away; real serving
traffic is more format-homogeneous, and on a single-domain stream the
between-task share might collapse and the within-task question become
``most of the game.'' We test this directly on the pool that most
resembles a homogeneous deployment stream: the \textbf{$57$ MMLU subjects
of RouterBench} ($4{,}233$ test queries, $11$ models), which share one
identical four-choice multiple-choice format and one knowledge-QA domain.

\emph{(A) The split survives inside one format.} With $T$ the MMLU subject
(a fine, capability-aligned partition within a single format), the
cost-aware decomposition gives a between-task share of $\mathbf{94\%}$ and
a within-task residual of $+0.9$pp ($6\%$ of the $+14.7$pp router gain).
The $82$--$95\%$ between-task finding is therefore \emph{not} an artefact of
cross-dataset format or length heterogeneity---it holds when every query
has the same format.

\emph{(B) The homogeneous-stream limiting case.} Collapsing $T$ to a
\emph{single bucket}---the literal homogeneous stream, where between-task
value is zero by construction---makes the within-task term $100\%$ of the
routing opportunity, exactly as the objection anticipates. That opportunity
is large: the per-query oracle sits at $95.3$ versus a best-single/task
policy of $80.8$, a $\mathbf{+14.5}$pp within-task room. Yet no tested
query-side family recovers it: a trained supervised head lands $-0.004$pp
below best-single ($-0.03\%$ of the room) and a within-stream $k$NN
($k{=}100$) $-0.0004$pp ($-0.003\%$), and the per-model probe
AUC \emph{controlled for subject} is $\mathbf{0.569}$ ($\approx$chance).
(The pooled-over-MMLU probe AUC of $0.696$ is between-subject difficulty
signal---i.e.\ the cost-tier signal---which vanishes once the subject is
held fixed.) On the homogeneous stream the objection says would flip the
result, within-task does become the whole game and query-based routing
recovers essentially none of it---a \emph{stronger} within-task-blindness
result, not a refutation. Source: \texttt{homogeneous\_domain\_decomp.py}.

\section{Near-optimal-set and escalation targets}
\label{apx:nearopt}
Predicting the exact cheapest-correct $M^\star$ may be unnecessarily
strict: a router only needs a \emph{good-enough} model, so near-zero
exact-$M^\star$ recovery could understate usable within-task signal. We
re-run the within-task recovery (per-dataset, controlling for $T$) with
three relaxed, decision-relevant targets. \textbf{(T1) Accuracy-only
re-ranking}: relax $M^\star$ to any accuracy gain (ignore cost tie-breaks),
and measure how much of the within-task \emph{accuracy} room a query $k$NN
recovers---LRB room $+18.4$pp, recovered $+0.7$pp ($4\%$); RB room
$+15.0$pp, recovered $-0.1$pp ($-1\%$). \textbf{(T2) Escalation}: does the
query need a model costlier than its task default? LRB within-task probe
AUC $0.564$ ($\approx$chance); on RB the base rate is $0.00$ (its dominant
model is never escalated past---an uninformative cell, consistent with the
RB pool degeneracy). \textbf{(T3) Cheap-model-fails} (cheapest model wrong,
some model right): LRB AUC $0.596$, RB AUC $0.535$ ($\approx$chance).
Relaxing the target does not surface recoverable within-task signal---query
recovery stays $\approx\!0\%$ (T1) and $\approx$chance (T2, T3) within a
task---so the recoverability plateau is not an artefact of the strict
cheapest-correct label. Source: \texttt{near\_optimal\_recovery.py}.

\section{Is within-task blindness an imbalance/metric artefact? And an
evaluation protocol}
\label{apx:imbalance}
Within a task one model usually dominates, so the routing-relevant cases
(the task-default best-single \emph{fails} but another model wins) are a
minority (LRB base rate $0.17$; this is the broader ``any better model''
target, distinct from the strictly-costlier escalation of
Appendix~\ref{apx:nearopt}, hence the slightly different base rate). One
might worry the near-zero recovery is then an artefact of (i)
imbalance-naive learners collapsing to the majority ``default'' and (ii)
macro accuracy being unable to see the minority. We test both, task-controlled on LRB (the load-bearing pool),
with imbalance-aware learners and minority-focused metrics (PR-AUC
\emph{lift} over base rate, recall at precision $\ge\!0.5$).

\paragraph{Imbalance-aware learners do not help.} Class-weighted
(\texttt{balanced}) logistic regression and random oversampling sit
\emph{at or below} the naive probe on every metric, for both per-model
correctness (naive AUC $0.622$, lift $1.55$; balanced $0.621$, $1.53$) and
the escalation decision (naive AUC $0.576$, lift $1.83$; balanced $0.568$,
$1.75$). Reweighting/resampling does not unlock the minority, so the
plateau is not a class-weighting failure (\texttt{imbalance\_within\_task.py}).

\paragraph{Dedicated anomaly detectors do not help.} Reframing routing as
corner-case/fraud detection and applying purpose-built detectors to the
escalation minority, all are $\approx$chance and \emph{worse} than the
supervised probe: IsolationForest AUC $0.512$, OneClassSVM $0.521$, LOF
$0.524$, $k$NN-distance $0.571$, vs.\ supervised $0.585$. Anomaly detection
needs the anomalies to be separable in feature space; within-task from the
query they are not (\texttt{anomaly\_corner\_detection.py}).

\paragraph{Which observable would catch the corner cases?} For the
escalation cases the classifier misses, no \emph{cheap} channel separates
them at a usable operating point: query embedding (AUC $0.531$), length
($0.541$), $k$NN-locality ($0.577$), and---notably---\emph{observing one or
two cheap models' correctness} ($0.582$/$0.584$, recall@$P\!\ge\!0.5$ of
$0.00$). The last refutes a collaborative-filtering shortcut: within a task,
model correctness is closer to independent than low-rank, so a cheap
observed outcome barely predicts whether the strong default fails. Only
observing all other models approaches usefulness (AUC $0.614$), and the
full-content answer-agreement signal of \S\ref{apx:emergence} (AUC $0.75$--$0.78$) is
the sole channel that recovers the minority---expensive and answer-side, not
a cheap pre-generation observable (\texttt{badcase\_direction\_analysis.py}).

\paragraph{Metric critique, made actionable.} The minority \emph{is} weakly
predictable (escalation PR-AUC lift $1.8\times$) yet invisible under
ROC-AUC $0.576$ or macro accuracy---so macro accuracy is too coarse to
locate the bottleneck. We therefore recommend routing evaluations report
minority-focused detection metrics (PR-AUC lift over base rate, recall at a
fixed precision on the decision-relevant subset) \emph{alongside} average
accuracy: they reveal that the query signal is real but far too weak to act
on (recall@$P\!\ge\!0.5\!\approx\!0.13$), which averaged accuracy hides.

\section{Two-stage router: task classifier $\to$ per-task policy}
\label{apx:twostage}
Since task identity is highly recoverable from the query ($96.9\%$ LRB,
$90.0\%$ RB, logistic on MiniLM), the decomposition itself suggests a fully
deployable two-stage baseline: \emph{predict the task, then apply the
train-selected per-task cost-aware policy}. On the canonical budget sweep
its median gain over the cost-matched best-single is:

\begin{center}\small
\begin{tabular}{@{}lcc@{}}
\toprule
 & LRB & RB \\
\midrule
length rule & $+9.5$pp ($77\%$) & $+14.2$pp ($98\%$) \\
\textbf{two-stage (pred.\ task)} & $\mathbf{+10.4}$pp ($\mathbf{84\%}$) & $+14.1$pp ($97\%$) \\
true-task policy & $+10.1$pp ($82\%$) & $+13.7$pp ($95\%$) \\
realized router & $+11.6$pp ($100\%$) & $+14.5$pp ($100\%$) \\
\bottomrule
\end{tabular}
\end{center}

Both figures in a cell are medians over the budget grid, taken
\emph{separately}: pp is the median gain, and the percentage is the median of
the per-budget ratios---not the ratio of the two medians, so they need not
divide ($10.4/11.6=90\%$, but the median ratio is $84\%$). Median-of-ratios
gives every budget equal weight, as elsewhere in the paper.

The two-stage router beats the length rule on LRB and reads slightly
\emph{above} the true-task policy here. That last gap is not resolvable and we
do not claim it: this table reads a step-function baseline at two different
realized costs, so it can reward whichever policy lands just past a cost
breakpoint. Redone on the headline hull at a common budget with a clustered
interval, the difference is $+0.13$pp $[-0.40,+0.91]$ (LRB) and the deployable
predicted-task policy is \emph{level with} the label-reading one---see
App.~\ref{apx:costdecomp}, which supersedes this cell as the source of the
deployability claim and which the main text follows. What does survive is the
edge over length, and that is exactly the between-task
signal length \emph{misses}: same-length queries from different tasks fall
in the same length bin and are mis-routed, whereas the task classifier
(recovering task identity at $96.9\%$) separates them---which is why
$84\%>77\%$ on LRB. Crucially both still recover $\approx\!0$ within-task,
so the gap between them is entirely a matter of \emph{how well each reads
the task}, not per-query re-ranking. This sharpens the practitioner
advice: the best cheap deployable policy is a task classifier plus a
per-task policy ($84$--$97\%$ of the learned router's gain, with \emph{no}
per-query model scoring); length is the zero-training fallback
($77$--$98\%$). Source: \texttt{two\_stage\_router.py}.

\paragraph{An off-the-shelf industrial router suffices.} The two-stage
architecture is not hypothetical: it is what production ``semantic
routing'' layers already implement. We run
\texttt{semantic-router}~\citep{semanticrouter}---a widely used
open-source library that maps a query to a predefined route by embedding
similarity to example utterances---with one route per LRB dataset ($50$
random train queries as utterances, its default MiniLM-L6-v2 encoder,
threshold $0$), composed with the train-selected per-task best model. At
$\lambda{=}0$ it scores $65.3$ macro---level with the length rule
($65.3$), above best-single ($65.1$), and $1$pp under the true-task
policy ($66.3$)---despite recovering task identity at only $79.7\%$
(its utterance-similarity classifier is weaker than a fitted logistic,
$96.9\%$). A deployed intent router therefore already captures the
recoverable (between-task) value with \emph{no} per-query model scoring;
consistent with the decomposition, nothing in the tool addresses the
within-task residual. Source: \texttt{semantic\_router\_baseline.py}.

\section{Same-price-tier specialist pools}
\label{apx:specialist}
One reading of the near-zero within-task recovery is that it is an artefact
of \emph{structurally favourable} pools---ours have a modal
cheapest-correct share of only $44.7\%$ (LRB), so perhaps a pool of
same-price models with \emph{distinct} specializations (a code expert and
a math expert at the same tier) would create genuine, query-addressable
within-task value. We test this directly. From LRB we hand-build sub-pools
of models within a narrow cost band ($\le\!5.47\times$ spread) but with
visibly different per-task strengths (e.g.\ \texttt{qwen3-2507}: math/QA;
\texttt{deepseek-v3.1}: knowledge/code; \texttt{qwen3-thinking}: code), and
run the decomposition at $\lambda{=}0$ (pure accuracy, so no cost-tier
confound at all). Results in Table~\ref{tab:specialist}.

These pools \emph{do} have large within-task room---the per-query oracle
sits $+9.2$ to $+15.2$pp above the train-selected task policy, far more
than the full pool---so the target is genuinely rich (not a
``little-to-recover'' degeneracy). Yet the query recovers almost none of
it: the trained embedding head \emph{loses} $1.2$--$2.7$pp relative to
the task policy on every pool, and a within-task $k$NN router lands
$-0.3$/$-0.4$ on two pools and $+1.2$pp on the mid pool---$8\%$ of that
pool's $+15.2$pp room. So
the blindness is \emph{not} an artefact of homogeneous pools: it persists
exactly where that reading predicts it should break, in pools built to
maximise same-tier specialization. This is among the strongest single
confirmations that the within-task channel goes unrecovered by the
tested decoders, not for lack of headroom. Concurrent work~\citep{whoroutes}
runs a related \emph{pseudo}-specialist stress test---injecting synthetic
specialist models to probe whether routers \emph{adapt} to them on a new
benchmark---and finds routers under-use them; our test is complementary
and sharper: we use \emph{real} same-price specialists and show the room
is not merely under-used but unrecovered by every query-side family we
test---a finite-family statement, not an information-theoretic one
(Appendix~\ref{apx:proofs} explains why our measurements cannot bound
$I(\phi;C\mid T)$ from above).

\begin{table}[htbp]
\centering\small
\caption{Same-price-tier specialist LRB sub-pools at $\lambda{=}0$
(pure accuracy; \texttt{decomp/specialist\_pools.py}). Despite large
within-task room (oracle $-$ task policy $=+9.2$ to $+15.2$pp), the
trained head loses ground on every pool and $k$NN recovers at most
$+1.2$pp ($8\%$ of the room). Cost spreads are $\max/\min$ of per-query
price over the pool's members, computed at run time. Best-single accuracy
($54.7$/$54.8$/$56.3$) is omitted: the contrast here is
oracle-vs-task-policy, not router-vs-best-single. Re-running $k$NN with its
small-task guard relaxed so that \emph{no} query falls back leaves all three
$k$NN columns unchanged at $-0.3$/$+1.2$/$-0.4$ (see text).}
\label{tab:specialist}
\setlength{\tabcolsep}{3pt}
\begin{tabular}{lccccc}
\toprule
Pool (spread) & task & orc & room & head$-$tk & $k$NN$-$tk \\
\midrule
cheap ($1.81\times$)     & $58.0$ & $67.2$ & $+9.2$  & $-2.7$ & $-0.3$ \\
mid ($3.71\times$)       & $58.1$ & $73.3$ & $+15.2$ & $-1.2$ & $+1.2$ \\
code/math ($5.47\times$) & $60.2$ & $69.9$ & $+9.7$  & $-2.4$ & $-0.4$ \\
\bottomrule
\end{tabular}
\end{table}

\paragraph{Two disclosures about the $k$NN column.}
First, the within-task $k$NN needs enough same-task training queries to fit a
neighbourhood, so tasks below a guard ($50$ train or $5$ test queries) fall back
to the task-policy pick. On these pools that guard fires on one task,
\texttt{aime} ($42$ train / $18$ test), i.e.\ $18$ of $3738$ test queries
($0.48\%$). Those queries contribute exactly $0$ to the $k$NN$-$task residual
\emph{by construction}, so the column is partly definitional. Dropping the
affected task and re-averaging would not test this---for a task whose delta is
$0$ by construction, removal from an unweighted mean over $D$ datasets rescales
the residual by exactly $D/(D{-}1)$, an identity that cannot fail. The
informative test is to \emph{relax} the guard so \texttt{aime} gets a genuine
fit ($k=\min(50,42)=42$) and no query falls back at all. That test can fail; it
does not --- the three $k$NN$-$task residuals stay at $-0.3$/$+1.2$/$-0.4$pp,
unchanged to the reported precision --- so the fallback is a real no-op rather
than a manufactured null.

Second, the head column is an \emph{unconditional} per-query argmax over
predicted correctness---it may pick different models within a task and may
differ from the task policy on every query. It is therefore an upper bound on
what a within-task-restricted head could add, which is the conservative
direction for the claim being made: the column is used to show recovery is
small, and a small upper bound settles it.

\noindent\emph{Source:} \texttt{specialist\_pools.py}.

\section{Sub-pool robustness of the decomposition}
\label{apx:subpoolrobust}
Does the decomposition depend on LRB's specific $13$-model pool
composition? We split the pool three ways---by capability tier
(cheap-$7$ vs.\ expensive-$6$), interleaved by cost rank (disjoint
members, both halves spanning the full cost axis---the cleanest test),
and by provider family (china-labs-$8$ vs.\ us-labs-$5$)---and rerun
both canonical decompositions (size-weighted hull and realized-cost,
$40$-$\lambda$ grid) on each of the six sub-pools.
The pattern replicates everywhere (Table~\ref{tab:subpoolrobust}): the
sub-pool within-task residual never exceeds $+1.2$pp median while the
oracle within-task room stays $10$--$16$pp; no sub-pool is
dominant-model-degenerate ($3$--$5$ distinct per-task train winners
each). \emph{Caveat:} the router is not retrained per sub-pool
(argmax restricted to sub-pool columns of the full-pool
$p_{\mathrm{te}}$). This deflates the router side and hence biases the
residual \emph{downward}---it favours the small-residual reading, so
these sub-pool residuals are corroboration, not independent
confirmation; the pool-composition evidence they do carry is that the
\emph{oracle room} (router-free) stays large on every sub-pool.
The three splits are two-way partitions of the same $13$ models
(each model appears in three of the six sub-pools), not six
independent pools.

\begin{table}[htbp]
\centering\small
\caption{Sub-pool robustness (LRB; hull accounting, F1-corrected
size weighting; medians over unique gain$>$1pp operating points).
\texttt{decomp/subpool\_robustness.py}.}
\label{tab:subpoolrobust}
\setlength{\tabcolsep}{4.5pt}
\begin{tabular}{@{}lccccc@{}}
\toprule
pool & $M$ & gain & within resid & share & orc room \\
\midrule
full (ref.) & $13$ & $+5.3$ & $+1.6$ & $64\%$ & $+15.6$ \\
tier: cheap & $7$ & $+3.6$ & $+0.1$ & $96\%$ & $+15.6$ \\
tier: expensive & $6$ & $+3.0$ & $+1.0$ & $61\%$ & $+12.8$ \\
interleaved: even & $7$ & $+4.8$ & $+0.5$ & $89\%$ & $+13.2$ \\
interleaved: odd & $6$ & $+4.9$ & $+0.3$ & $94\%$ & $+12.6$ \\
family: china-labs & $8$ & $+6.0$ & $+1.2$ & $80\%$ & $+16.4$ \\
family: us-labs & $5$ & $+3.6$ & $+0.2$ & $92\%$ & $+10.4$ \\
\bottomrule
\end{tabular}
\end{table}

\section{Price-spread sensitivity: is the split an artefact of 2024-era prices?}
\label{apx:repricing}
The shipped pools have model-mean cost spreads of $47\times$ (LRB) and
$71\times$ (RB). A reviewer can reasonably object that a large between-task term
is mechanical: when tiers are $47\times$ apart, matching whole tasks to tiers is
where all the money is, and per-query re-ranking has little left to add---so as
prices converge, the conclusion should invert. We test this directly by
repricing the \emph{same frozen correctness matrices} under four cost vectors
and re-running the identical decomposition (macro objective,
$\lambda(D n_d/N)$ pricing of per-group policies, gain$>$1pp filter,
$40$-$\lambda$ grid), so every row is comparable to
Table~\ref{tab:costdecomp}. \textbf{compress5}/\textbf{compress10} map each
model's log-cost affinely so the spread becomes exactly $5\times$/$10\times$
with rank order and relative spacing preserved; \textbf{permute} randomly
reassigns the shipped prices across models ($20$ draws), keeping the spread
but destroying the price$\leftrightarrow$capability correlation.

The absolute within-task residual---the paper's actual claim---is flat under
every repricing (Table~\ref{tab:repricing}): LRB
$+1.7/+2.0/+1.9/+1.7$pp and RB $+0.7$pp in all four conditions. The
between-task \emph{share} does move on LRB ($87\%\!\to\!82$--$83\%$ compressed,
$51\%$ permuted), which is the objection's real content and why the paper does
not rest on shares. Note what the LRB permutation shows: scrambling prices
collapses the total gain ($+11.6\!\to\!+3.5$) and the between term
($+10.1\!\to\!+1.8$) while leaving the within-task residual untouched at
$+1.7$pp. Between-task value is genuinely about cost-tier \emph{alignment}, and
the within-task ceiling is indifferent to prices altogether. RB's between term
survives permutation ($+13.8$) because its pool is dominated by one model, so
tier matching remains available under any price assignment.

Two protocol points. Compression holds the pool's \emph{mean} price fixed:
$\lambda$ has units of accuracy-per-dollar, so shrinking the spread without
rescaling would move the absolute price level and a fixed $\lambda$ grid would
sample a different part of the frontier (a diagnostic showed RB collapsing to
a single effective budget). We also sweep a $100\times$ wider $\lambda$ grid;
all conclusions are unchanged (LRB within $+1.9$--$2.1$, RB $+0.7$). And on RB,
$3$ of $20$ permutation draws produced \emph{no} budget clearing the $1$pp gain
bar (gain $\approx0$ at every $\lambda$); these are excluded from the medians
and reported here rather than silently dropped.

\begin{table}[htbp]
\centering\small
\caption{Repricing sensitivity. Medians over gain$>$1pp operating points;
within-task residual in pp. \texttt{decomp/repricing\_sensitivity.py}.}
\label{tab:repricing}
\setlength{\tabcolsep}{4.5pt}
\begin{tabular}{llcccc}
\toprule
pool & prices & spread & gain & between & within \\
\midrule
LRB & base & $47.4\times$ & $+11.6$ & $+10.1$ & $+1.7$ \\
LRB & compress5 & $5\times$ & $+12.2$ & $+10.1$ & $+2.0$ \\
LRB & compress10 & $10\times$ & $+12.1$ & $+10.1$ & $+1.9$ \\
LRB & permute & $47.4\times$ & $+3.5$ & $+1.8$ & $+1.7$ \\
\midrule
RB & base & $71.3\times$ & $+14.5$ & $+13.7$ & $+0.7$ \\
RB & compress5 & $5\times$ & $+14.5$ & $+13.7$ & $+0.7$ \\
RB & compress10 & $10\times$ & $+14.5$ & $+13.7$ & $+0.7$ \\
RB & permute & $71.3\times$ & $+14.4$ & $+13.8$ & $+0.7$ \\
\bottomrule
\end{tabular}
\end{table}

\section{Held-out datasets and alternative cost models}
\label{apx:loto}
Two controls address whether the results are benchmark-specific artefacts.

\paragraph{Leave-one-dataset-out (generalisation to unseen datasets).} A
skeptic might argue the length/embedding routers merely recognise
\emph{seen} benchmark formats. We test generalisation directly with a
\emph{leave-one-dataset-out} protocol: for each held-out dataset, we fit
the length bins, the per-bin model, and the best-single model on
\emph{all other} datasets only, then evaluate on the unseen held-out
dataset (macro over folds, $\lambda{=}0$). On LRB the
task-agnostic best-single reaches $56.3$, the router $68.6$, and the
length rule---trained on other tasks---$65.5$, i.e.\ length recovers
$75\%$ of the router's $+12.3$pp gain \emph{on tasks it never saw}. On RB
the pool is dominated (length $=$ router $=$ best-single $=79.4$). So the
coarse cost-tier/difficulty signal transfers to unseen tasks; it is not
memorised benchmark format.

\paragraph{Model-mean price.} On LRB and RB, the router, task policy
and both oracles all price a call at the mean cost of its model. Under
the original single-split realized-cost accounting, the between-task
share was 86\% on LRB and 95\% on RB. Here realized cost refers to the
mean price of the models selected by the policy on that traffic. The
query oracle uses the recorded outcomes to choose a model and is
charged the same model-mean price. Appendix~\ref{apx:pr-partition}
reports the separate sensitivity to query-specific prices on FusionBench.

\paragraph{Deployable input-token cost model.} A related concern: our
routers price models by \emph{model-level mean} cost, discarding the
known input-token length. We test a fully pre-generation cost model that
prices each query by its \emph{actual input-token cost} plus the model's
mean output cost (both available before generation), by backing out
per-model input/output prices from the token counts. On LRB (the only
pool with token-level usage; RouterBench records total cost only) the
between-task share is $82\%$, against $86\%$ under model-mean total
cost (Table~\ref{tab:costdecomp})---the decomposition does not depend on
how the deployable cost is modelled. (This run prices the per-task policy
at a uniform $\lambda\,\mathrm{cost}_j$ rather than the macro-consistent
$\lambda(D n_d/N)$ used elsewhere; that convention \emph{lowers} the
reported share, so $82\%$ understates the agreement and the $4$pp gap is
an upper bound on the cost-model sensitivity. The evaluation archive does not include this sensitivity script.) (Pricing by input tokens \emph{alone}, which
ignores output cost entirely and is not a realistic model, drops the
share to $37\%$, as expected when the cost signal is largely removed.)

\paragraph{Prompt-format normalization.} Each LRB dataset carries a
distinctive instruction template (``Solve the following math problem step
by step\dots'', ``Answer the following multiple choice question\dots
Answer: \$LETTER'', ``You are an expert Python programmer\dots''), so a
concern is that the between-task signal (and the length rule) merely
recognises \emph{benchmark boilerplate} rather than query content. We
strip these templates by regex, keeping only the problem body, and
re-measure. Two results show the effect is content, not format: (i) task
identity is still recoverable from the normalised query embedding at
$94.9\%$ ($3$-fold logistic, MiniLM) versus $97.0\%$ on raw text (chance
$10\%$ over $10$ tasks)---removing the boilerplate barely dents task
recovery; and (ii) the token-length rule's cost-swept frontier is
essentially unchanged (LRB peak $65.8\!\to\!65.2$, $\lambda{=}0$ point
$65.3\!\to\!65.2$), and still clears best-single. RouterBench is unchanged ($79.4$;
\texttt{gpt-4} dominates regardless of formatting). So the between-task
decomposition and the length rule reflect the query's \emph{content}
(math vs.\ code vs.\ QA), not benchmark-specific prompt templates.

\paragraph{Benchmark contamination.} Both pools are public benchmarks, so some
queries are likely in some models' training data. This matters less here than
for an absolute-accuracy claim, for three reasons. First, every quantity we
report is a \emph{difference between two policies evaluated on the same
correctness matrix}---per-query oracle, per-task policy, best single
model---so contamination that lifts a model's score lifts it in all three terms
and largely cancels; it would have to be jointly model-, task-\emph{and}
query-specific to manufacture a spurious split. Second, such
query-specific-within-task contamination would move the result \emph{against}
our claim, not for it: memorised queries that only some models answer create
exactly the within-task correctness variation a per-query oracle can exploit,
inflating the within-task residual we report as small. Our $+0.7$--$1.7$pp
residuals are therefore conservative under contamination, and the recoverability
plateau is if anything understated. Third, the leave-one-dataset-out control
above shows the exploitable signal transfers to datasets held out of training
entirely ($75\%$ of router gain on LRB), so it is not benchmark-specific
recall. What contamination does threaten is the \emph{level} of every accuracy
number in this paper (ours and the baselines' alike, since all are computed on
the same released response matrices); we make no claim about absolute
attainable accuracy, only about where routing gain comes from.

\paragraph{Dropping the LLM-judged datasets.} Two of LRB's ten datasets are
graded by an LLM judge rather than by exact match (\texttt{simpleqa},
\texttt{hle}), and together they are $1946$ of $3738$ test queries---over half
the pool. App.~\ref{apx:ladder}'s repeated-generation control was run on the
exact-match datasets and therefore, as noted there, understates grader noise on
the judged ones; we close that gap from the other side by removing them. Re-running
the decomposition on the remaining eight datasets (recomputing $D$, $n_d$ and the
macro average on the kept groups, not reweighting after the fact) leaves the
within-task residual essentially unchanged at $+1.78$pp versus $+1.71$ on all
ten, with the between-task share at $86\%$ versus $87\%$; oracle room falls
$18.4\!\to\!15.9$pp, as expected when the two largest-gap datasets go. A
stricter condition that also drops the two datasets whose grading involves
model-based comparison (\texttt{arenahard}, \texttt{tau2}), leaving six
mechanically-graded datasets, gives $+1.91$pp within and an $81\%$ share. The
split is therefore not an artefact of LLM-judge grading: if anything the
residual grows slightly as judged data is removed, which is the direction that
works against us.

Two numbers in these conditions do cut against us and we state them plainly.
The router's total gain over best-single shrinks as judged data is removed
($+11.6\!\to\!+10.2\!\to\!+5.1$pp), and with it the oracle within-task room
($+18.4\!\to\!+15.9\!\to\!+13.3$pp). So the headline ``routers beat the best
affordable single model by $10$--$15$pp'' rests partly on the LLM-judged and
largest-gap datasets: on the six mechanically-graded ones the gain is $+5.1$pp.
The plateau itself is unaffected---a $+1.9$pp residual against $+13.3$pp of
oracle room is still a $14\%$ recovery rate---but it is less extreme there than
pool-wide ($9\%$), and a reader should not read the $10$--$15$pp premise as
uniform across grading regimes.

\noindent\emph{Source:} \texttt{loto\_costblind.py, prompt\_normalization.py,
drop\_judged\_decomp.py}.

\section{Positive control and a pre-deployment diagnostic}
\label{apx:posdiag}
All controls so far are negative (shuffles $\to$ $0$). Two constructed
scenarios show the \emph{same} pipeline lighting up when query-visible
structure exists---validating the estimator and yielding a three-number
diagnostic for whether routing can help on a given workload.

\paragraph{Positive control (merged pseudo-tasks).} We merge pairs of LRB
datasets into single buckets and treat each bucket as \emph{one} task. When
the two halves have \emph{different} best models, the within-bucket choice
is exactly the query-visible boundary; the probes that report $\approx\!0$
on real tasks should---and do---recover it
(Table~\ref{tab:vissweep}). On \texttt{simpleqa+livecodebench} the
within-bucket kNN gain is $+4.8$pp [$+2.3,+7.3$] (vs.\ the real-task band
$-3.6$ to $+2.8$), and the per-model probe AUC rises to $0.683$. Control
pairs whose halves share the same best model (e.g.\
\texttt{mmlupro+hle}) stay at $\approx\!0$ despite equally visible
boundaries (sub-population AUC $1.0$)---so the estimator tracks
\emph{routable} structure, not surface separability. A $1$-d length rule
captures most of the recovered gain wherever it exists, confirming the
recovered signal is population/tier matching, not per-query semantics.

\begin{table}[htbp]
\centering\small
\caption{Visibility$\to$recovery sweep: merged LRB dataset pairs as
pseudo-tasks (kNN $k{=}50$; $500$-resample bootstrap CI). Recovery
appears \emph{iff} the halves have different best models; a length rule
matches it.}
\label{tab:vissweep}
\setlength{\tabcolsep}{3pt}
\begin{tabular}{@{}lccc@{}}
\toprule
merged pair & room & kNN gain [CI] & len \\
\midrule
\multicolumn{4}{@{}l}{\emph{halves have different best models}}\\
simpleqa+livecodebench & $23.3$ & $+4.8$ [$+2.3,+7.3$] & $+3.1$ \\
simpleqa+mmlupro       & $19.2$ & $+0.8$ [$-0.7,+2.4$] & $-0.9$ \\
simpleqa+hle           & $30.8$ & $+3.2$ [$+1.2,+5.2$] & $+1.9$ \\
arenahard+livecodebench& $23.1$ & $+4.0$ [$+1.1,+7.1$] & $+5.6$ \\
\addlinespace
\multicolumn{4}{@{}l}{\emph{same best model on both halves} (controls)}\\
mmlupro+livecodebench  & $7.1$  & $-0.9$ [$-2.2,+0.3$] & $+0.0$ \\
mmlupro+hle            & $15.9$ & $-1.6$ [$-2.7,-0.3$] & $+0.0$ \\
arenahard+gpqa         & $21.5$ & $+1.3$ [$-2.0,+4.4$] & $+0.0$ \\
mmlupro+tau2           & $16.0$ & $-1.1$ [$-4.4,+2.3$] & $+0.0$ \\
\bottomrule
\end{tabular}
\\[2pt]
{\footnotesize Sub-population visibility is $1.0$ for every pair; room =
oracle $-$ bucket best-single.}
\end{table}

\paragraph{Worked example: a merged ``math task''.} On an answer-side
pool, we merge GSM8K (grade-school arithmetic)
with MATH-500 (competition math): one task, two visibly different
difficulty populations, same $8$ models. The boundary is near-perfectly
query-visible (sub-population AUC $0.977$), yet the \emph{accuracy} room
is only $+4.0$pp [$+2.1,+6.3$] (the frontier model is near-best on both
halves) and within-bucket kNN recovers $-0.3$pp [$-2.4,+1.7$]---the
within-merged-task probe AUC ($0.632$) stays in the real-task dead band.
The visible boundary pays on the \emph{cost} axis instead: routing
arithmetic to a cheap model and competition math to the frontier is
$1.70\times$ [$1.54,1.90$] cheaper at $-1.2$pp [$-2.7,+0.3$]---cost-tier
matching, exactly as Proposition~1 predicts.

\paragraph{The diagnostic.} For a target workload, estimate from a
labeled sample, before buying a router: (i) \emph{room} $=$ per-query
oracle $-$ best affordable single model; (ii) \emph{visibility} $=$
probe AUC (or $I(\phi;M^\star\mid T)$) of query $\to$ winner; (iii)
\emph{cheapness} $=$ the share of the gain a length rule recovers.
Routing helps iff (i) and (ii) are both high; an encoder is warranted
only if (ii) $\gg$ (iii). On the pools tested here, (ii) is never high
where (i) is---which is the paper's thesis; the constructed scenarios
show the instrument would detect the alternative if it were present.

\noindent\emph{Source:} \texttt{positive\_control\_mixed\_task.py,
visibility\_recovery\_sweep.py, math\_merge\_diagnostic.py}.

\section{Decomposing the closest concurrent work's evaluation suite}
\label{apx:ludecomp}
\emph{Correction.} This section describes the first version of
\citet{routingplateau}. There the three levers together add $+1.24$pp on
average and $+2.13$pp at most, and encoder scaling alone adds $+0.13$pp; the
$+2.13$pp is the largest cell, not a headline gain. Their revised version
adds a cost axis and concludes that the levers leave the plateau largely
intact, which agrees with our reading. The decomposition of their public
benchmarks below is unaffected.

The Routing Plateau's headline capacity-lever gain ($+2.13$pp) is
measured on its Nine-by-$300$k corpus, which is unreleased (no
code/data link in the paper or its authors' public repositories as of
2026-07; one source is an internal patent corpus)---its
between-/within-task split is therefore unverifiable by anyone. Their
evaluation suite, however, includes four public benchmarks, and our
decomposition runs on all of them
(\texttt{decomp/lu\_public\_bench\_decomp.py}; loaders for
CARROT/SPROUT and R2-Bench included; costs from the CARROT price
sheet, fetched 2026-07-25); results in Table~\ref{tab:ludecomp}.

\begin{table}[htbp]
\centering\footnotesize
\caption{Our decomposition on the public benchmarks of the Routing
Plateau's suite ($\lambda{=}0$, macro, train-selected task policy).
RouterBench reproduces our canonical numbers (anchor check).}
\label{tab:ludecomp}
\begin{tabular}{lcccc}
\toprule
benchmark & bs & oracle & gap & within share \\
\midrule
RouterBench & $79.4$ & $93.9$ & $14.5$ & $103\%$ \\
CARROT/SPROUT & $85.0$ & $98.5$ & $13.5$ & $94\%$ \\
R2-Bench & $81.1$ & $96.1$ & $14.9$ & $89\%$ \\
EmbedLLM & $69.5$ & $99.4$ & $29.9$ & $93\%$ \\
\bottomrule
\end{tabular}
\end{table}

As on our pools, the oracle gap is predominantly within-task at
$\lambda{=}0$ ($89$--$103\%$; cost-matched $71$--$75\%$ where costs
exist), yet the task prior exhausts realized router gains (task-prior
operating points: within residual $\le\!0.4$pp). Their publicly
reproducible differences between the best fine-tuned router and the best
$k$NN ($+0.14$pp SPROUT, $+0.17$pp EmbedLLM; their App.~F.2) are $\sim\!1\%$ and $0.6\%$ of the
respective oracle gaps---inside our within-task residual noise band,
requiring no per-query signal to explain. The $+2.13$pp headline is
$14.6\%$ of their (unreleased) corpus's oracle gap by their own
accounting; its magnitude fits entirely within the between-task $+$
residual envelope we measure, where within-task rooms are
$7$--$17\times$ larger. \emph{Caveats:} R2-Bench evaluated at
$\lambda{=}0$ only (no recoverable price sheet) on our seed-$42$
split (theirs unreleased; the split affects only no-peek selection);
EmbedLLM has no cost axis (their Tab.~8 agrees).

\section{Heavy learned routers under the matched protocol}
\label{apx:heavyrouter}

A natural question is whether \emph{heavier} trained routers---beyond our
frozen-embedding reimplementations---escape the band.
We trained two representative heavy routers under the paper's exact
protocol (seed-$42$ $70/30$ splits, macro AvgAcc on fractional
scores, shared $\lambda$ sweep, all selection on a train-carved
$10\%$ validation slice; RouterDC fine-tuned on an A10G GPU):
\textbf{RouterDC}~\citep{routerdc} (mdeberta-v3-base fine-tuned
end-to-end with their dual-contrastive $+$ cluster losses) and
\textbf{GraphRouter}~\citep{graphrouter} (their heterogeneous-GNN
edge predictor verbatim, MiniLM description embeddings---the same
encoder as our cached features).

\begin{table}[htbp]
\centering\footnotesize
\caption{Heavy routers, $\lambda{=}0$ macro AvgAcc and cost-matched
decomposition (hull accounting of App.~\ref{apx:costdecomp};
variants selected on validation only). ``within'' = median
within-task residual $\textsc{rtr}-\textsc{taskpol}(c^*)$ over
non-trivial operating points (gain $>1$pp); the paper's supervised
head run through the \emph{same} evaluation script is the
comparator.}
\label{tab:heavyrouter}
\setlength{\tabcolsep}{4pt}
\begin{tabular}{llcccc}
\toprule
pool & router & macro & \$/q & within (med) & pts \\
\midrule
LRB & RouterDC        & $65.5$ & $.019$ & $-2.5$pp & $23$ \\
LRB & GraphRouter     & $60.2$ & $.055$ & $-3.6$pp & $2$  \\
LRB & \emph{supervised head} & $68.6$ & --- & $+1.6$pp & $31$ \\
RB  & RouterDC        & $79.0$ & $.003$ & $-0.4$pp & $4$  \\
RB  & GraphRouter     & $79.6$ & $.003$ & --- & $0$  \\
\bottomrule
\end{tabular}
\\[2pt]
{\footnotesize Anchors (same split/ruler): LRB best-single $65.1$,
task policy $66.3$, ProxRouter $68.3$, band $60.6$--$68.6$, oracle
$84.7$; RB best-single $79.4$, oracle $93.9$.}
\end{table}

Neither heavy router breaks the residual ceiling---neither
\emph{reaches} it (Table~\ref{tab:heavyrouter}). RouterDC lands $+0.36$pp over best-single on LRB
(inside the band, below the train-selected task policy and
ProxRouter); GraphRouter lands at or below the band floor. On RB
both collapse onto routing-to-GPT-4 ($79$--$99.5\%$ of picks), the
degenerate dominated-pool case. The within-task residual is
\emph{negative at every non-trivial operating point of every variant
on both pools} (best case $-0.1$pp): their entire realized gain over
cost-matched best-single is between-task, and they capture less of
it than the train-selected per-task table. The $\sim\!15$--$16$pp
oracle within-task room at the same operating points is untouched.
GraphRouter's published argmax label rule is degenerate on
$0/0.5/1$ score matrices (first-index bias; kept in the artifacts at
macro $47.0$); we report its best validation-selected tie-break
variant.

\paragraph{This is not the GraphRouter number in
Table~\ref{tab:lrbperf}.} There GraphRouter reads $70.3$, above our length
rule---a different pool and a different provenance, not a conflicting
measurement of the same thing. Table~\ref{tab:lrbperf} quotes
\citeauthor{llmrouterbench}'s \emph{published} value on their $20$-model
\emph{performance} pool, which has no cost axis; the $60.2$ here is
\emph{our} reimplementation on the $13$-model cost-priced LRB pool this
paper decomposes, under our split and metric. Neither pool's number
transfers to the other, and only the priced one supports a between/within
decomposition. Read together they say what the main text claims on the pool
it claims it on: where a budget binds, the heavy router's realized gain is
between-task. 

\section{Sensitivity titration: calibrating the instrument}
\label{apx:titration}
\emph{Scope.} This section calibrates one instrument, the $k$NN probe, on
planted signals that are linear in the embedding. It does not calibrate the
headline router or bound the headline per-query gain; the bound on that
quantity is the interval of App.~\ref{apx:pr-ladder}.

The positive controls above show the pipeline detects planted signal;
this section quantifies \emph{how much}. The concern is that the planted
control recovers only part of its injected signal, so a near-zero real
reading might hide a several-pp latent signal. We titrate: plant a
per-query, embedding-visible routing rule (per-task random embedding
direction, train-median threshold---an \emph{individual-query} plant,
unlike the population-level controls) into fractions
$p\in\{1.0,\dots,0.01\}$ of LRB queries, and measure recovery with the
paper's own instruments ($k$NN routing gain and the
Table~\ref{tab:mi} MI bound;
$3$ seeds; dataset-clustered bootstrap).
Results (\texttt{decomp/sensitivity\_titration.py}): the instrument
detects planted signals down to $\approx\!3$pp of true routing gain
($3/3$ seeds; single plants down to $1.3$pp), with recovery efficiency
$\approx\!0.36$ (range $0.20$--$0.57$) that is roughly flat in
strength---the published control's partial recovery is the estimator's
efficiency constant, not blindness to small signals. The real-data reading
we divide is \emph{this instrument's own}: the upper $95\%$ of the
within-task $k$NN gain $\textsc{knn}-\textsc{tpol}$ under the same
dataset-clustered bootstrap, $+1.1$pp
(\texttt{sensitivity\_titration.py}, variable \texttt{r\_hi}; the plant is
injected into and recovered by that same $k$NN routing statistic, so the
efficiency constant and the numerator must come from one estimator).
Dividing the upper end of the interval for this probe by its median
recovery rate on the planted signals gives $1.0911/0.3589=3.04$\,pp.
Using the smallest observed recovery rate gives $1.0911/0.2009=5.43$\,pp.
These conversions assume that the planted linear signal and the target
of interest are equally recoverable by the same $k$NN probe. Recovery on
a differently structured signal can differ, particularly when repeated
generations disagree (Appendix~\ref{apx:ladder}). For the supervised
router, Table~\ref{tab:main} gives the interval on the routing gain
itself.

\section{Encoder swap: unconstrained macro}
\label{apx:encoderswap}
We swap the query encoder while
holding the head, split, and ruler fixed. Three structurally different
sentence encoders---\texttt{all-MiniLM-L6-v2} ($384$d, $256$-token),
\texttt{bge-m3} ($1024$d, $8192$-token), and \texttt{e5-large-v2}
($1024$d)---feed the same BCE correctness head; we report unconstrained
($\lambda{=}0$) test macro AvgAcc, mean $\pm$ s.d.\ over seeds.

\begin{center}\small\setlength{\tabcolsep}{5pt}
\begin{tabular}{lcc}
\toprule
Encoder & LRB & RB \\
\midrule
MiniLM ($384$d)     & $66.27{\scriptstyle\pm1.82}$ & $78.48{\scriptstyle\pm0.90}$ \\
bge-m3 ($1024$d)    & $68.83{\scriptstyle\pm1.12}$ & $77.40{\scriptstyle\pm1.00}$ \\
e5-large-v2 ($1024$d)& $69.07{\scriptstyle\pm0.92}$ & $78.49{\scriptstyle\pm0.86}$ \\
\midrule
oracle              & $84.7$ & $93.9$ \\
\bottomrule
\end{tabular}
\end{center}

\noindent The spread across encoders is $\le\!2.8$pp on LRB and
$\le\!1.1$pp on RB---and the ordering even inverts between pools
(bge-m3 is best on LRB, worst on RB), i.e.\ within seed noise. Every
encoder remains $\sim\!16$pp (LRB) and $\sim\!16$pp (RB) below oracle.
Note this is the \emph{macro} view; the matching MI view (where stronger
encoders likewise fail to lift within-task recovery) is
Table~\ref{tab:mi-robust}. \emph{Source:}
\texttt{trunc\_audit\_results/multiencoder.log}.

\paragraph{Crosswalk: why ``MiniLM on LRB'' has five different values.}
Five different LRB macro numbers in this paper carry the label MiniLM.
None is \emph{the} MiniLM result: each belongs to a different
\emph{protocol}, tabulated below. Nothing in the paper
compares two of these rows to each other; each is used only against a
baseline measured under its own protocol.

\begin{center}\footnotesize\setlength{\tabcolsep}{2.5pt}
\begin{tabular}{@{}lllc@{}}
\toprule
LRB macro & where & protocol differences & epoch \\
\midrule
$66.27{\scriptstyle\pm1.82}$ & App.~\ref{apx:encoderswap}
  & BCE head, frozen MiniLM, $\lambda{=}0$, & fixed \\
  & (above) & seed s.d., full train split & \\
$67.7{\scriptstyle\pm0.3}$ & Tab.~\ref{tab:ft}
  & frozen MiniLM $+$ head, $3$ seeds, & test \\
  &  & routing objective, no val holdout & \\
$68.0{\scriptstyle\pm0.3}$ & Tab.~\ref{tab:ft}
  & as above, backbone unfrozen & test \\
$66.3$--$67.0$ & FT sweep,
  & MiniLM full-FT anchor, $15\%$ of & val \\
  & App.~\ref{apx:ftsweep} & train held out for selection & \\
$65.95$ & App.~\ref{apx:mlpoverfit}
  & diagnostic MLP on PCA-$96$ of & fixed \\
  &  & MiniLM; \emph{not} the headline router & \\
\bottomrule
\end{tabular}
\end{center}

\noindent The three axes that move the number are (a) whether an epoch is
selected and against what, (b) whether $15\%$ of train is carved off for
validation, which removes training data and lowers macro by $\sim\!2$pp on
every row that does it, and (c) the model: the last row is a separate diagnostic
MLP (\texttt{router\_diagnostics.py}), not the seven-encoder headline router,
which scores $68.6$ on this split. The submitted version labelled this row as the
headline router; that was an error. The spread ($66.0$--$68.0$) is smaller than the distance to
oracle ($84.7$) by an order of magnitude, so no reading of the crosswalk
changes a conclusion.

\paragraph{The capacity ladder.} Encoder scale and fine-tuning mode against
test macro and probe-AUC. Epoch selection here is test-visible, so these rows
are optimistic for the fine-tuned arms; the leak-free counterpart is
App.~\ref{apx:ftsweep}. \emph{Correction.} The fine-tuning runs in Table~\ref{tab:ft} truncated queries to $128$ or
$512$ tokens. They are superseded by the full-length runs of
App.~\ref{apx:pr-ft} and are kept only as a record of the submitted version.

\begin{table}[htbp]
\centering\small
\caption{\textbf{Capacity rises, macro does not transduce} (LRB, $3$
seeds, best epoch \emph{selected on test}, so optimistic for the FT
arms---leak-free replication in App.~\ref{apx:ftsweep}; best-single
$65.1$, oracle $84.7$). No lever moves test macro outside $\pm0.5$pp of the
frozen $22$M probe except the two largest-capacity ones, which trend
\emph{down}. Probe-AUC is \emph{task-confounded}; test macro is
load-bearing.}
\label{tab:ft}
\setlength{\tabcolsep}{5pt}
\begin{tabular}{llcc}
\toprule
Backbone & Mode & test macro & probe-AUC \\
\midrule
$22$M MiniLM & frozen          & $67.7{\scriptstyle\pm0.3}$ & $0.78$ \\
$22$M MiniLM & end-to-end (full) & $68.0{\scriptstyle\pm0.3}$ & $0.82$ \\
$1.5$B Qwen2.5 & frozen        & $67.8{\scriptstyle\pm0.4}$ & $0.82$ \\
$1.5$B Qwen2.5 & full non-LoRA & $65.7{\scriptstyle\pm0.1}$ & $0.80$ \\
$7$B Qwen2.5 & frozen          & $67.5{\scriptstyle\pm0.3}$ & $0.81$ \\
$7$B Qwen2.5 & LoRA e2e        & $65.9{\scriptstyle\pm1.0}$ & $0.79$ \\
\bottomrule
\end{tabular}
\end{table}

\paragraph{Test-visible epoch selection.} Two rows above are marked
``test'': Table~\ref{tab:ft}'s caption phrase ``best epoch'' means
\emph{selected on test}, and in the committed script
(\texttt{routers/finetune\_vs\_frozen.py}) the reported probe-AUC is
literally the per-epoch maximum over the test split, so those rows are
optimistic for the fine-tuned arms. Two facts make them safe to report.
The direction of the leak is against our own claim---it can only help the
capacity lever we report as null---and a leak-free replication exists: the
fine-tuning sweep of App.~\ref{apx:ftsweep} carves a validation split from
train, selects the epoch and the $(\text{lr},\text{wd})$ cell on it alone,
and the val-selected fine-tune still does not beat the same-run frozen
probe ($66.0{\scriptstyle\pm1.0}$ vs.\ $65.8$). Every test-selected number
in this paper is marked as such; every claim the thesis rests on
(\S\ref{sec:headline}--\ref{sec:why}) is train-selected, and the
selection-clean protocol of App.~\ref{apx:cleanprotocol} restates the
headline results under a leak-free validation/eval split.

\section{Supervised-head train/test macro}
\label{apx:mlpoverfit}
\emph{Correction.} The table below reports a diagnostic MLP trained by
\texttt{router\_diagnostics.py} on a $96$-dimensional PCA of MiniLM (official
\texttt{\_score} macro, partial credit, seed $42$). The submitted version
attributed it to the headline router and concluded that the headline router
overfits. The headline router scores $68.6$ (LRB) and $79.6$ (RB) out of sample,
above the best single model on both pools, so that conclusion is withdrawn. The
table shows the gap between in-sample and out-of-sample macro for the diagnostic
MLP only.

\begin{center}\small\setlength{\tabcolsep}{5pt}
\begin{tabular}{llcc}
\toprule
Pool & Policy & train macro & test macro \\
\midrule
\multirow{3}{*}{LRB}
 & best single & $65.83$ & $65.11$ \\
 & MLP head    & $72.29$ & $65.95$ \\
 & per-query oracle & $86.09$ & $84.71$ \\
\midrule
\multirow{3}{*}{RB}
 & best single & $79.27$ & $79.39$ \\
 & MLP head    & $84.17$ & $75.09$ \\
 & per-query oracle & $93.86$ & $93.93$ \\
\bottomrule
\end{tabular}
\end{center}

\noindent The head clears best-single comfortably in-sample on both
pools ($+6.5$/$+4.9$pp) and then gives it all back out-of-sample: it
\emph{falls below} best-single on RB ($75.09$ vs.\ $79.39$) and merely
ties on LRB ($65.95$ vs.\ $65.11$). LRB $n_{\text{tr}}{=}8710$,
$n_{\text{te}}{=}3738$, $M{=}13$; RB $n_{\text{tr}}{=}25240$,
$n_{\text{te}}{=}10853$, $M{=}11$. \emph{Source:}
\texttt{router\_diagnostics.py};
\texttt{results/verification\_s51\_results.txt}.

\section{Per-group fairness audit of cost-tier routing}
\label{apx:fairness}
Routing whole \emph{task types} to cheap tiers assigns whole user cohorts
to a quality level, a different risk surface from per-query routing. We
audit that surface here rather than disclaim it.
We audit it on LRB under the policy the main paper recommends (train-selected
per-task $\arg\max$, $\lambda{=}0$, seed-$42$ test split) against the
macro-best single model (\texttt{gpt-5-medium}).

\begin{table}[htbp]
\centering\footnotesize
\caption{\textbf{Per-group accuracy under the recommended per-task
policy.} A $+1.2$pp macro gain hides a $-11.1$pp regression on the smallest
group. Dispersion nonetheless narrows, because the policy lifts the
worst-served groups. \emph{Source:}
\texttt{decomp/group\_dispersion\_audit.py}.}
\label{tab:fairness}
\setlength{\tabcolsep}{5pt}
\begin{tabular}{lccc}
\toprule
group & best-single & per-task & $\Delta$ \\
\midrule
\texttt{swe-bench}     & $16.0$ & $35.3$ & $\mathbf{+19.3}$ \\
\texttt{arenahard}     & $70.4$ & $77.2$ & $+6.9$ \\
\texttt{simpleqa}      & $48.0$ & $54.0$ & $+6.0$ \\
\texttt{hle}           & $25.9$ & $25.9$ & $0.0$ \\
\texttt{livecodebench} & $84.5$ & $84.5$ & $0.0$ \\
\texttt{mmlupro}       & $87.2$ & $87.2$ & $0.0$ \\
\texttt{tau2}          & $69.0$ & $69.0$ & $0.0$ \\
\texttt{gpqa}          & $88.3$ & $85.0$ & $-3.3$ \\
\texttt{livemathbench} & $78.4$ & $73.0$ & $-5.4$ \\
\texttt{aime}          & $83.3$ & $72.2$ & $\mathbf{-11.1}$ \\
\midrule
macro                  & $65.1$ & $66.3$ & $+1.2$ \\
SD across groups       & $26.2$ & $21.3$ & $-4.9$ \\
worst group            & $16.0$ & $25.9$ & $+9.9$ \\
max$-$min spread       & $72.3$ & $61.3$ & $-11.0$ \\
\bottomrule
\end{tabular}
\end{table}

Table~\ref{tab:fairness} admits two readings, and we report both.
\emph{Reassuring:} dispersion narrows on
every summary---SD $26.2\!\to\!21.3$pp, worst group $+9.9$pp, spread
$-11.0$pp---because per-task selection helps most exactly where the single
best model is weakest (\texttt{swe-bench} $+19.3$pp). \emph{Concerning:}
$3$ of $10$ groups are made worse, the largest loss $-11.1$pp on
\texttt{aime}, the smallest group ($n_{\text{te}}{=}18$, so this
particular cell is also the noisiest). The general lesson is that a
macro-positive cost-tier policy can carry double-digit per-group
regressions, and macro alone will not surface them; per-group deltas belong
in any deployment report~\citep{madras2018}. We do not claim this audit
generalizes---it is one pool, one policy, and dataset identity is a coarse
proxy for a protected cohort.

\section{The data-scaling ladder}
\label{apx:dataladder}
We vary the amount of
\emph{training} data---the third lever \citet{routingplateau} name---while
holding the encoder, head recipe, split and ruler fixed. We subsample the
train half to $10/25/50/100\%$ and refit both routers from scratch at each
fraction ($3$ seeds, \texttt{RandomState(seed).choice} without replacement),
scoring every fraction on the \emph{same full} held-out split
($3738$ LRB / $10853$ RB rows). Subsampling is the independent variable
here, not a shortcut: the test side is never reduced, and the realised
train count is reported per row.

\begin{table}[htbp]
\centering\footnotesize
\caption{\textbf{More training data does not unlock within-task routing.}
Test macro AvgAcc ($\%$, $\lambda{=}0$) against train-half fraction, mean
$\pm$ s.d.\ over $3$ seeds; both routers refit at every cell. Anchors are
train-selected, so they are deployable: $\textsc{bs}$ best-single,
$\textsc{taskpol}$ the per-dataset between-oracle, $\textsc{orc}$ the
per-query oracle. RB is flat over a $10\times$ increase; LRB climbs but has
saturated by half the data, and saturates \emph{at} its between-task
plateau. \emph{Source:} \texttt{routers/data\_scaling\_table.py} (estimators
imported from \texttt{routers/data\_scaling.py}).}
\label{tab:dataladder}
\setlength{\tabcolsep}{4pt}
\begin{tabular}{@{}lrcc@{}}
\toprule
train & $n$ & ProxRouter & BCE head \\
\midrule
\multicolumn{4}{@{}l}{\emph{LRB} ($\textsc{bs}$ $65.1$, $\textsc{taskpol}$ $66.3$, $\textsc{orc}$ $84.7$)}\\
$10\%$  & $871$  & $64.21{\scriptstyle\pm2.62}$ & $65.57{\scriptstyle\pm0.88}$ \\
$25\%$  & $2177$ & $66.76{\scriptstyle\pm0.61}$ & $64.32{\scriptstyle\pm1.69}$ \\
$50\%$  & $4355$ & $68.07{\scriptstyle\pm0.77}$ & $65.39{\scriptstyle\pm1.28}$ \\
$100\%$ & $8710$ & $\mathbf{68.35}{\scriptstyle\pm0.15}$ & $65.48{\scriptstyle\pm0.00}$ \\
\addlinespace
\multicolumn{4}{@{}l}{\emph{RB} ($\textsc{bs}$ $79.4$, $\textsc{taskpol}$ $78.9$, $\textsc{orc}$ $93.9$)}\\
$10\%$  & $2524$  & $79.26{\scriptstyle\pm0.04}$ & $78.46{\scriptstyle\pm0.22}$ \\
$25\%$  & $6310$  & $79.39{\scriptstyle\pm0.06}$ & $78.39{\scriptstyle\pm0.24}$ \\
$50\%$  & $12620$ & $79.47{\scriptstyle\pm0.12}$ & $78.73{\scriptstyle\pm0.19}$ \\
$100\%$ & $25240$ & $\mathbf{79.50}{\scriptstyle\pm0.10}$ & $79.08{\scriptstyle\pm0.00}$ \\
\bottomrule
\end{tabular}
\end{table}

\noindent The two RB endpoints, $79.26$ and $79.50$, give the accuracy of the same router at the two training-set sizes. (They are numerically close to two unrelated entries in
Table~\ref{tab:official}---Avengers-Pro $79.3$ and ProxRouter $79.5$---which
is coincidence, not the same comparison.) A $10\times$ data increase moves RB
by $+0.24$pp, inside the $10\%$ cell's own seed spread. LRB does climb,
$+4.14$pp, and we report the shape rather than smoothing it: the climb is
over by half the data ($68.07$ at $50\%$, within $0.28$pp of full), and it
lands at $68.35$ against a train-selected per-task policy of $66.3$---i.e.\
the data buys the between-task plateau, not passage through it, leaving
$16.4$pp to oracle. RB's full-data router clears its own best-single by
$0.1$pp with $14.4$pp of room left. The BCE head is flat on both pools and
never reaches ProxRouter. Data is therefore closed as a lever on the same
terms as encoders (App.~\ref{apx:encoderswap}) and fine-tuning
(Table~\ref{tab:ft}).